\documentclass[10pt,twocolumn,letterpaper]{article}

\usepackage[pagenumbers]{cvpr} 

\newcommand{\ours}{\textbf{Robo3DSG}}
\newcommand{\oursF}{\ours{}-Franka}
\newcommand{\oursG}{\ours{}-GR1}

\usepackage{soul}\sethlcolor{yellow}  

\usepackage{tabularx}

\usepackage{multirow}


\usepackage[most]{tcolorbox}
\definecolor{takeawayblue}{rgb}{0.16,0.42,0.68}
\newenvironment{takeaway}
  {\par\smallskip\noindent\textcolor{takeawayblue}{\textbf{Takeaway.}}\ \ignorespaces}
  {\par\smallskip\ignorespacesafterend}

\usetikzlibrary{positioning,calc,fit,backgrounds,arrows.meta}
\definecolor{dimVSR}{HTML}{1F5FA8}\definecolor{dimSSU}{HTML}{B4327A}\definecolor{dimOCD}{HTML}{1F8F7A}\definecolor{dimSCR}{HTML}{C46A12}
\newcommand{\cVSR}[1]{\textcolor{dimVSR}{#1}}\newcommand{\cSSU}[1]{\textcolor{dimSSU}{#1}}
\newcommand{\cOCD}[1]{\textcolor{dimOCD}{#1}}\newcommand{\cSCR}[1]{\textcolor{dimSCR}{#1}}
\newcommand{\VSR}{\cVSR{VSR}}\newcommand{\SSU}{\cSSU{SSU}}\newcommand{\OCD}{\cOCD{OCD}}\newcommand{\SCR}{\cSCR{SCR}}
\usepackage{colortbl}
\usepackage{xstring}
\usepackage{caption}

\gdef\DivNew{532}
\gdef\DivBlind{0}
\gdef\DivEvalMin{3.5}

\gdef\DivLayMin{3.5}

\gdef\DivNearDup{3.5}

\definecolor{cvprblue}{rgb}{0.21,0.49,0.74}
\usepackage{animate} 
\usepackage[most]{tcolorbox}
\newtcolorbox{tcbremark}{
  breakable,
  enhanced jigsaw,
  oversize,
  rightrule=0pt,
  toprule=0pt,
  bottomrule=0pt,
  colback=cvprblue!10,
  arc=0pt,
  outer arc=0pt,
  fonttitle=\color{cvprblue}\bfseries,
  titlerule=0pt,
  bottomtitle=0pt,
  top=0pt,
  bottom=0pt,
  left=2pt,
}

\definecolor{oldgray}{RGB}{140,140,140}
\definecolor{newblue}{RGB}{0,70,180}
\definecolor{commentorange}{RGB}{220,120,0}

\newif\ifrevision
\revisiontrue          

\ifrevision
    \newcommand{\oldtext}[1]{{\color{oldgray}#1}}

\else
    \newcommand{\oldtext}[1]{}

\fi
    
\usepackage[pagebackref,breaklinks,colorlinks,allcolors=cvprblue]{hyperref}

\def\confName{CVPR}
\def\confYear{2027}

\title{\ours{}: Benchmarking Spatial Understanding \\in Vision-Language-Action Models}

\author{
Huy Hoang Nguyen$^{1,*}$ \quad
Truong Thanh Nguyen$^{2,*}$ \quad
Doanh Le Thien$^{3}$ \quad
Pham Tri Quang$^{3}$ \quad
Daniel Sonntag$^{4}$ \\
Minh Nhat Vu$^{3}$ \quad
Duy Minh Ho Nguyen$^{5}$ \quad
Vien Anh Ngo$^{6}$ \quad
Ngan Le$^{7}$ \\[4pt]
{\small $^{1}$AIT Austrian Institute of Technology, Austria \quad
$^{2}$University of Information Technology, Vietnam National University, Vietnam} \\
{\small $^{3}$VinUniversity, Vietnam \quad
$^{4}$German Research Center for AI (DFKI), Germany \quad
$^{5}$University of Stuttgart, Germany} \\
{\small $^{6}$VinRobotics, Vietnam \quad
$^{7}$University of Arkansas, Fayetteville, USA} \\[4pt]
{\small $^{*}$Equal contribution \quad
Project page: \url{https://robo3dsg.github.io/}}
}

\makeatletter
\apptocmd{\@maketitle}{
\begin{minipage}{\textwidth}
\centering
\input{figures/tikz_hub}
\captionof{figure}{\textbf{\ours{} at a glance.} Hierarchical scene graphs link task structure and spatial regions to object geometry on Franka (left) and GR1 (right). Centre: dataset scale and evaluation dimensions. Bottom: example changes; near/far test distances extend beyond their respective training ranges. Green/red rings mark current/previous targets; arrows indicate object--anchor distances or anchor moves. Overlays and the wider GR1 view are for illustration only.}
\label{fig:overview}
\end{minipage}
\par\vspace{1em}
}{}{%
  \PackageError{Robo3DSG}{Could not attach the overview to the title block}{}%
}
\makeatother

\begin{document}
\maketitle
\begin{abstract}
A vision-language-action model (VLA) that succeeds 99\% of the time on LIBERO-Spatial can still fail to tell the correct object when visually identical objects are rearranged. Current benchmarks cannot expose this, because they score whether a task finished, and cannot distinguish between errors in selecting the intended object based on its spatial relation and errors in achieving the requested relation. We introduce \ours{} (Robot 3D Scene Graph), a dataset and benchmark that measures \emph{spatial understanding} at the level of the relation. The dataset contains 38k demonstrations over 400 relation cells, of which 132 are held out, and spans a single arm and a bimanual humanoid. Four evaluation levels compose changes along four dimensions: visual, semantic, object--anchor distance, and spatial configuration. Every layout, demonstration step, and evaluated rollout carries a \emph{hierarchical 3D scene graph} whose layers run from the task to the objects and the end effector, and whose edges store the measured value of every relation. We define spatial understanding as relational binding, metric acuity, and relational production, and measure each with its robustness under composition. Our experiments suggest that current VLAs remain limited in grounding spatial instructions in metric geometry and updating object selection when relations change. 
\end{abstract}
    
\section{Introduction}
\label{sec:introduction}

``Pick up the bowl 5 cm right of the cookie box and place it 3 cm left of the plate.'' Among identical bowls, a robot must identify an object through one spatial relation and produce another through action. Reliable spatial understanding therefore requires binding words to anchors, resolving geometric relationships, and maintaining these abilities when the scene changes.

Vision-language-action models (VLAs) inherit representations from vision-language models with known weaknesses in relational and metric reasoning~\cite{rt2,openvla,vsr,spatialvlm,vsibench}. While recent methods add explicit spatial supervision~\cite{robospatial,spatialvla}, binary task-success benchmarks cannot verify whether a policy actually used the instructed relation - indeed, LIBERO policies often ignore corrupted instructions~\cite{liberopro,liberoplus}. Existing manipulation suites broaden visual or layout diversity~\cite{libero,liberox,liberovpro,robospa}, whereas spatial grounding datasets lack closed-loop action~\cite{roborefer,robopoint,embodimentsemantic}. Bridging this gap requires decoupling \emph{relational selection} from \emph{relational placement} and measuring the exact geometry behind both.

We introduce \ours{}, a dataset and benchmark built around hierarchical 3D scene graphs (3DSG) that unify task definition, supervision targets, and rollout scoring (Fig.~\ref{fig:overview}). Using a shared selection--placement template across a Franka arm and a Fourier GR1 humanoid, \ours{} spans 38,098 demonstrations and 400 relation cells (132 held out). Every layout, trajectory step, and evaluated rollout carries a layered 3DSG linking task structure to persistent objects, end effectors, and numerical relation edges (Fig.~\ref{fig:teaser_hier}), evaluated across four compositional perturbation levels (Sec.~\ref{sec:protocol}).

Our contributions are threefold:
\begin{itemize}
    \item \textbf{A two-embodiment spatial understanding dataset and benchmark}, coupling relational selection and placement with held-out cells and four levels of target-preserving and target-changing perturbations.
    \item \textbf{Hierarchical 3DSG for every layout, demonstration step, and evaluated rollout}, connecting task structure, persistent objects, and measured spatial relations for trajectory scoring, analysis, and future supervision.
    \item \textbf{An operational definition of spatial understanding and six experimental questions}: benchmark validity, distance tolerance, target updates, composition, relation-specific failures, and cross-embodiment transfer, with eleven Franka policies in the evaluation suite and representatives of each family on GR1.
\end{itemize}

\section{Related Work}
\label{sec:related_work}

\begin{table}[t]
\centering
\footnotesize
\setlength{\tabcolsep}{3pt}
\renewcommand{\arraystretch}{1.02}
\newcommand{\cy}{\textcolor{ForestGreen}{\ensuremath{\checkmark}}}
\newcommand{\cn}{\textcolor{red}{\ensuremath{\times}}}
\caption{\textbf{Resources for measuring spatial understanding in action.} \cy{}: documented; \cn{}: not reported; --: not applicable. Annotation: relations grounded in 3D poses (3D), categorical (Cat.) and numerical (Num.) relation labels. Evaluation: identical candidates (Iden.), visual (Vis.) and language (Lang.) variation, distances beyond training (Dist.), and the instructed relation measured at the start and end of a rollout (Met.).}
\label{tab:benchmark_comparison}
\resizebox{\columnwidth}{!}{%
\begin{tabular}{@{}l *{8}{c}@{}}
\toprule
 & \multicolumn{3}{c}{\textbf{annotation}} & \multicolumn{5}{c}{\textbf{evaluation}} \\
\cmidrule(lr){2-4}\cmidrule(l){5-9}
\textbf{Resource} & 3D & Cat. & Num. & Iden. & Vis. & Lang. & Dist. & Met. \\
\midrule
RoboSpatial~\cite{robospatial} & \cy & \cy & \cn & -- & -- & -- & -- & -- \\
LIBERO-Spatial~\cite{libero} & \cn & \cn & \cn & \cy & \cn & \cn & \cn & \cn \\
LIBERO-PRO~\cite{liberopro} & \cn & \cn & \cn & \cy & \cy & \cy & \cn & \cn \\
LIBERO-Plus~\cite{liberoplus} & \cn & \cn & \cn & \cy & \cy & \cy & \cn & \cn \\
LIBERO-X~\cite{liberox} & \cn & \cn & \cn & \cy & \cy & \cy & \cn & \cn \\
LIBERO-10-R~\cite{libero10r} & \cn & \cn & \cn & \cn & \cy & \cn & \cn & \cn \\
LIBERO-Industry~\cite{liberoindustry} & \cn & \cn & \cn & \cn & \cy & \cy & \cn & \cn \\
LIBERO-Recover~\cite{liberorecover} & \cn & \cn & \cn & \cn & \cn & \cn & \cn & \cn \\
LIBERO-Dynamic~\cite{liberodynamic} & \cn & \cn & \cn & \cn & \cn & \cn & \cn & \cn \\
LIBERO-Safety~\cite{liberosafety} & \cn & \cn & \cn & \cn & \cy & \cy & \cn & \cn \\
RoboSPA~\cite{robospa} & \cn & \cn & \cn & \cy & \cy & \cy & \cn & \cn \\
Spa-Bench~\cite{spabench} & \cn & \cn & \cn & \cn & \cn & \cy & \cn & \cn \\
EmbodimentSemantic~\cite{embodimentsemantic} & \cy & \cy & \cn & \cy & \cy & \cy & \cn & \cn \\
\midrule
\rowcolor{ForestGreen!12}\textbf{\ours{} (ours)} & \cy & \cy & \cy & \cy & \cy & \cy & \cy & \cy \\
\bottomrule
\end{tabular}}
\vspace{-4pt}
\end{table}

\noindent\textbf{Spatial understanding in vision-language models.} CLEVR and Visual Spatial Reasoning test compositional and categorical reasoning~\cite{clevr,vsr}. SpatialVLM supplies metric supervision~\cite{spatialvlm}, RoboSpatial adds robot-relevant relations and frames~\cite{robospatial}, and VSI-Bench exposes weaknesses in video-based distance reasoning~\cite{vsibench}. RoboPoint and RoboRefer bring spatial grounding closer to manipulation through point or region prediction~\cite{robopoint,roborefer}. To connect spatial grounding with action, \ours{} annotates layouts and trajectory steps with measured relations, providing supervision and separate evaluation of relational selection and placement.

\noindent\textbf{Manipulation and cross-embodiment benchmarks.} LIBERO-Spatial tests relational object selection~\cite{libero}, and VIMA studies systematic generalization~\cite{vima}. LIBERO extensions broaden visual, linguistic, layout, and compositional variation~\cite{liberopro,liberoplus,liberox,liberovpro,libero10r}, or address industrial workflows, dynamics, recovery, and safety~\cite{liberoindustry,liberodynamic,liberorecover,liberosafety}. Closely related, RoboSPA covers geometric attributes, distances, referential relations, and cross-view reasoning with step-level evaluation~\cite{robospa}; Spa-Bench tests referential descriptions and relational placement on a real robot~\cite{spabench}. RoboCasa supplies kitchen scenes, including the GR1 setting used by GR00T~\cite{robocasa,grootn17}, while SimplerEnv and RoboArena evaluate across robots or scenes~\cite{simplerenv,roboarena}. Table~\ref{tab:benchmark_comparison} highlights our distinction: \ours{} makes independently specified selection and placement relations the units of supervision and evaluation, using measured object--anchor gaps across varied layouts and held-out relation pairs.

\noindent\textbf{3D scene graphs (3DSG).} 3DSSG grounds semantic graphs in reconstructed scenes~\cite{threedssg}; Kimera and Hydra organize geometry hierarchically~\cite{kimera,hydra}, and SayPlan uses such hierarchies for planning~\cite{sayplan}. EmbodimentSemantic, the closest dataset, derives frame-level categorical graphs from LIBERO-Spatial demonstrations~\cite{embodimentsemantic}. \ours{} adds numerical spatial edges, persistent identities, anchor-zone shortcut traps, and a selection--placement decomposition across varied and held-out layouts. Its temporal graphs track how manipulation changes the relations used to define and score the task.

\noindent\textbf{Structured spatial representations in policies.} RT-2 and OpenVLA transfer vision-language representations to control~\cite{rt2,openvla}. SpatialVLA encodes 3D positions~\cite{spatialvla}, Spatial Forcing aligns visual features with a 3D foundation model~\cite{spatialforcing}, and MolmoAct predicts depth tokens and a trace before acting~\cite{molmoact2}. GraphCoT-VLA and SAGE condition on or plan through scene graphs~\cite{graphcotvla,sage}; embodied chain-of-thought predicts boxes and gripper positions~\cite{ecot}. \ours{} provides complementary training and evaluation data, aligning exact metric targets with trajectory steps and testing relation-specific selection and placement.

\section{Spatial Understanding as Binding, Acuity, and Production}
\label{sec:definition}

\subsection{The task template}
\label{sec:template}

Each task places visually identical candidates (e.g., bowls or cans) alongside named anchors in a fixed scene frame (Fig.~\ref{fig:overview}). A \emph{relation cell} $(r_{\text{ref}}, r_{\text{goal}})$ pairs a selection relation $r_{\text{ref}}$ relative to anchor $a_{\text{ref}}$ (``the bowl right of the cookie box'') with a placement goal $r_{\text{goal}}$ relative to anchor $a_{\text{goal}}$ (``left of the plate''; Fig.~\ref{fig:benchmark_organization}). 

Every initial layout satisfies two validity rules and logs two shortcut flags (Supplementary Sec.~\ref{sec:supp_construction}):
\begin{itemize}
    \item \textbf{Valid layout:} Exactly one target candidate $c^*$ satisfies $r_{\text{ref}}$ with $a_{\text{ref}}$, while the goal $r_{\text{goal}}$ with $a_{\text{goal}}$ is initially false but kinematically feasible.
    \item \textbf{Shortcut flags:} We record whether another candidate satisfies $r_{\text{ref}}$ with an unnamed anchor (\emph{cross-anchor trap}) and whether $c^*$ is the only candidate satisfying $r_{\text{ref}}$ across all anchors (\emph{anchor-blind}).
\end{itemize}

\noindent Overall, this setup isolates \emph{relational binding} (matching words to objects and anchors), \emph{metric acuity} (preserving selection as target--anchor gaps leave the training range), and \emph{relational production} (achieving $r_{\text{goal}}$ at placement).




\subsection{Four dimensions of change}
\label{sec:dimensions}

Nine settings cover eight primary sub-factors across four dimensions (Fig.~\ref{fig:overview}), with lighting and background sampled jointly. \emph{\cVSR{Visual Spatial Robustness}} (\VSR{}) changes illumination, backgrounds or adds unnamed clutter, preserving the target. \emph{\cSSU{Semantic Spatial Understanding}} (\SSU{}) substitutes synonyms or flips the relation to select a different referent. \emph{\cOCD{Object-Centric Distance}} (\OCD{}) expands near and far target--anchor gaps beyond their respective training bins, excluding contact relation \emph{on}. \emph{\cSCR{Spatial Configuration Robustness}} (\SCR{}) adds identical candidates or moves the reference anchor to change the target. Together these distinguish appearance robustness, instruction use, distance tolerance, and relational updating. Levels set perturbation strength and composition (Table~\ref{tab:evaluation_protocol}, Sec.~\ref{sec:protocol}). All items are checked for uniqueness, reachability, and feasible placement.

\begin{table}[t]
\centering
\caption{\textbf{\ours{} perturbation settings,} shared by Franka and GR1. \emph{Seen} reuses the training settings on training layouts. Gaps are in cm, lighting values scale the nominal intensity, and S/U denote seen/unseen pools. Full settings: Supplementary Table~\ref{tab:supp_protocol_settings}.}
\vspace{-5pt}
\label{tab:evaluation_protocol}
\scriptsize
\setlength{\tabcolsep}{2.5pt}
\renewcommand{\arraystretch}{1.05}
\begin{tabularx}{\columnwidth}{@{}c@{\hspace{3pt}}l l>{\raggedright\arraybackslash}X>{\raggedright\arraybackslash}X>{\raggedright\arraybackslash}X@{}}
\toprule
 & & & \multicolumn{3}{c}{\textbf{Testing}} \\
\cmidrule(l){4-6}
 & \textbf{Setting} & \textbf{Training(seen)} & \textbf{Easy} & \textbf{Medium} & \textbf{Hard} \\
\midrule
\multirow{3}{*}{\rotatebox[origin=c]{90}{\tiny \VSR{}}} & Background & S & S, new mix & half U & U \\
 & Lighting & 0.8--1.25 & 0.7--0.8 or 1.25--1.4 & 0.35--0.55 or 1.5--1.7 & 0.27--0.35 or 1.7--1.95 \\
 & Clutter & 1--2, S & 3, S & 4--5, half U & 5--6, U \\
\midrule
\multirow{2}{*}{\rotatebox[origin=c]{90}{\tiny \SSU{}}} & Synonym & S & S, new sentence & U & U, longest form \\
 & Flip & reference edit & reference edit & + goal edit or U wording & U wording; goal optional \\
\midrule
\multirow{2}{*}{\rotatebox[origin=c]{90}{\tiny \OCD{}}} & Near gap & 0.5--4 & 5--6.5 & 8--12 & 12--16 \\
 & Far gap & 4--8 & 8--10 & 12--16 & 16--20 \\
\midrule
\multirow{2}{*}{\rotatebox[origin=c]{90}{\tiny \SCR{}}} & Extra bowls/cans & 0--1 & +1 & +2 & +2 \\
 & Anchor move & one anchor & new target & new target & $\geq$14\,cm; new target \\
\bottomrule
\end{tabularx}
\vspace{-5pt}
\end{table}

\subsection{The hierarchical 3DSG}
\label{sec:representation}

\begin{figure*}[t]
\centering
\includegraphics[width=\textwidth]{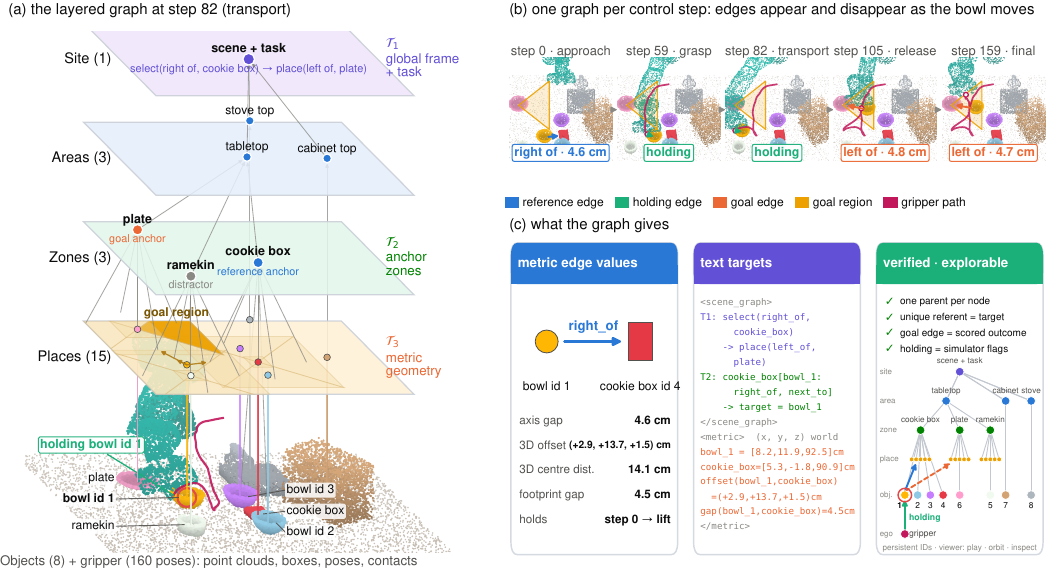}
\caption{\textbf{Every trajectory is a hierarchical 3DSG.} (a) Three tiers connect task structure to objects and the gripper trajectory. (b) Reference, holding, and goal edges track manipulation with measured spatial values. (c) Each edge supplies scoring measurements and serialized supervision targets. Shown: select the bowl right of the cookie box and place it left of the plate.} \vspace{-5pt}
\label{fig:teaser_hier}
\end{figure*}

Every layout, demonstration step, and evaluated rollout carries a directed 3DSG (Fig.~\ref{fig:teaser_hier}). Object nodes store identity, pose, size, and bounding-box centres in cm. Relation edges store directional offsets, footprint gaps (the horizontal separation between bounding boxes), and centre distances. Contact relations such as \emph{on} are scored by contact and support. Policies receive only images, the instruction, and the robot state.

\noindent \textbf{From layout hierarchy to trajectory graphs.}
\label{sec:trajectory_graph}
A rollout of horizon $T$ is a sequence of directed graphs $\mathcal{G}_{0:T}=\{G_t=(V_t,E_t)\}_{t=0}^{T}$ sampled at 20\,Hz, where $\mathbf{x}_t$ denotes the simulator state at step $t$. Nodes span six layers, $V_{\text{site}}$, $V_{\text{area}}$, $V_{\text{zone}}$, $V_{\text{place}}$, $V_{\text{obj}}$, and $V_{\text{eef}}$, grouped into the three tiers of Fig.~\ref{fig:teaser_hier}(a): $\mathcal{T}_1$ holds the site and task, $\mathcal{T}_2$ the anchor zones, and $\mathcal{T}_3$ the places, objects, and end effectors, with areas linking $\mathcal{T}_1$ to $\mathcal{T}_2$. Persistent IDs link the same node across steps. Each object node $v\in V_{\text{obj}}$ stores its state $(\mathbf{p}_t,\mathbf{R}_t,\mathbf{b}_t)$: position, orientation, and bounding box. Directed edges $e=(u,v)\in E_t$ carry typed attributes (Fig.~\ref{fig:teaser_hier}b):
\begin{itemize}
    \item \emph{Spatial edges} ($u,v\in V_{\text{obj}}$) store the active predicates $\{r : r(u,v;\mathbf{x}_t)=1\}$ and the metric vector $\mathbf{m}_t(u,v)=(\Delta\mathbf{p}_t,d^{\text{ctr}}_t,g^{\text{fp}}_t)$: 3D offset, centre distance, and footprint gap. Reference edges are the spatial edges from each candidate to the named anchor.
    \item \emph{Interaction edges} record the grasp state $\text{holding}(h,c)\in\{0,1\}$ of end effector $h\in V_{\text{eef}}$ and candidate $c$, and the placement state $\text{goal}(c^\ast,a_{\text{goal}})\in\{0,1\}$ of the target $c^\ast$ and goal anchor $a_{\text{goal}}$.
\end{itemize}
The scores of Sec.~\ref{sec:protocol} are read from these edges: $S_i$ from the first holding edge and $C_i$ from the final goal edge. Each edge also yields serialized supervision targets (Fig.~\ref{fig:teaser_hier}c). Fields, serialization, and the interactive viewer are detailed in the supplement (Secs.~\ref{sec:supp_graph_fields}--\ref{sec:supp_trajectory}).



\section{The \ours{} Benchmark}
\label{sec:benchmark}

\subsection{Data curation}
\label{sec:tasks}
\label{sec:franka}
\label{sec:gr1}

\begin{figure}[t]
\centering
\resizebox{\columnwidth}{!}{
\begin{tikzpicture}[x=1cm,y=1cm,font=\scriptsize]
\colorlet{orgtrain}{blue!32}
\colorlet{orghold}{orange!85!red}
\definecolor{orgfranka}{HTML}{5E4B8B}
\def\cs{0.29}
\def\orgF{\fontsize{6}{7}\selectfont}
\node[anchor=west,inner sep=0pt,font=\scriptsize\bfseries] at (0,3.72) {Relation cells};
\fill[orgtrain] (1.92,3.65) rectangle ++(.15,.13);
\node[anchor=west,inner sep=1.5pt,font=\orgF] at (2.07,3.715) {train};
\fill[orghold] (2.86,3.65) rectangle ++(.15,.13);
\node[anchor=west,inner sep=1.5pt,font=\orgF] at (3.01,3.715) {held out};
\foreach \r/\lab in {0/left of,1/right of,2/in front of,3/behind,4/nearest to,5/between,6/next to,7/on}{
  \node[anchor=east,inner sep=1pt,font=\orgF] at (1.02,{3.22-\r*\cs-\cs/2}) {\lab};
}
\def\orggrid#1#2{%
  \foreach \r/\pat in {#2}{
    \foreach \c in {0,...,4}{
      \StrChar{\pat}{\the\numexpr\c+1\relax}[\orgchar]
      \def\orgT{T}\ifx\orgchar\orgT\def\orgfill{orgtrain}\else\def\orgfill{orghold}\fi
      \fill[\orgfill] ({#1+\c*\cs+.02},{3.22-\r*\cs-.02}) rectangle ++(\cs-.04,-\cs+.04);
    }
  }
  \foreach \c/\lab in {0/left,1/right,2/front,3/behind,4/on}{
    \node[anchor=east,rotate=55,inner sep=1pt,font=\orgF] at ({#1+\c*\cs+.21},.86) {\lab};
  }
}
\orggrid{1.08}{0/NTNTT,1/TNTNT,2/TNNTT,3/TTTNN,4/TTTTN,5/NTTTT,6/TNTTT,7/TTTNT}
\orggrid{2.80}{0/NTNTT,1/TNTNT,2/TNNTT,3/NTTNT,4/TTTNT,5/TNTTT}
\node[anchor=base,font=\orgF] at ({1.08+2.5*\cs},3.30) {\textbf{Franka}\, 28\,/\,12};
\node[anchor=base,font=\orgF] at ({2.80+2.5*\cs},3.30) {\textbf{GR1}\, 20\,/\,10};
\node[align=center,font=\orgF,text=black!65] at ({2.80+2.5*\cs},1.19) {same cells in\\[-1pt]each of 12 tasks};
\node[font=\orgF,text=black!65] at (2.66,-.05) {rows: reference relation \enspace columns: goal relation};
\node[anchor=west,inner sep=0pt,font=\scriptsize\bfseries] at (4.55,3.72) {Training demonstrations};
\begin{scope}[shift={(6.5,1.80)}]
\path[fill=black!50,draw=white,line width=.5pt] (90.000000:1.04) arc (90.000000:14.726757:1.04) -- (14.726757:0.52) arc (14.726757:90.000000:0.52) -- cycle;
\node[text=white,font=\fontsize{6}{7}\selectfont\bfseries] at (52.363379:0.780) {Base};
\path[fill=black!18,draw=white,line width=.5pt] (90.000000:1.58) arc (90.000000:14.726757:1.58) -- (14.726757:1.04) arc (14.726757:90.000000:1.04) -- cycle;
\node[font=\fontsize{6}{7}\selectfont] at (52.363379:1.310) {7,966};
\path[fill=orgfranka] (89.500000:1.71) arc (89.500000:37.405113:1.71) -- (37.405113:1.615) arc (37.405113:89.500000:1.615) -- cycle;
\path[fill=white,draw=orgfranka,line width=.3pt] (36.905113:1.698) arc (36.905113:14.226757:1.698) -- (14.226757:1.627) arc (14.226757:36.905113:1.627) -- cycle;
\path[fill=dimVSR!85,draw=white,line width=.5pt] (14.726757:1.04) arc (14.726757:-60.442543:1.04) -- (-60.442543:0.52) arc (-60.442543:14.726757:0.52) -- cycle;
\node[text=white,font=\fontsize{6}{7}\selectfont\bfseries] at (-22.857893:0.780) {VSR};
\path[fill=dimVSR!22,draw=white,line width=.5pt] (14.726757:1.58) arc (14.726757:-22.957111:1.58) -- (-22.957111:1.04) arc (-22.957111:14.726757:1.04) -- cycle;
\node[font=\fontsize{6}{7}\selectfont] at (-4.115177:1.310) {3,988};
\path[fill=orgfranka] (14.226757:1.71) arc (14.226757:-11.617933:1.71) -- (-11.617933:1.615) arc (-11.617933:14.226757:1.615) -- cycle;
\path[fill=white,draw=orgfranka,line width=.3pt] (-12.117933:1.698) arc (-12.117933:-23.457111:1.698) -- (-23.457111:1.627) arc (-23.457111:-12.117933:1.627) -- cycle;
\path[fill=dimVSR!42,draw=white,line width=.5pt] (-22.957111:1.58) arc (-22.957111:-60.442543:1.58) -- (-60.442543:1.04) arc (-60.442543:-22.957111:1.04) -- cycle;
\node[font=\fontsize{6}{7}\selectfont] at (-41.699827:1.310) {3,967};
\path[fill=orgfranka] (-23.457111:1.71) arc (-23.457111:-49.103365:1.71) -- (-49.103365:1.615) arc (-49.103365:-23.457111:1.615) -- cycle;
\path[fill=white,draw=orgfranka,line width=.3pt] (-49.603365:1.698) arc (-49.603365:-60.942543:1.698) -- (-60.942543:1.627) arc (-60.942543:-49.603365:1.627) -- cycle;
\path[fill=dimSSU!85,draw=white,line width=.5pt] (-60.442543:1.04) arc (-60.442543:-131.860465:1.04) -- (-131.860465:0.52) arc (-131.860465:-60.442543:0.52) -- cycle;
\node[text=white,font=\fontsize{6}{7}\selectfont\bfseries] at (-96.151504:0.780) {SSU};
\path[fill=dimSSU!22,draw=white,line width=.5pt] (-60.442543:1.58) arc (-60.442543:-98.079164:1.58) -- (-98.079164:1.04) arc (-98.079164:-60.442543:1.04) -- cycle;
\node[font=\fontsize{6}{7}\selectfont] at (-79.260854:1.310) {3,983};
\path[fill=orgfranka] (-60.942543:1.71) arc (-60.942543:-86.739986:1.71) -- (-86.739986:1.615) arc (-86.739986:-60.942543:1.615) -- cycle;
\path[fill=white,draw=orgfranka,line width=.3pt] (-87.239986:1.698) arc (-87.239986:-98.579164:1.698) -- (-98.579164:1.627) arc (-98.579164:-87.239986:1.627) -- cycle;
\path[fill=dimSSU!42,draw=white,line width=.5pt] (-98.079164:1.58) arc (-98.079164:-131.860465:1.58) -- (-131.860465:1.04) arc (-131.860465:-98.079164:1.04) -- cycle;
\node[font=\fontsize{6}{7}\selectfont] at (-114.969815:1.310) {3,575};
\path[fill=orgfranka] (-98.579164:1.71) arc (-98.579164:-120.521287:1.71) -- (-120.521287:1.615) arc (-120.521287:-98.579164:1.615) -- cycle;
\path[fill=white,draw=orgfranka,line width=.3pt] (-121.021287:1.698) arc (-121.021287:-132.360465:1.698) -- (-132.360465:1.627) arc (-132.360465:-121.021287:1.627) -- cycle;
\path[fill=dimOCD!85,draw=white,line width=.5pt] (-131.860465:1.04) arc (-131.860465:-199.498661:1.04) -- (-199.498661:0.52) arc (-199.498661:-131.860465:0.52) -- cycle;
\node[text=white,font=\fontsize{6}{7}\selectfont\bfseries] at (-165.679563:0.780) {OCD};
\path[fill=dimOCD!22,draw=white,line width=.5pt] (-131.860465:1.58) arc (-131.860465:-165.821303:1.58) -- (-165.821303:1.04) arc (-165.821303:-131.860465:1.04) -- cycle;
\node[font=\fontsize{6}{7}\selectfont] at (-148.840884:1.310) {3,594};
\path[fill=orgfranka] (-132.360465:1.71) arc (-132.360465:-154.482125:1.71) -- (-154.482125:1.615) arc (-154.482125:-132.360465:1.615) -- cycle;
\path[fill=white,draw=orgfranka,line width=.3pt] (-154.982125:1.698) arc (-154.982125:-166.321303:1.698) -- (-166.321303:1.627) arc (-166.321303:-154.982125:1.627) -- cycle;
\path[fill=dimOCD!42,draw=white,line width=.5pt] (-165.821303:1.58) arc (-165.821303:-199.498661:1.58) -- (-199.498661:1.04) arc (-199.498661:-165.821303:1.04) -- cycle;
\node[font=\fontsize{6}{7}\selectfont] at (-182.659982:1.310) {3,564};
\path[fill=orgfranka] (-166.321303:1.71) arc (-166.321303:-188.159483:1.71) -- (-188.159483:1.615) arc (-188.159483:-166.321303:1.615) -- cycle;
\path[fill=white,draw=orgfranka,line width=.3pt] (-188.659483:1.698) arc (-188.659483:-199.998661:1.698) -- (-199.998661:1.627) arc (-199.998661:-188.659483:1.627) -- cycle;
\path[fill=dimSCR!85,draw=white,line width=.5pt] (-199.498661:1.04) arc (-199.498661:-270.000000:1.04) -- (-270.000000:0.52) arc (-270.000000:-199.498661:0.52) -- cycle;
\node[text=white,font=\fontsize{6}{7}\selectfont\bfseries] at (-234.749331:0.780) {SCR};
\path[fill=dimSCR!22,draw=white,line width=.5pt] (-199.498661:1.58) arc (-199.498661:-236.180902:1.58) -- (-236.180902:1.04) arc (-236.180902:-199.498661:1.04) -- cycle;
\node[font=\fontsize{6}{7}\selectfont] at (-217.839782:1.310) {3,882};
\path[fill=orgfranka] (-199.998661:1.71) arc (-199.998661:-224.841724:1.71) -- (-224.841724:1.615) arc (-224.841724:-199.998661:1.615) -- cycle;
\path[fill=white,draw=orgfranka,line width=.3pt] (-225.341724:1.698) arc (-225.341724:-236.680902:1.698) -- (-236.680902:1.627) arc (-236.680902:-225.341724:1.627) -- cycle;
\path[fill=dimSCR!42,draw=white,line width=.5pt] (-236.180902:1.58) arc (-236.180902:-270.000000:1.58) -- (-270.000000:1.04) arc (-270.000000:-236.180902:1.04) -- cycle;
\node[font=\fontsize{6}{7}\selectfont] at (-253.090451:1.310) {3,579};
\path[fill=orgfranka] (-236.680902:1.71) arc (-236.680902:-258.660822:1.71) -- (-258.660822:1.615) arc (-258.660822:-236.680902:1.615) -- cycle;
\path[fill=white,draw=orgfranka,line width=.3pt] (-259.160822:1.698) arc (-259.160822:-270.500000:1.698) -- (-270.500000:1.627) arc (-270.500000:-259.160822:1.627) -- cycle;
\node[align=center,font=\scriptsize] at (0,0) {\textbf{38,098}\\\fontsize{6}{7}\selectfont demos};
\end{scope}
\input{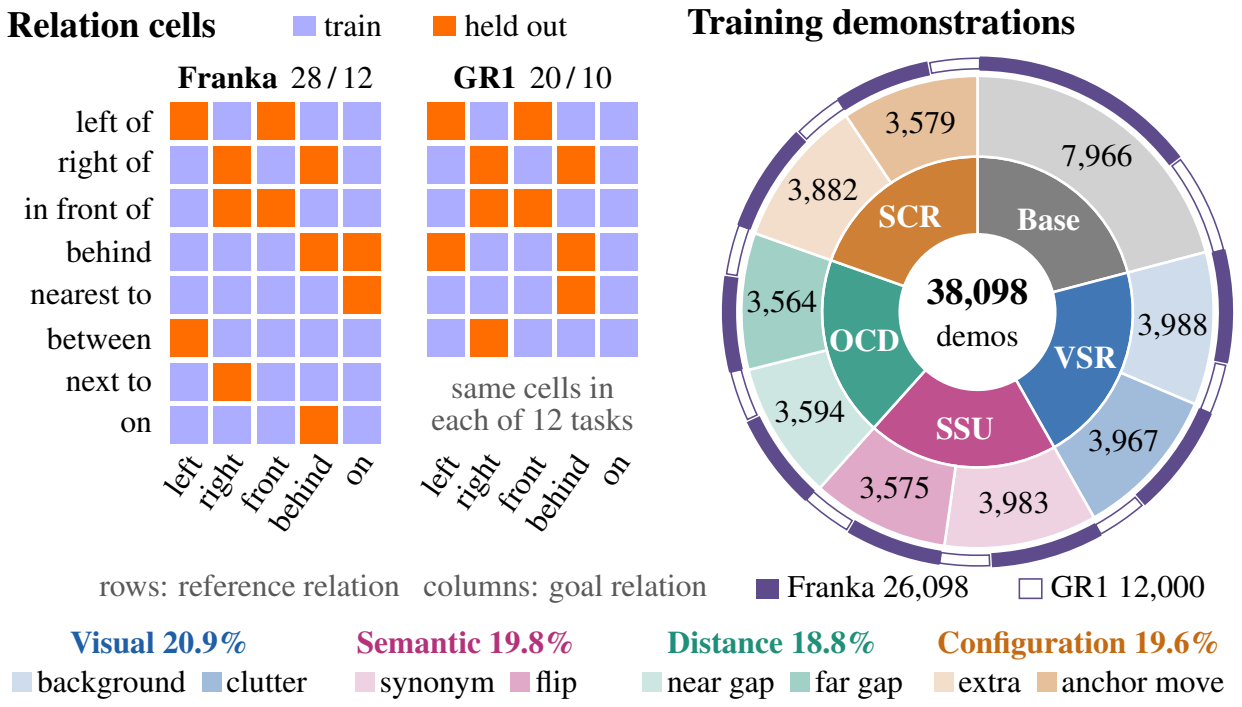}
\end{tikzpicture}}
\caption{\textbf{Benchmark organization and training distribution.} Left: training and held-out relation cells on Franka and on GR1, whose split is the same in each of its twelve tasks. Right: sector areas are demonstration counts over both embodiments. The inner ring groups baseline and the four dimensions, the middle ring splits each dimension into its two sub-factors, and the outer ring splits each sub-factor into Franka (solid) and GR1 (hollow).}
\vspace{-5pt}
\label{fig:benchmark_organization}
\end{figure}

\ours{} comprises two subsets, \oursF{} and \oursG{}, built with one recipe (Fig.~\ref{fig:benchmark_organization}). Both use the task template of Sec.~\ref{sec:template}, hold out about 30\% of the relation cells, and generate demonstrations for the baseline and all eight sub-factors at the training settings of Table~\ref{tab:evaluation_protocol}. Both keep only demonstrations that pass the evaluation success rule, and both have the same mix: about one fifth baseline (21.3\% on Franka, 20.0\% on GR1) and the rest spread evenly over the sub-factors (Fig.~\ref{fig:benchmark_organization}, right, and Supplementary Table~\ref{tab:training_data}). The subsets differ in the robot and scene, the relation vocabulary, the demonstration generator, and the amount of data (Supplementary Table~\ref{tab:embodiments}).

\noindent\textbf{\oursF{}.}
A Franka Panda arm selects among three identical bowls on the LIBERO tabletop. Eight reference and five goal relations define 40 relation cells, 28 for training and 12 held out, with ten layouts per training cell. A MimicGen-style replay generates the baseline demonstrations and a SkillGen-style planner~\cite{skillgen} the perturbed ones, 26,098 in total. Supplementary Sec.~\ref{sec:supp_construction} details the construction.

\noindent\textbf{\oursG{}.}
A Fourier GR1 humanoid selects among three identical cans on a RoboCasa kitchen counter~\cite{robocasa}. Six reference and five goal relations define 30 relation cells, 20 for training and 10 held out. To vary the anchor objects, the same cells are repeated in twelve tasks built from the RoboCasa GR1 pick-and-place tasks (360 cells, 120 held out). A scripted planner generates 12,000 demonstrations, 1,000 per task. Supplementary Sec.~\ref{sec:supp_gr1} details the tasks.

\subsection{Evaluation protocol}
\label{sec:protocol}

\noindent\textbf{Scene variants and difficulty levels.}
A \emph{base scene} fixes objects, layout, and instruction, and each of its \emph{scene variants} applies one of the eight sub-factors (Sec.~\ref{sec:dimensions}) as the primary change. Four \emph{difficulty levels} set the strength of the change and how many changes are composed. \emph{Seen} reuses training layouts and settings in training cells. The other levels use new layouts in training and held-out cells. \emph{Easy} applies the primary change alone at three strengths, L1--L3, which take the easy, medium, and hard settings of Table~\ref{tab:evaluation_protocol}. \emph{Medium} adds one companion change at medium settings and \emph{hard} adds two to four at hard settings, so comparing L2 with medium and L3 with hard separates strength from composition. Seeded schedules balance the companions and exclude incompatible pairs.

\noindent\textbf{Evaluation budget.}
Every scene is evaluated once, from one frozen start state. On \oursF{}, each of the six conditions (seen, L1--L3, medium, hard) holds 125 scenes for each of the eight variants: 6 conditions $\times$ 8 variants $\times$ 125 scenes $=$ 6,000 rollouts per checkpoint. On \oursG{}, each task evaluates five training and five held-out cells with one base scene each, so seen has 60 base scenes (training cells only) and every other level has 120. Unlike Franka, each GR1 base scene is also evaluated without a change. Seen, L1, medium, and hard therefore have 9 variants per base scene (540 or 1,080 rollouts), while L2 and L3 reuse the medium and hard scenes with the companions removed and have 8 (960 rollouts each), 5,700 rollouts per checkpoint in total. The scripted planner solves every GR1 evaluation episode.

\noindent\textbf{Metrics.}
Each rollout is scored from its scene graph. \emph{Selection} $S_i=1$ if the first lifted object is the target. \emph{Placement} $C_i=1$ if the target ends in the goal relation (on GR1, also upright, released, and at rest). \emph{Disturbance} $D_i=1$ if another candidate or an anchor ends more than 3\,cm from its start or tilted by over 30$^\circ$ (on GR1, moved over 2\,cm, clutter included). The \emph{relational success rate} (RSR) over $N$ rollouts is
\begin{equation}
    \mathrm{RSR}=\frac{1}{N}\sum_i S_iC_i(1-D_i),
\end{equation}
so a rollout with $D_i=1$ scores zero even if the target is placed correctly. $D_i$ verifies the anchors, which $C_i$ alone does not: pushing the plate next to the bowl could satisfy the goal relation. On GR1, which does not record the first lift, a wrong pick fails through $D_i$ because the lifted can is moved. Unlike LIBERO success, RSR thus fails wrong first lifts and disturbed scenes. It is the score in Tables~\ref{tab:main_results} and~\ref{tab:main_results_gr1} and Finding~4. The \emph{selection rate} $\frac{1}{N}\sum_i S_i$ (Findings~2, 3, 5) and the \emph{placement rate} among correct selections $\sum_i S_iC_i/\sum_i S_i$ (Finding~5) show where rollouts fail. Intervals are 95\% scene-clustered bootstrap intervals.

\section{Experiments}
\label{sec:experiments}

We evaluate eleven policies from five families on \oursF{} (Tables~\ref{tab:main_results_dim} and~\ref{tab:main_results}), each zero-shot from its released LIBERO checkpoint and after fine-tuning on our demonstrations, and six policies covering the five families on \oursG{} (Table~\ref{tab:main_results_gr1}). All policies use the interface, scorer, and metrics of Sec.~\ref{sec:protocol}. Finding~1 assesses overall generalization on Franka. Findings~2--5 analyze specific spatial behaviors on Franka with seven policies that cover all five families (Supplementary Sec.~\ref{sec:supp_policy_coverage}). Finding~6 tests whether these patterns hold on GR1.

\begin{table}[t]
\centering
\scriptsize
\setlength{\tabcolsep}{2.5pt}
\renewcommand{\arraystretch}{1.0}
\caption{\textbf{Franka trained results by dimension (RSR, \%).} Seen and easy (mean of L1--L3) per changed dimension. Bold: column best. Underlined: each policy's lowest easy score. Per level: Supplementary Table~\ref{tab:main_results_dim_supp}.}
\resizebox{\columnwidth}{!}{%
\begin{tabular}{@{}ll cc cc cc cc@{}}
\toprule
& & \multicolumn{2}{c}{\VSR{}} & \multicolumn{2}{c}{\SSU{}} & \multicolumn{2}{c}{\OCD{}} & \multicolumn{2}{c}{\SCR{}} \\
\cmidrule(lr){3-4} \cmidrule(lr){5-6} \cmidrule(lr){7-8} \cmidrule(lr){9-10}
\textbf{Fam.} & \textbf{Policy} & seen & easy & seen & easy & seen & easy & seen & easy \\
\midrule
\multirow{3}{*}{Gen.} & $\pi_{0.5}$~\cite{pi05} & 86.0 & 66.0 & 86.4 & \underline{57.3} & 82.8 & 72.7 & 80.4 & 76.8 \\
 & GR00T N1.7~\cite{grootn17} & 87.2 & 57.1 & 88.0 & \underline{49.3} & \textbf{90.8} & 66.7 & 85.2 & 66.8 \\
 & OpenVLA-OFT~\cite{openvlaoft} & 77.2 & 19.9 & 58.0 & \underline{14.5} & 59.2 & 14.9 & 58.8 & 16.0 \\
\midrule
\multirow{2}{*}{Geo.} & GAM~\cite{gam} & 30.4 & 6.3 & 21.2 & \underline{2.7} & 21.2 & 3.7 & 16.8 & 4.3 \\
 & Spatial Forcing~\cite{spatialforcing} & 72.4 & 22.7 & 49.6 & \underline{14.5} & 54.0 & 20.2 & 46.8 & 18.0 \\
\midrule
\multirow{2}{*}{WM} & LaWAM~\cite{lawam} & 89.6 & 61.2 & 89.2 & \underline{57.6} & 88.8 & 69.1 & 81.6 & 76.4 \\
 & Fast-WAM~\cite{fastwam} & 61.6 & 13.1 & 42.4 & \underline{9.7} & 49.6 & 12.9 & 46.8 & 10.3 \\
\midrule
\multirow{2}{*}{Rea.} & MolmoAct2~\cite{molmoact2} & 83.2 & 62.9 & 81.2 & \underline{55.5} & 76.8 & 61.6 & 76.8 & 71.5 \\
 & InstructVLA~\cite{instructvla} & 79.2 & 45.2 & 82.0 & \underline{39.7} & 73.2 & 53.3 & 72.8 & 53.7 \\
\midrule
\multirow{2}{*}{RL} & $\pi_{\mathrm{RL}}$~\cite{pirl} & \textbf{92.8} & \textbf{72.4} & \textbf{94.4} & \underline{\textbf{62.5}} & 90.0 & \textbf{74.8} & \textbf{89.2} & \textbf{81.7} \\
 & SimpleVLA-RL~\cite{simplevlarl} & 78.0 & 17.9 & 57.2 & \underline{11.3} & 58.8 & 15.5 & 56.4 & 15.5 \\
\bottomrule
\end{tabular}}
\label{tab:main_results_dim}
\end{table}

\providecommand{\running}{\hl{running}}

\begin{table}[t]
\centering
\scriptsize
\setlength{\tabcolsep}{2pt}
\renewcommand{\arraystretch}{1.1}
\caption{\textbf{Franka policy comparison (\%).} LIBERO-Spatial uses published success; our scores use RSR. 0-shot averages six conditions; trained uses our demonstrations. Gen./Geo./WM/Rea./RL: generalist/geometry/world model/reasoning/reinforcement learning. Conditions: Sec.~\ref{sec:protocol}; each column has 1,000 rollouts (95\% interval at most $\pm$3.1 points).}

\resizebox{\columnwidth}{!}{%
\begin{tabular}{@{}llc c cccccc@{}}
\toprule
& & \textbf{LIBERO} & \multicolumn{7}{c}{\textbf{\ours{} (Franka)}} \\
\cmidrule(lr){4-10}
& & & \textbf{0-shot} & \multicolumn{6}{c}{\textbf{trained}} \\
\cmidrule(lr){4-4} \cmidrule(lr){5-10}
\noalign{\vskip-3pt}
& & & & & \multicolumn{3}{c}{easy} & & \\[-3pt]
\cmidrule(lr){6-8}
\textbf{Fam.} & \textbf{Policy} & Spatial & avg. & seen & L1 & L2 & L3 & med. & hard \\
\midrule
\multirow{3}{*}{Gen.} & $\pi_{0.5}$~\cite{pi05} & 98.8 & 2.7 & 83.9 & 75.1 & 67.6 & 61.9 & 56.7 & 21.2 \\
 & GR00T N1.7~\cite{grootn17} & 97.7 & 0.9 & 87.8 & 67.7 & 60.2 & 52.0 & 50.0 & 18.7 \\
 & OpenVLA-OFT~\cite{openvlaoft} & 97.6 & 2.9 & 63.3 & 18.5 & 15.6 & 14.9 & 11.8 & 7.0 \\
\midrule
\multirow{2}{*}{Geo.} & GAM~\cite{gam} & 98.6 & 0.1 & 22.4 & 4.7 & 4.1 & 4.0 & 4.0 & 2.7 \\
 & Spatial Forcing~\cite{spatialforcing} & 99.4 & 1.7 & 55.7 & 20.2 & 18.6 & 17.8 & 17.0 & 10.0 \\
\midrule
\multirow{2}{*}{WM} & LaWAM~\cite{lawam} & 98.4 & 2.2 & 87.3 & 73.9 & 66.2 & 58.1 & 51.9 & 13.8 \\
 & Fast-WAM~\cite{fastwam} & 98.2 & 1.1 & 50.1 & 13.1 & 11.4 & 10.0 & 7.5 & 3.8 \\
\midrule
\multirow{2}{*}{Rea.} & MolmoAct2~\cite{molmoact2} & 97.8 & 3.4 & 79.5 & 68.3 & 63.4 & 56.9 & 48.9 & 20.2 \\
 & InstructVLA~\cite{instructvla} & 97.3 & 0.7 & 76.8 & 54.4 & 47.1 & 42.5 & 36.9 & 12.1 \\
\midrule
\multirow{2}{*}{RL} & $\pi_{\mathrm{RL}}$~\cite{pirl} & 99.6 & 3.1 & 91.6 & 79.0 & 73.9 & 65.7 & 61.5 & 25.2 \\
 & SimpleVLA-RL~\cite{simplevlarl} & 99.4 & 0.3 & 62.6 & 15.6 & 15.4 & 14.1 & 11.5 & 7.5 \\
\bottomrule
\end{tabular}}

\label{tab:main_results}
\vspace{-4pt}
\end{table}

\subsection{Finding 1: LIBERO-Spatial success does not guarantee spatial generalization}
\label{subsec:exp_levels}
\label{subsec:finding_rank}
Does near-perfect LIBERO-Spatial success imply reliable performance under spatial variation? Each condition pools all four dimensions. The trained Franka columns of Table~\ref{tab:main_results} show that policies with similarly high LIBERO-Spatial scores differ substantially on easy scenes, even after fine-tuning on our demonstrations. All eleven policies also perform substantially worse on hard than on seen scenes. These comparisons reveal differences in generalization that near-ceiling LIBERO-Spatial scores leave unresolved. By dimension (Table~\ref{tab:main_results_dim}), \SSU{} gives the lowest easy score for all eleven policies. For the six policies above 75\% on seen, the seen-to-easy loss is largest on \SSU{} (26--42 points) and smallest on \SCR{} (4--19). On seen, the four policies at 50--65\% reach 62--78\% under \VSR{} but only 42--59\% elsewhere. GAM is the sharpest case (98.6\% on LIBERO-Spatial, 22.4\% on seen, at most 4.7\% elsewhere), suggesting a fit to LIBERO-Spatial's fixed geometry. The zero-shot average summarizes overall transfer rather than serving as a level-matched baseline. Subsequent findings examine the contributions of relational selection and placement to the observed gap.
\begin{tcbremark}
\begin{takeaway}
On Franka, near-perfect LIBERO-Spatial success does not guarantee spatial generalization, and training on \ours{} still leaves substantial failures under stronger, composed changes.
\end{takeaway}
\end{tcbremark}

\subsection{Finding 2: relational selection degrades with target--anchor distance}
\label{subsec:finding_acuity}
\begin{figure}[t]
\centering
\def\DistanceResults{%
  \DistanceResult{$\pi_{0.5}$}{13.3}{11.9}{15.1}{-2.7}{-3.6}{-1.9}%
  \DistanceResult{GR00T N1.7}{12.9}{11.5}{15.0}{-2.5}{-3.4}{-1.7}%
  \DistanceResult{OpenVLA-OFT}{nr}{nr}{nr}{-1.4}{-2.5}{-0.4}%
  \DistanceResult{Spatial Forcing}{nr}{nr}{nr}{-0.3}{-1.4}{0.8}%
  \DistanceResult{LaWAM}{11.5}{9.9}{13.4}{-2.8}{-3.7}{-1.9}%
  \DistanceResult{InstructVLA}{7.2}{4.4}{9.2}{-2.9}{-3.8}{-2.0}%
  \DistanceResult{$\pi_{\mathrm{RL}}$}{13.3}{11.8}{15.6}{-2.5}{-3.4}{-1.6}%
}

\def\DistanceGapMin{0}
\def\DistanceGapMax{18}
\def\DistanceGapTicks{0,8,16}
\def\DistanceSlopeMin{-4.3}
\def\DistanceSlopeMax{1.3}
\def\DistanceSlopeTicks{-4,-2,0}
\def\DistanceRowSpacing{0.33} 
\def\DistanceBarHalf{0.095}   

\definecolor{distanceBlue}{HTML}{365FA4}
\definecolor{distanceTeal}{HTML}{087E8B}
\definecolor{distanceGray}{HTML}{737B84}
\def\DistanceMissing{nr}
\def\DistanceRows{0}
\def\DistanceResult#1#2#3#4#5#6#7{\pgfmathtruncatemacro{\DistanceRows}{\DistanceRows+1}}
\DistanceResults
\pgfmathsetmacro{\DistanceBottom}{-(\DistanceRows-1)*\DistanceRowSpacing-0.19}
\def\DistanceGapStart{0.30}
\def\DistanceGapWidth{0.30}
\def\DistanceSlopeStart{0.67}
\def\DistanceSlopeWidth{0.32}
\begin{tikzpicture}[x=\columnwidth,y=1cm,
  every node/.style={font=\sffamily\fontsize{7.5}{8.5}\selectfont,inner sep=0pt},
  distance whisker/.style={black!70,line width=0.5pt}]
  \node[font=\sffamily\fontsize{7.5}{8.5}\selectfont\bfseries]
    at ({\DistanceGapStart+\DistanceGapWidth/2},0.36) {75\% gap $M_{75}$ (cm)};
  \node[font=\sffamily\fontsize{7.5}{8.5}\selectfont\bfseries]
    at ({\DistanceSlopeStart+\DistanceSlopeWidth/2},0.36) {Selection slope (pp/cm)};
  \foreach \tick in \DistanceGapTicks {
    \pgfmathsetmacro{\xx}{\DistanceGapStart+\DistanceGapWidth*(\tick-\DistanceGapMin)/(\DistanceGapMax-\DistanceGapMin)}
    \draw[black!12,line width=0.35pt] (\xx,0.17) -- (\xx,\DistanceBottom);
    \node[anchor=north] at (\xx,{\DistanceBottom-0.07}) {\tick};
  }
  \foreach \tick in \DistanceSlopeTicks {
    \pgfmathsetmacro{\xx}{\DistanceSlopeStart+\DistanceSlopeWidth*(\tick-\DistanceSlopeMin)/(\DistanceSlopeMax-\DistanceSlopeMin)}
    \draw[black!12,line width=0.35pt] (\xx,0.17) -- (\xx,\DistanceBottom);
    \node[anchor=north] at (\xx,{\DistanceBottom-0.07}) {$\tick$};
  }
  \pgfmathsetmacro{\DistanceGapZero}{\DistanceGapStart+\DistanceGapWidth*(0-\DistanceGapMin)/(\DistanceGapMax-\DistanceGapMin)}
  \pgfmathsetmacro{\DistanceZero}{\DistanceSlopeStart+\DistanceSlopeWidth*(0-\DistanceSlopeMin)/(\DistanceSlopeMax-\DistanceSlopeMin)}

  \def\DistanceBar#1#2#3#4#5#6#7#8#9{%
    \pgfmathsetmacro{\xx}{#4+#5*(#1-#6)/(#7-#6)}%
    \pgfmathsetmacro{\xl}{#4+#5*(#2-#6)/(#7-#6)}%
    \pgfmathsetmacro{\xu}{#4+#5*(#3-#6)/(#7-#6)}%
    \ifdim #2pt<#6pt
      \PackageWarning{finding-distance}{Interval below axis minimum; update axis settings}%
    \fi
    \ifdim #3pt>#7pt
      \PackageWarning{finding-distance}{Interval above axis maximum; update axis settings}%
    \fi
    \fill[#8] (#9,{\yy-\DistanceBarHalf}) rectangle (\xx,{\yy+\DistanceBarHalf});
    \draw[distance whisker] (\xl,\yy) -- (\xu,\yy);
    \draw[distance whisker] (\xl,{\yy-0.05}) -- (\xl,{\yy+0.05});
    \draw[distance whisker] (\xu,{\yy-0.05}) -- (\xu,{\yy+0.05});
  }
  \def\DistanceRowIndex{0}
  \def\DistanceResult#1#2#3#4#5#6#7{%
    \pgfmathsetmacro{\yy}{-\DistanceRowIndex*\DistanceRowSpacing}%
    \node[anchor=east] at ({\DistanceGapStart-0.02},\yy) {#1};
    \def\DistanceValue{#2}%
    \ifx\DistanceValue\DistanceMissing
      \node[anchor=west,text=distanceGray] at ({\DistanceGapZero+0.012},\yy) {n.r.};
    \else
      \DistanceBar{#2}{#3}{#4}{\DistanceGapStart}{\DistanceGapWidth}{\DistanceGapMin}{\DistanceGapMax}{distanceBlue!75}{\DistanceGapZero}%
    \fi
    \def\DistanceValue{#5}%
    \ifx\DistanceValue\DistanceMissing
      \node[anchor=east,text=distanceGray] at ({\DistanceZero-0.012},\yy) {n.r.};
    \else
      \def\DistanceSlopeColor{distanceGray!60}%
      \ifdim #7pt<0pt \def\DistanceSlopeColor{distanceTeal!80}\fi
      \DistanceBar{#5}{#6}{#7}{\DistanceSlopeStart}{\DistanceSlopeWidth}{\DistanceSlopeMin}{\DistanceSlopeMax}{\DistanceSlopeColor}{\DistanceZero}%
    \fi
    \pgfmathtruncatemacro{\DistanceRowIndex}{\DistanceRowIndex+1}%
  }
  \DistanceResults
  \draw[black!60,line width=0.45pt] (\DistanceGapZero,0.17) -- (\DistanceGapZero,\DistanceBottom);
  \draw[black!60,line width=0.45pt] (\DistanceZero,0.17) -- (\DistanceZero,\DistanceBottom);
\end{tikzpicture}
\caption{\textbf{Distance tolerance and selection slope on Franka.} Bars: estimates; whiskers: 95\% intervals. Teal: slope interval below zero; n.r.: no estimate reported.}
\label{fig:f2_distance}
\vspace{-4pt}
\end{figure}
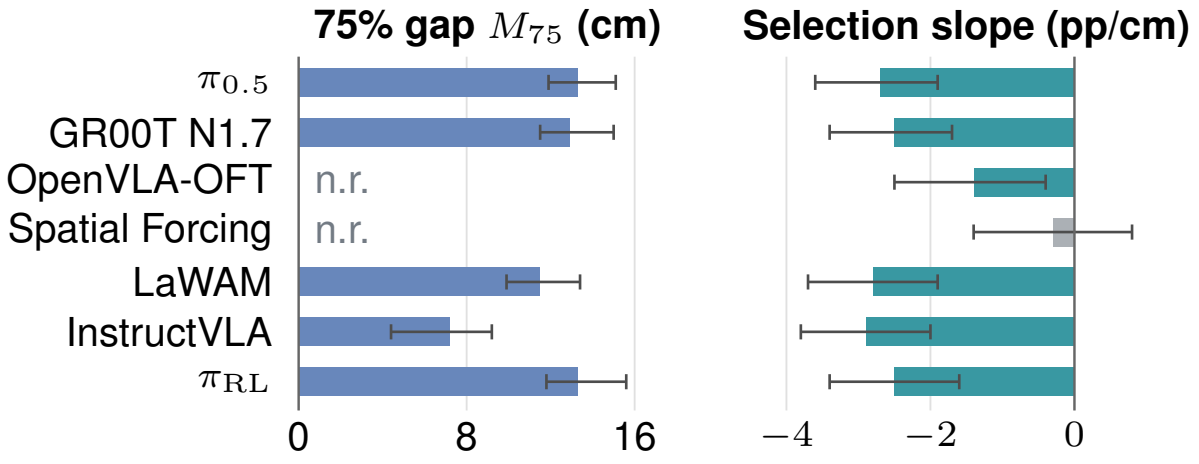

How far beyond the training gaps does relational selection hold? Training gaps reach 8\,cm; the test levels extend them to 20\,cm (\OCD{}, Table~\ref{tab:evaluation_protocol}). Using the scene graph's measured target--anchor gaps, we fit a logistic regression of selection ($S_i=1$) against the gap, controlling for whether a distractor is nearer, with scene-clustered uncertainty. Fig.~\ref{fig:f2_distance} reports two quantities per policy: $M_{75}$, the gap where fitted selection falls to 75\%, and the slope, the loss in selection per additional centimetre at that point (full estimates in Table~\ref{tab:f2_acuity}, supplement). $M_{75}$ is reported only when the slope interval lies below zero.

\noindent\textbf{Result.}
The policies fall into three groups. For $\pi_{0.5}$, $\pi_{\mathrm{RL}}$, GR00T N1.7, and LaWAM, each additional centimetre costs 2.5--2.8 points of selection, and selection falls to 75\% at 11.5--13.3\,cm, only 3.5--5.3\,cm beyond the largest training gap. InstructVLA loses selection at the same rate (2.9 points per cm) but reaches 75\% at 7.2\,cm, inside the training range: the slope is shared, and the policies differ in where the decline starts. Spatial Forcing shows almost no decline ($-0.3$ points per cm, interval including zero) and OpenVLA-OFT only a shallow one ($-1.4$), but this is a floor, not tolerance: their selection is 32.5--59.7\% for every relation (Fig.~\ref{fig:f5_relations}a), well below the other policies, so it never reaches 75\% and has little room to fall with distance.
\begin{tcbremark}
\begin{takeaway}
Policies that select reliably do so only near the trained gaps: selection drops by about 2.5--3 points per centimetre and reaches 75\% within about 5\,cm of the training range. A flat distance curve signals a policy that selects poorly at every gap, so distance sensitivity must be read together with the selection level.
\end{takeaway}
\end{tcbremark}
\subsection{Finding 3: old-target persistence is policy-dependent}
\label{subsec:finding_placement}
\label{subsec:finding_target_updates} 

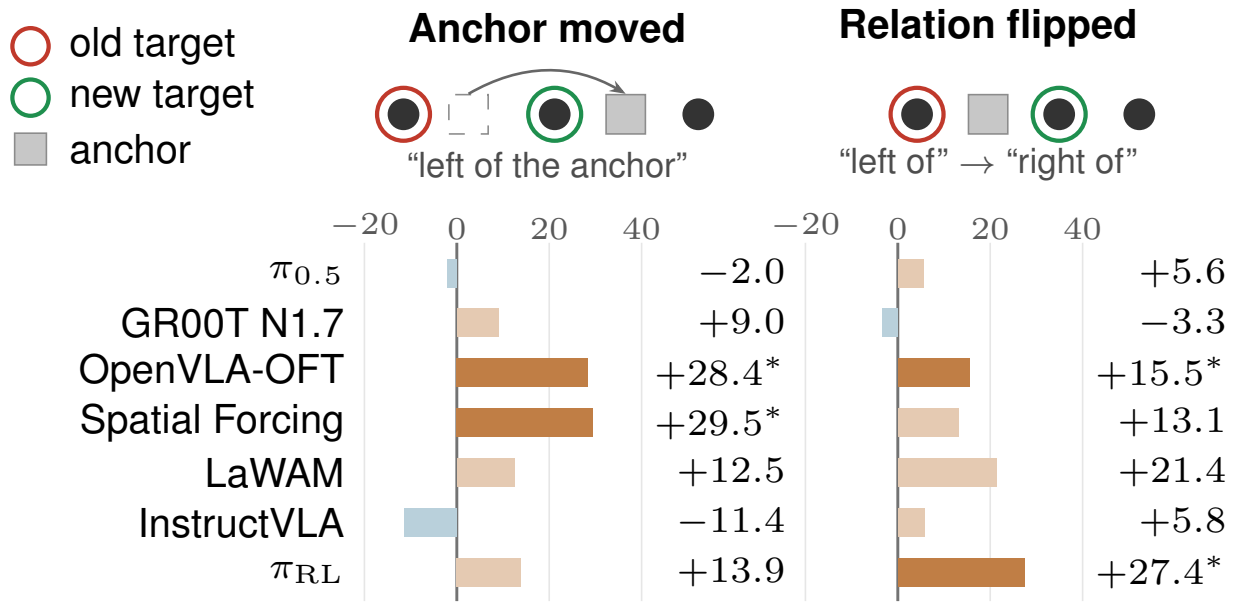
\begin{figure}[t]
\centering
\def\TargetResults{%
  \TargetResult{$\pi_{0.5}$}{48.0}{24}{73}{55.6}{37}{73}%
  \TargetResult{GR00T N1.7}{59.0}{41}{76}{46.7}{29}{66}%
  \TargetResult{OpenVLA-OFT}{78.4}{69}{88}{65.5}{52}{78}%
  \TargetResult{Spatial Forcing}{79.5}{70}{88}{63.1}{50}{76}%
  \TargetResult{LaWAM}{62.5}{42}{81}{71.4}{47}{91}%
  \TargetResult{InstructVLA}{38.6}{22}{60}{55.8}{37}{73}%
  \TargetResult{$\pi_{\mathrm{RL}}$}{63.9}{42}{83}{77.4}{57}{95}%
}

\def\TargetRows{0}
\def\TargetResult#1#2#3#4#5#6#7{\pgfmathtruncatemacro{\TargetRows}{\TargetRows+1}}
\TargetResults
\def\TargetRowSpacing{0.33}
\pgfmathsetmacro{\TargetBottom}{-(\TargetRows-1)*\TargetRowSpacing-0.19}
\definecolor{targetExcess}{HTML}{B56724}
\definecolor{targetBelow}{HTML}{377899}
\definecolor{targetNew}{HTML}{1F8F4E}
\definecolor{targetOld}{HTML}{C0392B}
\begin{tikzpicture}[x=\columnwidth,y=1cm,
 every node/.style={font=\sffamily\fontsize{7.5}{8.5}\selectfont,inner sep=0pt},
 tbowl/.style={circle,fill=black!80,minimum size=2.1mm,inner sep=0pt},
 tring/.style={circle,draw=#1,line width=0.8pt,minimum size=3.5mm,inner sep=0pt},
 tanchor/.style={rectangle,fill=black!22,draw=black!45,line width=0.3pt,minimum size=2.6mm,inner sep=0pt}]
 \node[font=\sffamily\bfseries\fontsize{7.5}{8.5}\selectfont] at (0.445,1.62) {Anchor moved};
 \node[font=\sffamily\bfseries\fontsize{7.5}{8.5}\selectfont] at (0.795,1.62) {Relation flipped};
 \begin{scope}[shift={(0.445,1.05)},x=1cm,y=1cm]
   \node[tanchor,fill=white,dashed] (a0) at (-0.52,0) {};
   \node[tanchor] (a1) at (0.52,0) {};
   \node[tbowl] at (-0.95,0) {}; \node[tring=targetOld] at (-0.95,0) {};
   \node[tbowl] at (0.05,0) {};  \node[tring=targetNew] at (0.05,0) {};
   \node[tbowl] at (1.0,0) {};
   \draw[-{Stealth[length=3pt]},black!60,line width=0.5pt] (a0.north) to[bend left=30] (a1.north);
 \end{scope}
 \node[font=\sffamily\fontsize{6.5}{7.5}\selectfont,text=black!70] at (0.445,0.72) {``left of the anchor''};
 \begin{scope}[shift={(0.795,1.05)},x=1cm,y=1cm]
   \node[tanchor] at (0,0) {};
   \node[tbowl] at (-0.47,0) {}; \node[tring=targetOld] at (-0.47,0) {};
   \node[tbowl] at (0.47,0) {};  \node[tring=targetNew] at (0.47,0) {};
   \node[tbowl] at (1.0,0) {};
 \end{scope}
 \node[font=\sffamily\fontsize{6.5}{7.5}\selectfont,text=black!70] at (0.795,0.72) {``left of'' $\rightarrow$ ``right of''};
 \node[tring=targetOld,minimum size=2.4mm] at (0.035,1.50) {}; \node[anchor=west] at (0.065,1.50) {old target};
 \node[tring=targetNew,minimum size=2.4mm] at (0.035,1.16) {}; \node[anchor=west] at (0.065,1.16) {new target};
 \node[tanchor,minimum size=2.1mm] at (0.035,0.82) {}; \node[anchor=west] at (0.065,0.82) {anchor};
 \foreach \start in {0.30,0.65} {
   \foreach \tick in {-20,0,20,40} {
     \pgfmathsetmacro{\xx}{\start+0.22*(\tick+20)/60}
     \draw[black!10,line width=0.3pt] (\xx,0.20) -- (\xx,\TargetBottom);
     \node[anchor=south,font=\sffamily\fontsize{6.5}{7.5}\selectfont,text=black!65] at (\xx,0.22) {$\tick$};
   }
   \draw[black!55,line width=0.55pt] ({\start+0.22/3},0.20) -- ({\start+0.22/3},\TargetBottom);
 }
 \def\TargetBar#1#2#3#4#5{%
   \pgfmathsetmacro{\delta}{#1-50}%
   \pgfmathsetmacro{\xz}{#5+0.22/3}%
   \pgfmathsetmacro{\xx}{#5+0.22*(\delta+20)/60}%
   \ifdim\delta pt<-20pt \PackageWarning{finding-target-updates}{Extend bar axis below -20 pp}\fi
   \ifdim\delta pt>40pt \PackageWarning{finding-target-updates}{Extend bar axis above 40 pp}\fi
   \def\barcolour{targetExcess}%
   \ifdim\delta pt<0pt \def\barcolour{targetBelow}\fi
   \def\barshade{35}\def\mark{}%
   \ifdim#2pt>50pt \def\barshade{85}\def\mark{\ensuremath{^{*}}}\fi
   \fill[\barcolour!\barshade!white] (\xz,{#4-0.095}) rectangle (\xx,{#4+0.095});
   \node[anchor=east] at ({#5+0.335},#4)
     {\pgfmathprintnumber[fixed,precision=1,fixed zerofill,showpos]{\delta}\mark};
 }
 \def\TargetIndex{0}
 \def\TargetResult#1#2#3#4#5#6#7{%
   \pgfmathsetmacro{\yy}{-\TargetIndex*\TargetRowSpacing}%
   \node[anchor=east] at (0.285,\yy) {#1};
   \TargetBar{#2}{#3}{#4}{\yy}{0.30}%
   \TargetBar{#5}{#6}{#7}{\yy}{0.65}%
   \pgfmathtruncatemacro{\TargetIndex}{\TargetIndex+1}%
 }
 \TargetResults
\end{tikzpicture}
\caption{\textbf{Old-target excess over 50\% chance among wrong first lifts on Franka} (percentage points). Top: the two target changes. Stars: 95\% scene-bootstrap interval above chance.}
\label{fig:f3_target_updates}
\vspace{-4pt}
\end{figure}

\noindent
Does selection follow the updated spatial instruction, or persist on the previously correct bowl? Two sub-factors change the target: an \emph{anchor move} (\SCR{}) relocates the reference anchor while the instruction stays fixed, and a \emph{relation flip} (\SSU{}) edits the relation word while the scene stays fixed. Fig.~\ref{fig:f3_target_updates} (top) illustrates both. The \emph{new target} satisfies the updated instruction and scene; the \emph{old target} was correct before the change. Among wrong first lifts, we measure the share selecting the old target, $B_{\mathrm{old}}=N_{\mathrm{old}}/(N_{\mathrm{old}}+N_{\mathrm{other}})$. Random choice between the two wrong bowls gives 50\%; correct selections and no-lift rollouts are excluded.

\noindent\textbf{Result.}
Fig.~\ref{fig:f3_target_updates} plots $B_{\mathrm{old}}-50\%$ in percentage points. Starred bars mark 95\% intervals entirely above chance:  OpenVLA-OFT under both changes, Spatial Forcing under anchor moves, and $\pi_{\mathrm{RL}}$ under relation flips. Thus, two of seven policies have 95\% intervals entirely above the 50\% chance level in each condition; the remaining intervals include chance. This is a conditional error pattern, not the overall failure rate: five policies select the new target in over 70\% of all rollouts under both changes (full outcomes in Table~\ref{tab:supp_f3_target_updates}, supplement). The results identify persistence toward a previously correct object in some policies; they do not establish a shared internal mechanism or a placement coordinate frame.

\begin{tcbremark}
\begin{takeaway}
After the target changes, some policies' wrong selections favor the old target over the other distractor. Separating this conditional bias from overall selection success reveals which policies need more reliable updating of the relation--anchor binding.
\end{takeaway}
\end{tcbremark}
\subsection{Finding 4: the cost of composition depends on the policy}

Do combined changes cause more failure than their individual losses would predict? Medium combines a primary change with one companion ($k=2$); hard combines it with two to four companions ($k=3$--$5$). Companions are drawn from all four dimensions, and the counts refer to sub-factors, not dimensions. Hard also increases perturbation strength, so lower success on hard alone does not demonstrate an extra composition penalty.

For a recipe with $k$ changes, let $p_0$ be clean-scene success and $p_j$ success with change $j$ alone. The additive baseline subtracts each individual loss from $p_0$:
\begin{equation}
    p_{\mathrm{add}}=p_0-\sum_{j=1}^{k}(p_0-p_j),
    \qquad \Delta=p_{\mathrm{obs}}-p_{\mathrm{add}}.
\end{equation}
Here $p_{\mathrm{obs}}$ is measured with all $k$ changes applied together. For example, a medium recipe ($k=2$) with $p_0=90\%$, $p_1=80\%$, and $p_2=75\%$ predicts $p_{\mathrm{add}}=90-10-15=65\%$, and observing 55\% gives $\Delta=-10$ points. Negative $\Delta$ means the changes together cost more than the sum of their individual losses, and positive $\Delta$ means they cost less. Fig.~\ref{fig:f4_composition} compares $\Delta$ for medium and hard on a shared scale.

\providecommand{\compfilled}{}\providecommand{\comphollow}{}
\DeclareRobustCommand{\compfilled}[1]{\tikz[baseline=-2.5pt]\node[#1,fill=black!70,draw=black!70,minimum size=4pt,inner sep=0pt]{};}
\DeclareRobustCommand{\comphollow}[1]{\tikz[baseline=-2.5pt]\node[#1,draw=black!70,line width=0.7pt,minimum size=4pt,inner sep=0pt]{};}
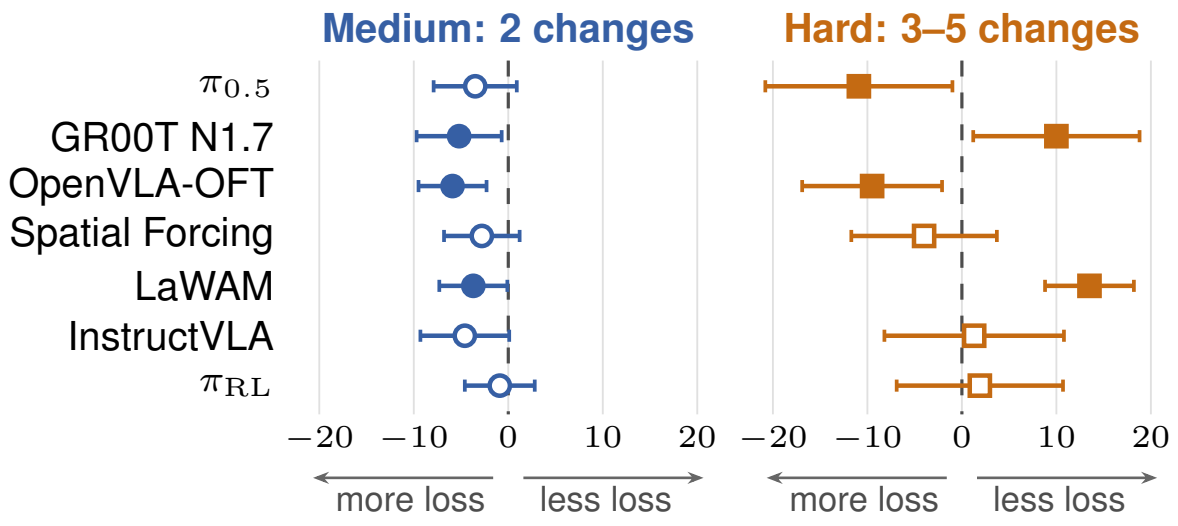
\begin{figure}[t]
\centering
\def\CompositionResults{%
  \CompositionResult{$\pi_{0.5}$}{-3.5}{4.4}{-10.9}{9.9}%
  \CompositionResult{GR00T N1.7}{-5.2}{4.5}{10.0}{8.8}%
  \CompositionResult{OpenVLA-OFT}{-5.9}{3.6}{-9.5}{7.4}%
  \CompositionResult{Spatial Forcing}{-2.8}{4.0}{-4.0}{7.7}%
  \CompositionResult{LaWAM}{-3.7}{3.6}{13.5}{4.7}%
  \CompositionResult{InstructVLA}{-4.6}{4.7}{1.3}{9.5}%
  \CompositionResult{$\pi_{\mathrm{RL}}$}{-0.9}{3.7}{1.9}{8.8}%
}
\def\CompositionMin{-22}
\def\CompositionMax{22}
\def\CompositionTicks{-20,-10,0,10,20}
\def\CompositionRowSpacing{0.33} 
\def\CompositionStartA{0.30} 
\def\CompositionStartB{0.66} 
\def\CompositionWidth{0.33}
\def\CompositionMissing{nr}
\def\CompositionRows{0}
\def\CompositionResult#1#2#3#4#5{%
  \pgfmathtruncatemacro{\CompositionRows}{\CompositionRows+1}%
}
\CompositionResults
\pgfmathsetmacro{\CompositionBottom}{-(\CompositionRows-1)*\CompositionRowSpacing-0.19}
\definecolor{compositionMedium}{HTML}{365FA4}
\definecolor{compositionHard}{HTML}{C46A12}
\begin{tikzpicture}[x=\columnwidth,y=1cm,
  every node/.style={font=\sffamily\fontsize{7.5}{8.5}\selectfont,inner sep=0pt}]
  \node[font=\sffamily\bfseries\fontsize{7.5}{8.5}\selectfont,text=compositionMedium]
    at ({\CompositionStartA+\CompositionWidth/2},0.36) {Medium: 2 changes};
  \node[font=\sffamily\bfseries\fontsize{7.5}{8.5}\selectfont,text=compositionHard]
    at ({\CompositionStartB+\CompositionWidth/2},0.36) {Hard: 3--5 changes};
  \foreach \start in {\CompositionStartA,\CompositionStartB} {
    \foreach \tick in \CompositionTicks {
      \pgfmathsetmacro{\xx}{\start+\CompositionWidth*(\tick-\CompositionMin)/(\CompositionMax-\CompositionMin)}
      \draw[black!12,line width=0.35pt] (\xx,0.17) -- (\xx,\CompositionBottom);
      \node[anchor=north,font=\sffamily\fontsize{6.5}{7.5}\selectfont] at (\xx,{\CompositionBottom-0.07}) {$\tick$};
    }
    \pgfmathsetmacro{\xz}{\start+\CompositionWidth*(0-\CompositionMin)/(\CompositionMax-\CompositionMin)}
    \draw[black!70,dashed,line width=0.6pt] (\xz,0.17) -- (\xz,\CompositionBottom);
    \pgfmathsetmacro{\xkl}{\start+0.01}\pgfmathsetmacro{\xkr}{\start+\CompositionWidth-0.01}
    \draw[-{Stealth[length=3pt]},black!60,line width=0.5pt] ({\xz-0.012},{\CompositionBottom-0.42}) -- (\xkl,{\CompositionBottom-0.42});
    \draw[-{Stealth[length=3pt]},black!60,line width=0.5pt] ({\xz+0.012},{\CompositionBottom-0.42}) -- (\xkr,{\CompositionBottom-0.42});
    \node[anchor=north,font=\sffamily\fontsize{6.5}{7.5}\selectfont,text=black!70] at ({(\xz+\xkl)/2},{\CompositionBottom-0.47}) {more loss};
    \node[anchor=north,font=\sffamily\fontsize{6.5}{7.5}\selectfont,text=black!70] at ({(\xz+\xkr)/2},{\CompositionBottom-0.47}) {less loss};
  }
  \def\CompositionInterval#1#2#3#4#5#6{%
    \def\CompositionValue{#1}%
    \ifx\CompositionValue\CompositionMissing
      \node[text=#4,font=\sffamily\fontsize{6.5}{7.5}\selectfont]
        at ({#6+\CompositionWidth/2},#3) {n.r.};
    \else
      \pgfmathsetmacro{\lo}{#1-#2}%
      \pgfmathsetmacro{\hi}{#1+#2}%
      \ifdim\lo pt<\CompositionMin pt
        \PackageWarning{finding-composition}{Interval below axis minimum; update axis settings}%
      \fi
      \ifdim\hi pt>\CompositionMax pt
        \PackageWarning{finding-composition}{Interval above axis maximum; update axis settings}%
      \fi
      \pgfmathsetmacro{\xx}{#6+\CompositionWidth*(#1-\CompositionMin)/(\CompositionMax-\CompositionMin)}%
      \pgfmathsetmacro{\xl}{#6+\CompositionWidth*(\lo-\CompositionMin)/(\CompositionMax-\CompositionMin)}%
      \pgfmathsetmacro{\xu}{#6+\CompositionWidth*(\hi-\CompositionMin)/(\CompositionMax-\CompositionMin)}%
      \draw[#4,line width=0.85pt] (\xl,#3) -- (\xu,#3);
      \draw[#4,line width=0.7pt] (\xl,{#3-0.04}) -- (\xl,{#3+0.04});
      \draw[#4,line width=0.7pt] (\xu,{#3-0.04}) -- (\xu,{#3+0.04});
      \def\CompositionFill{white}%
      \ifdim\hi pt<0pt \def\CompositionFill{#4}\fi
      \ifdim\lo pt>0pt \def\CompositionFill{#4}\fi
      \node[#5,draw=#4,fill=\CompositionFill,line width=0.85pt,minimum size=3.8pt]
        at (\xx,#3) {};
    \fi
  }
  \def\CompositionRowIndex{0}
  \def\CompositionResult#1#2#3#4#5{%
    \pgfmathsetmacro{\yy}{-\CompositionRowIndex*\CompositionRowSpacing}%
    \node[anchor=east] at ({\CompositionStartA-0.02},\yy) {#1};
    \CompositionInterval{#2}{#3}{\yy}{compositionMedium}{circle}{\CompositionStartA}%
    \CompositionInterval{#4}{#5}{\yy}{compositionHard}{rectangle}{\CompositionStartB}%
    \pgfmathtruncatemacro{\CompositionRowIndex}{\CompositionRowIndex+1}%
  }
  \CompositionResults
\end{tikzpicture}
\caption{\textbf{Composition effects on Franka.} $\Delta$: observed minus additive-predicted RSR (points) with 95\% intervals. Left of zero: more loss than the sum of individual losses; right: less. Circles: medium; squares: hard. Filled markers (\compfilled{circle}, \compfilled{rectangle}): interval excludes zero; hollow (\comphollow{circle}, \comphollow{rectangle}): includes zero.}
\label{fig:f4_composition}
\vspace{-10pt}
\end{figure}

\noindent\textbf{Result.}
Medium observations fall below the additive prediction for every reported policy, but only GR00T N1.7, LaWAM, and OpenVLA-OFT have displayed intervals excluding zero. Hard shows a mixed pattern: $\pi_{0.5}$ and OpenVLA-OFT have an additional loss, GR00T N1.7 and LaWAM perform above their additive predictions, and the remaining intervals include zero. Thus, the reported results do not support uniformly super-additive failure. The additive model also approaches the success-rate floor for some policies, limiting its interpretation. These aggregate comparisons do not identify relational binding as the source of the deviations.

\begin{tcbremark}
\begin{takeaway}
    Composed changes are difficult, but their loss is not uniformly greater than the sum of individual losses. The additional penalty depends on the policy and must be assessed against a baseline at the same perturbation strength.
    \end{takeaway}
\end{tcbremark}

\subsection{Finding 5: nearest-object selection is a shared weakness}
\label{subsec:finding_relations}
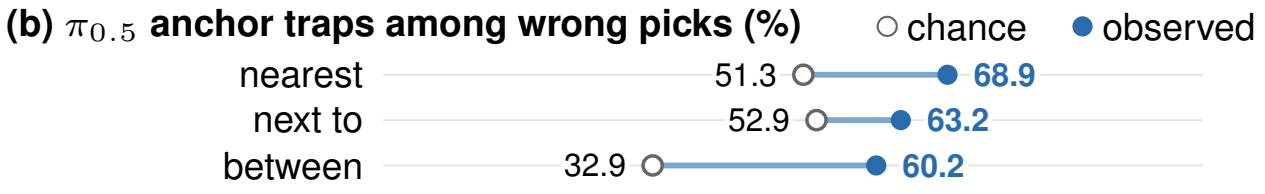
\begin{figure}[t]
\centering
\def\RelationResults{%
  \RelationRow{$\pi_{0.5}$}{85.2,80.3,88.5,74.0,49.0,63.4,73.5,92.2}%
  \RelationRow{GR00T N1.7}{77.9,75.3,72.3,72.7,49.7,64.7,66.8,81.4}%
  \RelationRow{OpenVLA-OFT}{59.7,52.8,51.0,58.1,36.9,39.9,44.6,39.4}%
  \RelationRow{Spatial Forcing}{57.5,47.7,49.0,53.4,32.5,42.9,40.6,35.7}%
  \RelationRow{LaWAM}{80.1,73.8,75.6,63.8,49.3,60.5,71.5,84.8}%
  \RelationRow{InstructVLA}{74.9,59.5,58.0,66.1,37.6,48.9,62.8,64.9}%
  \RelationRow{$\pi_{\mathrm{RL}}$}{85.9,82.9,90.0,74.3,51.5,61.7,78.9,90.4}%
}
\def\AnchorResults{nearest/68.9/51.3,next to/63.2/52.9,between/60.2/32.9}

\def\RelationRows{0}
\def\RelationRow#1#2{\pgfmathtruncatemacro{\RelationRows}{\RelationRows+1}}
\RelationResults
\def\RelationRowSpacing{0.30}
\pgfmathsetmacro{\RelationBottom}{-(\RelationRows-1)*\RelationRowSpacing-0.15}
\def\RelNum{\sffamily\fontsize{6}{7}\selectfont}
\begin{tikzpicture}[x=\columnwidth,y=1cm,
 every node/.style={font=\sffamily\fontsize{7}{8}\selectfont,inner sep=0pt}]
 \node[anchor=west,align=left,font=\sffamily\bfseries\fontsize{7}{8}\selectfont]
   at (0,0.48) {(a) Selection (\%)\\[-1pt]\mdseries darker = lower};
 \foreach \rel [count=\j from 0] in {left,right,front,behind,nearest,next to,between,on} {
   \node[anchor=west,rotate=50] at ({0.30+(\j+0.42)*0.087},0.20) {\rel};
 }
 \def\RelationIndex{0}
 \def\RelationRow#1#2{%
   \pgfmathsetmacro{\yy}{-\RelationIndex*\RelationRowSpacing}%
   \node[anchor=east] at (0.285,\yy) {#1};
   \foreach \v [count=\j from 0] in {#2} {
     \pgfmathsetmacro{\xx}{0.30+\j*0.087}%
     \pgfmathsetmacro{\shade}{(100-\v)*0.65}%
     \fill[takeawayblue!\shade!white] (\xx,{\yy-0.14}) rectangle ({\xx+0.085},{\yy+0.14});
     \ifnum\j=4
       \node[font=\RelNum\bfseries] at ({\xx+0.0425},\yy) {\v};
     \else
       \node[font=\RelNum] at ({\xx+0.0425},\yy) {\v};
     \fi
   }
   \pgfmathtruncatemacro{\RelationIndex}{\RelationIndex+1}%
 }
 \RelationResults
 \draw[takeawayblue,line width=0.65pt]
   ({0.30+4*0.087},{\RelationBottom+0.01}) rectangle ({0.30+5*0.087-0.002},0.14);
 \pgfmathsetmacro{\AnchorTop}{\RelationBottom-0.30}
 \node[anchor=west,font=\sffamily\bfseries\fontsize{7}{8}\selectfont]
   at (0,\AnchorTop) {(b) $\pi_{0.5}$ anchor traps among wrong picks (\%)};
 \draw[black!60,fill=white] (0.70,\AnchorTop) circle[radius=1.8pt];
 \node[anchor=west] at (0.715,\AnchorTop) {chance};
 \fill[takeawayblue] (0.855,\AnchorTop) circle[radius=1.9pt];
 \node[anchor=west] at (0.87,\AnchorTop) {observed};
 \foreach \rel/\obs/\chance [count=\i from 0] in \AnchorResults {
   \pgfmathsetmacro{\yy}{\AnchorTop-0.32-\i*\RelationRowSpacing}
   \pgfmathsetmacro{\xc}{0.30+0.65*\chance/100}
   \pgfmathsetmacro{\xo}{0.30+0.65*\obs/100}
   \node[anchor=east] at (0.285,\yy) {\rel};
   \draw[black!12,line width=0.3pt] (0.30,\yy) -- (0.95,\yy);
   \draw[takeawayblue!60,line width=1.1pt] (\xc,\yy) -- (\xo,\yy);
   \draw[black!60,fill=white,line width=0.65pt] (\xc,\yy) circle[radius=1.8pt];
   \fill[takeawayblue] (\xo,\yy) circle[radius=1.9pt];
   \node[anchor=east,fill=white,inner sep=0.5pt,font=\RelNum] at ({\xc-0.018},\yy) {\chance};
   \node[anchor=west,fill=white,inner sep=0.5pt,text=takeawayblue,font=\RelNum\bfseries]
     at ({\xo+0.018},\yy) {\obs};
 }
\end{tikzpicture}
\vspace{-4pt}
\caption{\textbf{Nearest is hardest to select across policies.}
(a) Correct first lifts, pooling Franka test levels; the outlined column is lowest for every reported policy.
(b) For $\pi_{0.5}$, anchor-trap shares exceed random-wrong-pick chance for all three proximity relations.
Full placement scores, error categories, and counts: Table~\ref{tab:supp_f5_relations}.}
\label{fig:f5_relations}
\vspace{-4pt}
\end{figure}

Which spatial relations are most difficult, and what do wrong selections reveal? Fig.~\ref{fig:f5_relations}(a) groups fine-tuned Franka rollouts from the five test conditions (L1--L3, medium, hard; all four dimensions pooled) by the relation used to select the bowl and reports the selection rate. Fig.~\ref{fig:f5_relations}(b) reports, for $\pi_{0.5}$'s wrong first lifts on the proximity relations, the share of \emph{anchor traps}, where the picked bowl satisfies the requested relation with a different anchor, against the share expected from random wrong picks. Conditional placement scores and the full error breakdown are in Table~\ref{tab:supp_f5_relations} (supplement).

\noindent\textbf{Result.}
\emph{Nearest} has the lowest selection rate for all seven reported policies, and \emph{next to} is harder than every directional relation for each policy. Placement has a different profile: \emph{on} is the weakest goal for four of the seven policies, but not for the other three. Thus, a relation's difficulty depends on both the manipulation stage and the policy. These pooled comparisons describe the benchmark's task distribution; they do not isolate relation type from scene geometry or perturbation mix.

In Fig.~\ref{fig:f5_relations}(b), anchor traps are the most frequent category for all three proximity relations. The share is highest for \emph{nearest} (68.9\%, chance 51.3\%); the excess over chance is largest for \emph{between} (60.2\%, chance 32.9\%). This is consistent with difficulty binding the relation to its named anchor, although the behavioral categories do not establish an internal mechanism or its prevalence in other policies.

\begin{tcbremark}
\begin{takeaway}
Nearest-object selection is a shared weakness across the reported policies. For $\pi_{0.5}$, wrong picks on the three proximity relations satisfy the relation with the wrong anchor more often than chance, by the widest margin for \emph{between}, motivating evaluation of the full relation--anchor binding rather than the relation word alone.
\end{takeaway}
\end{tcbremark}

\subsection{Finding 6: the loss transfers to GR1, the policy ranking does not}
\label{subsec:finding_transfer}
Do the Franka patterns hold on a second embodiment? Table~\ref{tab:main_results_gr1} reports six policies that cover all five families, fine-tuned on \oursG{} and evaluated under the same conditions and scorer.

\begin{table}[t]
\centering
\footnotesize
\setlength{\tabcolsep}{3pt}
\renewcommand{\arraystretch}{1.1}
\caption{\textbf{GR1 policy comparison (RSR, \%).} 0-shot uses the GR1-compatible checkpoint before fine-tuning (--: no 29-D GR1 action head before fine-tuning); conditions follow Table~\ref{tab:main_results}.}
\resizebox{\columnwidth}{!}{%
\begin{tabular}{@{}llc cccccc@{}}
\toprule
& & \textbf{0-shot} & \multicolumn{6}{c}{\textbf{trained on GR1}} \\
\cmidrule(lr){3-3}\cmidrule(lr){4-9}
\noalign{\vskip-3pt}
& & & & \multicolumn{3}{c}{easy} & & \\[-3pt]
\cmidrule(lr){5-7}
\textbf{Fam.} & \textbf{Policy} & avg. & seen & L1 & L2 & L3 & med. & hard \\
\midrule
\multirow{2}{*}{Gen.} & $\pi_{0.5}$ & 0.0 & 39.6 & 37.2 & 29.5 & 29.8 & 27.2 & 12.1 \\
 & GR00T N1.7 & 0.1 & 25.0 & 16.7 & 15.9 & 13.3 & 13.8 & 5.2 \\
Geo. & GAM & -- & 21.5 & 10.8 & 7.0 & 6.6 & 6.2 & 3.8 \\
WM   & LaWAM & 0.0 & 58.5 & 34.8 & 21.8 & 27.2 & 19.5 & 12.6 \\
Rea. & MolmoAct2 & -- & 26.0 & 24.4 & 21.4 & 19.5 & 22.4 & 14.2 \\
RL   & $\pi_{\mathrm{RL}}$ & -- & 41.7 & 36.7 & 30.8 & 28.3 & 27.5 & 13.0 \\
\bottomrule
\end{tabular}}
\label{tab:main_results_gr1}
\vspace{-4pt}
\end{table}

\noindent\textbf{Result.}
The loss under change transfers: every policy scores highest on seen and lowest on hard, where it keeps at most 55\% of its seen score. The policy ranking does not. $\pi_{\mathrm{RL}}$ leads every trained column of Table~\ref{tab:main_results}, but no policy does so on GR1: LaWAM leads seen, $\pi_{0.5}$ and $\pi_{\mathrm{RL}}$ share the middle columns, and MolmoAct2 leads hard. Seen scores are also lower than on Franka (21.5--58.5\%). Training budgets, scene, viewpoint, and control differ, so these differences cannot be attributed to the embodiment alone. Supplementary Secs.~\ref{sec:supp_gr1_training} and~\ref{sec:supp_joint_training} give the training details and will report joint training on both subsets.
\begin{tcbremark}
\begin{takeaway}
The loss under change appears on both embodiments, but the best policy differs, so spatial robustness should be reported per embodiment.
\end{takeaway}
\end{tcbremark}

\subsection{Discussion and future work}
\label{subsec:discussion}
\label{subsec:exp_support}
\label{subsec:limitations}

\noindent\textbf{Spatial policies need measured geometry.} Recent spatial policies already rely on 3D information, but they take it from pretrained models rather than from measured scenes. Spatial Forcing aligns the VLA's visual features with those of the VGGT 3D foundation model during training~\cite{spatialforcing,vggt}, and GAM decodes future depth maps from a Depth Anything 3 backbone, supervised by pseudo-depth or rendered depth~\cite{gam}. Both act from RGB images alone. Our results show that this implicit geometry does not by itself yield relational selection. Spatial Forcing selects the correct candidate on the \emph{nearest} relation only 32.5\% of the time, close to one-in-three chance (Fig.~\ref{fig:f5_relations}a), and the strongest policies fall to 75\% selection within about 5\,cm beyond the training gaps (Finding~2). \ours{} supplies what these methods approximate: object point clouds, poses, and the measured value of every relation at every step, aligned with the instruction that names them.

\noindent\textbf{Future work.} The scene graphs open three directions. First, their measured point clouds, gaps, and relation values can replace pseudo-labels from 3D foundation models as geometric supervision. Second, policies can be trained to predict the relation, its anchor, and the target before acting, which links vision-language grounding to metric action. We will compare such hierarchy supervision with vanilla imitation and vary layout diversity at a fixed demonstration budget (supplement, Secs.~\ref{sec:supp_supervision_design} and~\ref{subsec:exp_diversity}). Third, representation probes combined with instruction interventions can test whether encoded spatial information actually guides action. The current results come from simulation, one seed, and training budgets that are not matched across policies. Joint training on both subsets and extending the scorer to tracked physical scenes will test the findings across embodiments and on real robots.

\section{Conclusion}
\label{sec:conclusion}

We defined spatial understanding in manipulation as relational binding, metric acuity, and relational production, and built \ours{} to measure the three: one task template in which identical candidates make the relation the only identifying information, one taxonomy of target-preserving and target-changing changes composed over four levels, and one hierarchical 3D scene graph that records the measured value of every relation at every control step and therefore defines the task, scores the rollout, and can supervise the policy. The benchmark is released on two embodiments, a Franka arm and a GR1 humanoid, with 38,098 demonstrations and the same protocol on both, so that a finding can be checked on a second robot before it is stated about VLAs. The findings on Franka are the first use of this instrument, and the released graphs, scorer, and harness let the same questions be asked of any policy.

\section*{LLM Usage Statement}
OpenAI ChatGPT was used to assist with language editing. The authors are responsible for verifying all mathematical derivations, experimental results, references, and scientific claims in the final manuscript.

{
    \small
    \bibliographystyle{ieeenat_fullname}
    \bibliography{main}

\begin{thebibliography}{47}
\providecommand{\natexlab}[1]{#1}
\providecommand{\url}[1]{\texttt{#1}}
\expandafter\ifx\csname urlstyle\endcsname\relax
  \providecommand{\doi}[1]{doi: #1}\else
  \providecommand{\doi}{doi: \begingroup \urlstyle{rm}\Url}\fi

\bibitem[Atreya et~al.(2025)Atreya, Pertsch, Lee, Mees, Kumar, Sadigh, Finn,
  Levine, et~al.]{roboarena}
Pranav Atreya, Karl Pertsch, Tony Lee, Oier Mees, Arhan Kumar, Dorsa Sadigh,
  Chelsea Finn, Sergey Levine, et~al.
\newblock {RoboArena}: Distributed real-world evaluation of generalist robot
  policies.
\newblock In \emph{Proceedings of the 9th Conference on Robot Learning (CoRL)},
  2025.

\bibitem[Chen et~al.(2024)Chen, Xu, Kirmani, Ichter, Sadigh, Guibas, and
  Xia]{spatialvlm}
Boyuan Chen, Zhuo Xu, Sean Kirmani, Brain Ichter, Dorsa Sadigh, Leonidas
  Guibas, and Fei Xia.
\newblock {SpatialVLM: Endowing Vision-Language Models with Spatial Reasoning
  Capabilities}.
\newblock In \emph{Proceedings of the IEEE/CVF conference on computer vision
  and pattern recognition}, pages 14455--14465, 2024.

\bibitem[Chen et~al.(2026)Chen, Wang, Chen, Chen, Gao, Tang, Li, Liu, Yao, Li,
  Xu, and Yu]{lawam}
Jialei Chen, Kai Wang, Kang Chen, Shuaihang Chen, Feng Gao, Wenhao Tang,
  Zhiyuan Li, Weilin Liu, Zhuyu Yao, Boxun Li, Yuanbo Xu, and Chao Yu.
\newblock {LaWAM}: Latent world action models for efficient dynamics-aware
  robot policies.
\newblock \emph{arXiv preprint arXiv:2606.15768}, 2026.

\bibitem[Chen et~al.(2025)Chen, Liu, Zhang, Zheng, et~al.]{pirl}
Kang Chen, Zhihao Liu, Tonghe Zhang, Zhen Zheng, et~al.
\newblock {$\pi_{\mathrm{RL}}$}: Online {RL} fine-tuning for flow-based
  vision-language-action models.
\newblock \emph{arXiv preprint arXiv:2510.25889}, 2025.

\bibitem[Cui et~al.(2026)Cui, Zhang, Pang, Chi, Guo, Zhang, Xie, Jin, Mu, Yang,
  Yao, Zhan, Zhang, and Zhao]{liberosafety}
Rongxu Cui, Zongzheng Zhang, Jingrui Pang, Haohan Chi, Jinbang Guo, Saining
  Zhang, Shaoxuan Xie, Xin Jin, Yao Mu, Jiaolong Yang, Guocai Yao, Xianyuan
  Zhan, Ya-Qin Zhang, and Hao Zhao.
\newblock {LIBERO-Safety: A Comprehensive Benchmark for Physical and Semantic
  Safety in Vision-Language-Action Models}.
\newblock \emph{arXiv preprint arXiv:2606.23686}, 2026.

\bibitem[Fan et~al.(2026)Fan, Zhang, Lin, Yuan, Lin, Liang, Huang, Zhang, Li,
  Tang, Xiao, and Zhuang]{robospa}
Zhenxuan Fan, Bo Zhang, Yutong Lin, Yuqian Yuan, Juekai Lin, Liang Liang,
  Zhuoyi Huang, Wenqiao Zhang, Juncheng Li, Siliang Tang, Jun Xiao, and Yueting
  Zhuang.
\newblock {RoboSPA: Can VLA Models Go Beyond Simple Scenes and Short-Horizon
  Tasks?}
\newblock \emph{arXiv preprint arXiv:2609.05324}, 2026.

\bibitem[Fang et~al.(2026)Fang, Duan, Clay, Wang, Liu, Huang, Fan, Tsai, Chen,
  Wang, et~al.]{molmoact2}
Haoquan Fang, Jiafei Duan, Donovan Clay, Sam Wang, Shuo Liu, Weikai Huang,
  Xiang Fan, Wei-Chuan Tsai, Shirui Chen, Yi~Ru Wang, et~al.
\newblock {MolmoAct 2}: An action reasoning model.
\newblock \emph{arXiv preprint arXiv:2605.02881}, 2026.

\bibitem[Fei et~al.(2026)Fei, Wang, Shi, Dai, Cai, Qian, Ji, He, Zhang, Fei,
  Fu, Gong, and Qiu]{liberoplus}
Senyu Fei, Siyin Wang, Junhao Shi, Zihao Dai, Jikun Cai, Pengfang Qian, Li Ji,
  Xinzhe He, Shiduo Zhang, Zhaoye Fei, Jinlan Fu, Jingjing Gong, and Xipeng
  Qiu.
\newblock {LIBERO-Plus: A Progressive Robustness Benchmark for
  Visual-Language-Action Models}.
\newblock In \emph{2026 IEEE/CVF Conference on Computer Vision and Pattern
  Recognition (CVPR)}, 2026.

\bibitem[Garrett et~al.(2024)Garrett, Mandlekar, Wen, and Fox]{skillgen}
Caelan Garrett, Ajay Mandlekar, Bowen Wen, and Dieter Fox.
\newblock {SkillMimicGen}: Automated demonstration generation for efficient
  skill learning and deployment.
\newblock In \emph{Conference on Robot Learning}, 2024.

\bibitem[Han et~al.(2026)Han, Jeon, Jung, Zurbr{\"u}gg, An, Portela, Hutter,
  Pollefeys, Kim, and Hong]{gam}
Jisang Han, Seonghu Jeon, Jaewoo Jung, Ren{\'e} Zurbr{\"u}gg, Honggyu An,
  Tifanny Portela, Marco Hutter, Marc Pollefeys, Seungryong Kim, and Sunghwan
  Hong.
\newblock Geometric action model for robot policy learning.
\newblock \emph{arXiv preprint arXiv:2606.17046}, 2026.

\bibitem[Huang et~al.(2026)Huang, Cen, Tan, Quan, Huang, and
  Zhang]{graphcotvla}
Helong Huang, Min Cen, Kai Tan, Xingyue Quan, Guowei Huang, and Hong Zhang.
\newblock {GraphCoT-VLA}: A {3D} spatial-aware reasoning vision-language-action
  model for robotic manipulation with ambiguous instructions.
\newblock In \emph{Proceedings of the AAAI Conference on Artificial
  Intelligence}, pages 18324--18332, 2026.

\bibitem[Hughes et~al.(2022)Hughes, Chang, and Carlone]{hydra}
Nathan Hughes, Yun Chang, and Luca Carlone.
\newblock Hydra: A real-time spatial perception system for {3D} scene graph
  construction and optimization.
\newblock In \emph{Robotics: Science and Systems}, 2022.

\bibitem[Jaber et~al.(2026)Jaber, N, Cagliero, Mower, and
  Bou-Ammar]{embodimentsemantic}
Hassan Jaber, Refinath~S N, Luca Cagliero, Christopher~E. Mower, and Haitham
  Bou-Ammar.
\newblock {EmbodimentSemantic: A Spatial Scene-Graph Dataset and Benchmark for
  Vision-Language Models on Embodied Manipulation Trajectories}.
\newblock \emph{arXiv preprint arXiv:2607.00020}, 2026.

\bibitem[Jiang et~al.(2023)Jiang, Gupta, Zhang, Wang, Dou, Chen, Fei-Fei,
  Anandkumar, Zhu, and Fan]{vima}
Yunfan Jiang, Agrim Gupta, Zichen Zhang, Guanzhi Wang, Yongqiang Dou, Yanjun
  Chen, Li Fei-Fei, Anima Anandkumar, Yuke Zhu, and Linxi Fan.
\newblock {VIMA: General Robot Manipulation with Multimodal Prompts}.
\newblock In \emph{Fortieth International Conference on Machine Learning},
  2023.

\bibitem[Johnson et~al.(2017)Johnson, Hariharan, van~der Maaten, Fei-Fei,
  Zitnick, and Girshick]{clevr}
Justin Johnson, Bharath Hariharan, Laurens van~der Maaten, Li Fei-Fei,
  C.~Lawrence Zitnick, and Ross Girshick.
\newblock {CLEVR: A Diagnostic Dataset for Compositional Language and
  Elementary Visual Reasoning}.
\newblock In \emph{Proceedings of the IEEE conference on computer vision and
  pattern recognition}, pages 2901--2910, 2017.

\bibitem[Kim et~al.(2025{\natexlab{a}})Kim, Finn, and Liang]{openvlaoft}
Moo~Jin Kim, Chelsea Finn, and Percy Liang.
\newblock {Fine-Tuning Vision-Language-Action Models: Optimizing Speed and
  Success}.
\newblock In \emph{Proceedings of Robotics: Science and Systems}, Los Angeles,
  CA, USA, 2025{\natexlab{a}}.

\bibitem[Kim et~al.(2025{\natexlab{b}})Kim, Pertsch, Karamcheti, Xiao,
  Balakrishna, Nair, Rafailov, Foster, Sanketi, Vuong, Kollar, Burchfiel,
  Tedrake, Sadigh, Levine, Liang, and Finn]{openvla}
Moo~Jin Kim, Karl Pertsch, Siddharth Karamcheti, Ted Xiao, Ashwin Balakrishna,
  Suraj Nair, Rafael Rafailov, Ethan~P Foster, Pannag~R Sanketi, Quan Vuong,
  Thomas Kollar, Benjamin Burchfiel, Russ Tedrake, Dorsa Sadigh, Sergey Levine,
  Percy Liang, and Chelsea Finn.
\newblock {OpenVLA}: An open-source vision-language-action model.
\newblock In \emph{Proceedings of The 8th Conference on Robot Learning}, pages
  2679--2713. PMLR, 2025{\natexlab{b}}.

\bibitem[Li et~al.(2026{\natexlab{a}})Li, Song, Zhao, Wang, Ding, Wang, Zeng,
  and Li]{spatialforcing}
Fuhao Li, Wenxuan Song, Han Zhao, Jingbo Wang, Pengxiang Ding, Donglin Wang,
  Long Zeng, and Haoang Li.
\newblock Spatial forcing: Implicit spatial representation alignment for
  vision-language-action model.
\newblock In \emph{International Conference on Learning Representations
  (ICLR)}, 2026{\natexlab{a}}.

\bibitem[Li et~al.(2026{\natexlab{b}})Li, Mei, Majumdar, Chen, Jiang, and
  Zhu]{liberovpro}
Huiqiong Li, Zhiting Mei, Anirudha Majumdar, Jingjing Chen, Yu-Gang Jiang, and
  Bin Zhu.
\newblock {LIBERO-VPro: Benchmarking Closed-Loop Visual Robustness of Robotic
  Foundation Models}.
\newblock \emph{arXiv preprint arXiv:2609.24350}, 2026{\natexlab{b}}.

\bibitem[Li et~al.(2026{\natexlab{c}})Li, Zuo, Yu, Zhang, et~al.]{simplevlarl}
Haozhan Li, Yuxin Zuo, Jiale Yu, Yuhao Zhang, et~al.
\newblock {SimpleVLA-RL}: Scaling {VLA} training via reinforcement learning.
\newblock In \emph{International Conference on Learning Representations
  (ICLR)}, 2026{\natexlab{c}}.

\bibitem[Li et~al.(2025)Li, Wu, Zhang, Han, and Lian]{sage}
Jialiang Li, Wenzheng Wu, Gaojing Zhang, Yifan Han, and Wenzhao Lian.
\newblock {SAGE}: Scene graph-aware guidance and execution for long-horizon
  manipulation tasks.
\newblock \emph{arXiv preprint arXiv:2509.21928}, 2025.

\bibitem[Li et~al.(2024)Li, Hsu, Gu, Pertsch, Mees, Walke, Fu, Lunawat, Sieh,
  Kirmani, Levine, Wu, Finn, Su, Vuong, and Xiao]{simplerenv}
Xuanlin Li, Kyle Hsu, Jiayuan Gu, Karl Pertsch, Oier Mees, Homer~Rich Walke,
  Chuyuan Fu, Ishikaa Lunawat, Isabel Sieh, Sean Kirmani, Sergey Levine, Jiajun
  Wu, Chelsea Finn, Hao Su, Quan Vuong, and Ted Xiao.
\newblock Evaluating real-world robot manipulation policies in simulation.
\newblock In \emph{Conference on Robot Learning (CoRL)}, 2024.

\bibitem[Liu et~al.(2023{\natexlab{a}})Liu, Zhu, Gao, Feng, Liu, Zhu, and
  Stone]{libero}
Bo Liu, Yifeng Zhu, Chongkai Gao, Yihao Feng, Qiang Liu, Yuke Zhu, and Peter
  Stone.
\newblock {LIBERO: Benchmarking Knowledge Transfer for Lifelong Robot
  Learning}.
\newblock \emph{Advances in Neural Information Processing Systems},
  36:\penalty0 44776--44791, 2023{\natexlab{a}}.

\bibitem[Liu et~al.(2023{\natexlab{b}})Liu, Emerson, and Collier]{vsr}
Fangyu Liu, Guy Emerson, and Nigel Collier.
\newblock Visual spatial reasoning.
\newblock \emph{Transactions of the Association for Computational Linguistics},
  11:\penalty0 635--651, 2023{\natexlab{b}}.

\bibitem[Liu et~al.(2026)Liu, Bao, Zhang, Song, Yang, Zhuang, Tao, Liu, Jia,
  and Lu]{liberorecover}
Lin Liu, Zhicheng Bao, Lu Zhang, Ziying Song, Wu Yang, Yuzheng Zhuang, Shuai
  Tao, Wulong Liu, Caiyan Jia, and Huchuan Lu.
\newblock {LIBERO-RECOVER: Beyond Task Success Towards Failure Recovery in
  Robotic Manipulation Models}.
\newblock \emph{arXiv preprint arXiv:2609.05178}, 2026.

\bibitem[Nasiriany et~al.(2024)Nasiriany, Maddukuri, Zhang, Parikh, Lo, Joshi,
  Mandlekar, and Zhu]{robocasa}
Soroush Nasiriany, Abhiram Maddukuri, Lance Zhang, Adeet Parikh, Aaron Lo,
  Abhishek Joshi, Ajay Mandlekar, and Yuke Zhu.
\newblock Robocasa: Large-scale simulation of everyday tasks for generalist
  robots.
\newblock In \emph{Robotics: Science and Systems (RSS)}, 2024.

\bibitem[NVIDIA et~al.(2025)NVIDIA, Bjorck, Fernando~Castañeda, Da, Ding, Fan,
  Fang, Fox, Hu, Huang, Jang, Jiang, Kautz, Kundalia, Lao, Li, Lin, Lin, Liu,
  Llontop, Magne, Mandlekar, Narayan, Nasiriany, Reed, Tan, Wang, Wang, Wang,
  Wang, Xiang, Xie, Xu, Xu, Ye, Yu, Zhang, Zhang, Zhao, Zheng, and
  Zhu]{grootn17}
NVIDIA, Johan Bjorck, Nikita~Cherniadev Fernando~Castañeda, Xingye Da, Runyu
  Ding, Linxi~"Jim" Fan, Yu Fang, Dieter Fox, Fengyuan Hu, Spencer Huang, Joel
  Jang, Zhenyu Jiang, Jan Kautz, Kaushil Kundalia, Lawrence Lao, Zhiqi Li,
  Zongyu Lin, Kevin Lin, Guilin Liu, Edith Llontop, Loic Magne, Ajay Mandlekar,
  Avnish Narayan, Soroush Nasiriany, Scott Reed, You~Liang Tan, Guanzhi Wang,
  Zu Wang, Jing Wang, Qi Wang, Jiannan Xiang, Yuqi Xie, Yinzhen Xu, Zhenjia Xu,
  Seonghyeon Ye, Zhiding Yu, Ao Zhang, Hao Zhang, Yizhou Zhao, Ruijie Zheng,
  and Yuke Zhu.
\newblock {GR00T} {N1}: An open foundation model for generalist humanoid
  robots.
\newblock In \emph{ArXiv Preprint}, 2025.

\bibitem[{Physical Intelligence} et~al.(2025){Physical Intelligence}, Black,
  Brown, Darpinian, Dhabalia, Driess, Esmail, Equi, Finn, Fusai, Galliker,
  Ghosh, Groom, Hausman, Ichter, Jakubczak, Jones, Ke, LeBlanc, Levine,
  Li-Bell, Mothukuri, Nair, Pertsch, Ren, Shi, Smith, Springenberg, Stachowicz,
  Tanner, Vuong, Walke, Walling, Wang, Yu, and Zhilinsky]{pi05}
{Physical Intelligence}, Kevin Black, Noah Brown, James Darpinian, Karan
  Dhabalia, Danny Driess, Adnan Esmail, Michael Equi, Chelsea Finn, Niccolo
  Fusai, Manuel~Y. Galliker, Dibya Ghosh, Lachy Groom, Karol Hausman, Brian
  Ichter, Szymon Jakubczak, Tim Jones, Liyiming Ke, Devin LeBlanc, Sergey
  Levine, Adrian Li-Bell, Mohith Mothukuri, Suraj Nair, Karl Pertsch, Allen~Z.
  Ren, Lucy~Xiaoyang Shi, Laura Smith, Jost~Tobias Springenberg, Kyle
  Stachowicz, James Tanner, Quan Vuong, Homer Walke, Anna Walling, Haohuan
  Wang, Lili Yu, and Ury Zhilinsky.
\newblock {$\pi_{0.5}$: A Vision-Language-Action Model with Open-World
  Generalization}.
\newblock In \emph{Proceedings of the 9th Conference on Robot Learning (CoRL)},
  pages 17--40, 2025.

\bibitem[Qu et~al.(2025)Qu, Song, Chen, Yao, Ye, Ding, Wang, Gu, Zhao, Wang,
  and Li]{spatialvla}
Delin Qu, Haoming Song, Qizhi Chen, Yuanqi Yao, Xinyi Ye, Yan Ding, Zhigang
  Wang, JiaYuan Gu, Bin Zhao, Dong Wang, and Xuelong Li.
\newblock {SpatialVLA: Exploring Spatial Representations for
  Visual-Language-Action Model}.
\newblock In \emph{Robotics: Science and Systems Proceedings}, 2025.

\bibitem[Rana et~al.(2023)Rana, Haviland, Garg, Abou-Chakra, Reid, and
  S{\"u}nderhauf]{sayplan}
Krishan Rana, Jesse Haviland, Sourav Garg, Jad Abou-Chakra, Ian Reid, and Niko
  S{\"u}nderhauf.
\newblock {SayPlan}: Grounding large language models using {3D} scene graphs
  for scalable robot task planning.
\newblock In \emph{Conference on Robot Learning (CoRL)}, 2023.

\bibitem[Ren et~al.(2026)Ren, Sun, Liu, Chen, Jin, Zou, and
  Chen]{liberodynamic}
Shaojie Ren, Jingwen Sun, Zezhi Liu, Hongjin Chen, Xin Jin, Wei Zou, and Zhibo
  Chen.
\newblock {LIBERO-Dynamic: Benchmarking Robotic Manipulation in Dynamic
  Environments}.
\newblock \emph{arXiv preprint arXiv:2610.24579}, 2026.

\bibitem[Rosinol et~al.(2021)Rosinol, Violette, Abate, Hughes, Chang, Shi,
  Gupta, and Carlone]{kimera}
Antoni Rosinol, Andrew Violette, Marcus Abate, Nathan Hughes, Yun Chang,
  Jingnan Shi, Arjun Gupta, and Luca Carlone.
\newblock Kimera: From {SLAM} to spatial perception with {3D} dynamic scene
  graphs.
\newblock \emph{The International Journal of Robotics Research}, 40\penalty0
  (12--14):\penalty0 1510--1546, 2021.

\bibitem[Song et~al.(2025)Song, Blukis, Tremblay, Tyree, Su, and
  Birchfield]{robospatial}
Chan~Hee Song, Valts Blukis, Jonathan Tremblay, Stephen Tyree, Yu Su, and Stan
  Birchfield.
\newblock {RoboSpatial: Teaching Spatial Understanding to 2D and 3D
  Vision-Language Models for Robotics}.
\newblock In \emph{2025 IEEE/CVF Conference on Computer Vision and Pattern
  Recognition (CVPR)}, pages 15768--15780. IEEE, 2025.

\bibitem[Sung et~al.(2026)Sung, Leijiahao, Wang, Tan, Fu, Tan, Li, Chen, Wan,
  Huang, Liang, and Hua]{liberoindustry}
Ming Shin~Cindy Sung, Duan Leijiahao, Haoxiang Wang, Boning Tan, Liangna Fu,
  Chao Tan, Yafu Li, Yulong Chen, Chaoqun Wan, Zhen Huang, Shuxian Liang, and
  Xian-Sheng Hua.
\newblock {LIBERO-Industry: Benchmarking Robotic Manipulation under Industrial
  Process Constraints}.
\newblock \emph{arXiv preprint arXiv:2610.16782}, 2026.

\bibitem[Tien-Smith et~al.(2026)Tien-Smith, Pidden, and Potamias]{spabench}
Justin Tien-Smith, Matthew Pidden, and Rolandos~Alexandros Potamias.
\newblock {Spa-Bench: A Real-Robot Benchmark for Spatial Grounding in
  Vision-Language-Action Models}.
\newblock \emph{arXiv preprint arXiv:2610.12696}, 2026.

\bibitem[Wald et~al.(2020)Wald, Dhamo, Navab, and Tombari]{threedssg}
Johanna Wald, Helisa Dhamo, Nassir Navab, and Federico Tombari.
\newblock Learning {3D} semantic scene graphs from {3D} indoor reconstructions.
\newblock In \emph{Proceedings of the IEEE/CVF Conference on Computer Vision
  and Pattern Recognition}, 2020.

\bibitem[Wang et~al.(2026)Wang, Zhang, Liu, Zhang, Cai, Liu, and Liu]{liberox}
Guodong Wang, Chenkai Zhang, Qingjie Liu, Jinjin Zhang, Jiancheng Cai, Junjie
  Liu, and Xinmin Liu.
\newblock {LIBERO-X: Robustness Litmus for Vision-Language-Action Models}.
\newblock In \emph{Proceedings of Robotics: Science and Systems}, Sydney,
  Australia, 2026.

\bibitem[Wang et~al.(2025)Wang, Chen, Karaev, Vedaldi, Rupprecht, and
  Novotny]{vggt}
Jianyuan Wang, Minghao Chen, Nikita Karaev, Andrea Vedaldi, Christian
  Rupprecht, and David Novotny.
\newblock {VGGT}: Visual geometry grounded transformer.
\newblock In \emph{CVPR}, 2025.

\bibitem[Wu et~al.(2026)Wu, Li, Hermans, Ramos, Bajcsy, and
  P{\'e}rez-D'Arpino]{libero10r}
Yilin Wu, Anqi Li, Tucker Hermans, Fabio Ramos, Andrea Bajcsy, and Claudia
  P{\'e}rez-D'Arpino.
\newblock {Do What You Say: Steering Vision-Language-Action Models via Runtime
  Reasoning-Action Alignment Verification}.
\newblock In \emph{IEEE International Conference on Robotics and Automation
  (ICRA)}, 2026.

\bibitem[Yang et~al.(2025)Yang, Yang, Gupta, Han, Fei-Fei, and Xie]{vsibench}
Jihan Yang, Shusheng Yang, Anjali~W. Gupta, Rilyn Han, Li Fei-Fei, and Saining
  Xie.
\newblock {Thinking in Space: How Multimodal Large Language Models See,
  Remember, and Recall Spaces}.
\newblock In \emph{CVPR}, 2025.

\bibitem[Yang et~al.(2026)Yang, Li, Wang, Chen, Tian, Wang, Wang, Zhao, Liao,
  and Pang]{instructvla}
Shuai Yang, Hao Li, Bin Wang, Yilun Chen, Yang Tian, Tai Wang, Hanqing Wang,
  Feng Zhao, Yiyi Liao, and Jiangmiao Pang.
\newblock Vision-language-action instruction tuning: From understanding to
  manipulation.
\newblock In \emph{International Conference on Learning Representations
  (ICLR)}, 2026.

\bibitem[Yuan et~al.(2026)Yuan, Dong, Liu, and Zhao]{fastwam}
Tianyuan Yuan, Zibin Dong, Yicheng Liu, and Hang Zhao.
\newblock {Fast-WAM}: Do world action models need test-time future imagination?
\newblock In \emph{Advances in Neural Information Processing Systems
  (NeurIPS)}, 2026.

\bibitem[Yuan et~al.(2024)Yuan, Duan, Blukis, Pumacay, Krishna, Murali,
  Mousavian, and Fox]{robopoint}
Wentao Yuan, Jiafei Duan, Valts Blukis, Wilbert Pumacay, Ranjay Krishna,
  Adithyavairavan Murali, Arsalan Mousavian, and Dieter Fox.
\newblock {RoboPoint: A Vision-Language Model for Spatial Affordance Prediction
  for Robotics}.
\newblock In \emph{CoRL}, 2024.

\bibitem[Zawalski et~al.(2024)Zawalski, Chen, Pertsch, Mees, Finn, and
  Levine]{ecot}
Micha{\l} Zawalski, William Chen, Karl Pertsch, Oier Mees, Chelsea Finn, and
  Sergey Levine.
\newblock Robotic control via embodied chain-of-thought reasoning.
\newblock In \emph{Conference on Robot Learning (CoRL)}, 2024.

\bibitem[Zhou et~al.(2025{\natexlab{a}})Zhou, An, Chi, Han, Rong, Zhang, Wang,
  Wang, Huang, Sheng, and Zhang]{roborefer}
Enshen Zhou, Jingkun An, Cheng Chi, Yi Han, Shanyu Rong, Chi Zhang, Pengwei
  Wang, Zhongyuan Wang, Tiejun Huang, Lu Sheng, and Shanghang Zhang.
\newblock {RoboRefer: Towards Spatial Referring with Reasoning in
  Vision-Language Models for Robotics}.
\newblock In \emph{Advances in Neural Information Processing Systems
  (NeurIPS)}, 2025{\natexlab{a}}.

\bibitem[Zhou et~al.(2025{\natexlab{b}})Zhou, Xu, Tie, Chen, Zhang, Chu, Zhou,
  and Sun]{liberopro}
Xueyang Zhou, Yangming Xu, Guiyao Tie, Yongchao Chen, Guowen Zhang, Duanfeng
  Chu, Pan Zhou, and Lichao Sun.
\newblock {LIBERO-PRO: Towards Robust and Fair Evaluation of
  Vision-Language-Action Models Beyond Memorization}.
\newblock \emph{arXiv preprint arXiv:2510.03827}, 2025{\natexlab{b}}.

\bibitem[Zitkovich et~al.(2023)Zitkovich, Yu, Xu, Xu, Xiao, Xia, Wu, Wohlhart,
  Welker, Wahid, Vuong, Vanhoucke, Tran, Soricut, Singh, Singh, Sermanet,
  Sanketi, Salazar, Ryoo, Reymann, Rao, Pertsch, Mordatch, Michalewski, Lu,
  Levine, Lee, Lee, Leal, Kuang, Kalashnikov, Julian, Joshi, Irpan, Ichter,
  Hsu, Herzog, Hausman, Gopalakrishnan, Fu, Florence, Finn, Dubey, Driess,
  Ding, Choromanski, Chen, Chebotar, Carbajal, Brown, Brohan, Arenas, and
  Han]{rt2}
Brianna Zitkovich, Tianhe Yu, Sichun Xu, Peng Xu, Ted Xiao, Fei Xia, Jialin Wu,
  Paul Wohlhart, Stefan Welker, Ayzaan Wahid, Quan Vuong, Vincent Vanhoucke,
  Huong Tran, Radu Soricut, Anikait Singh, Jaspiar Singh, Pierre Sermanet,
  Pannag~R. Sanketi, Grecia Salazar, Michael~S. Ryoo, Krista Reymann, Kanishka
  Rao, Karl Pertsch, Igor Mordatch, Henryk Michalewski, Yao Lu, Sergey Levine,
  Lisa Lee, Tsang-Wei~Edward Lee, Isabel Leal, Yuheng Kuang, Dmitry
  Kalashnikov, Ryan Julian, Nikhil~J. Joshi, Alex Irpan, Brian Ichter, Jasmine
  Hsu, Alexander Herzog, Karol Hausman, Keerthana Gopalakrishnan, Chuyuan Fu,
  Pete Florence, Chelsea Finn, Kumar~Avinava Dubey, Danny Driess, Tianli Ding,
  Krzysztof~Marcin Choromanski, Xi Chen, Yevgen Chebotar, Justice Carbajal,
  Noah Brown, Anthony Brohan, Montserrat~Gonzalez Arenas, and Kehang Han.
\newblock {RT-2: Vision-Language-Action Models Transfer Web Knowledge to
  Robotic Control}.
\newblock In \emph{Proceedings of The 7th Conference on Robot Learning}, pages
  2165--2183. PMLR, 2023.

\end{thebibliography}
}

\clearpage
\appendix
\setcounter{page}{1}
\renewcommand{\thepage}{S\arabic{page}}
\setcounter{figure}{0}
\setcounter{table}{0}
\setcounter{equation}{0}
\renewcommand{\thefigure}{S\arabic{figure}}
\renewcommand{\thetable}{S\arabic{table}}
\renewcommand{\theequation}{S\arabic{equation}}
\renewcommand{\theHfigure}{supp.\arabic{figure}}
\renewcommand{\theHtable}{supp.\arabic{table}}
\renewcommand{\theHequation}{supp.\arabic{equation}}
\renewcommand{\theHsection}{supp.\Alph{section}}
\raggedbottom
\setcounter{topnumber}{3}
\setcounter{totalnumber}{5}
\setcounter{dbltopnumber}{2}
\renewcommand{\topfraction}{0.9}
\renewcommand{\textfraction}{0.08}
\renewcommand{\floatpagefraction}{0.7}
\renewcommand{\dblfloatpagefraction}{0.92}
\renewcommand{\dbltopfraction}{0.95}
\makeatletter
\setlength{\@fptop}{0pt}\setlength{\@fpsep}{10pt plus 2pt}\setlength{\@fpbot}{0pt plus 1fil}
\setlength{\@dblfptop}{0pt}\setlength{\@dblfpsep}{10pt plus 2pt}\setlength{\@dblfpbot}{0pt plus 1fil}
\makeatother
\maketitlesupplementary

This supplement covers what the main paper has no room for. Section~\ref{sec:supp_dataset} explains how the benchmark is built and scored. Section~\ref{sec:supp_representation} documents the scene-graph files. Section~\ref{sec:supp_current_results} gives the full numbers behind the six findings. Section~\ref{sec:supp_study_designs} reports three extra experiments that train with the dataset. Figures and tables without an S prefix belong to the main paper, and citations keep its numbering.

\section{Benchmark construction and evaluation}
\label{sec:supp_dataset}
Table~\ref{tab:embodiments} compares the two embodiments. The rest of this section gives the details that Sec.~\ref{sec:benchmark} leaves out.

\begin{table}[!htbp]
\centering
\caption{\textbf{Embodiment settings.} Both use 20\,Hz control and 256$\times$256 images; disturbance limits apply to every protected object (Table~\ref{tab:supp_success_ranges}).}
\label{tab:embodiments}
\scriptsize
\setlength{\tabcolsep}{3pt}
\renewcommand{\arraystretch}{1.08}
\begin{tabularx}{\columnwidth}{@{}l*{2}{>{\raggedright\arraybackslash}X}@{}}
\toprule
\textbf{Setting} & \textbf{\oursF{}} & \textbf{\oursG{}} \\
\midrule
Robot & Franka Panda arm & Fourier GR1 humanoid \\
Action & End-effector delta + gripper & 29 joint targets \\
Cameras & Agent view + wrist & Head (egoview) \\
Candidates & 3 identical bowls & 3 identical cans \\
Anchors & Cookie box, ramekin, plate & 3 containers per task \\
Cells (train / held out) & 40 (28 / 12) & 30 (20 / 10) in each of 12 tasks \\
Horizon (steps) & 220 & 720 \\
Disturbance limit & 3\,cm or $30^\circ$ tilt & 2\,cm \\
\bottomrule
\end{tabularx}
\end{table}

\subsection{Task cells and evaluation budget}
\label{sec:supp_benchmark}

\paragraph{Additional protocol details.}
Directions on Franka follow LIBERO's agent view. A gap is measured along the relation axis, between footprints, or from both anchors, depending on the relation. Some changes cannot be combined, so the companion schedule never pairs the two gap bins, a flip with a moved anchor, or a gap with a flip or a moved anchor. Easy scenes draw textures, clutter, and wording from training pool A, and medium and hard add the unseen pool B (Table~\ref{tab:supp_protocol_settings}).

\paragraph{\oursF{} tasks.}
Table~\ref{tab:franka_tasks} lists the eight reference relations of \oursF{} with their cell split and evaluation items, as Table~\ref{tab:gr1_tasks} does for the twelve \oursG{} tasks. All Franka cells share one tabletop scene family with three identical bowls and three anchors.

\begin{table}[!htbp]
\centering
\footnotesize
\setlength{\tabcolsep}{3pt}
\caption{\textbf{The eight \oursF{} reference relations.} Each is combined with five goal relations (\emph{left of}, \emph{right of}, \emph{in front of}, \emph{behind}, \emph{on}), giving 40 relation cells (28 training, 12 held out). Anchors are the cookie box, ramekin, and plate in six role assignments; each training cell has ten layouts. Eval: items among the 6,000 evaluation items.}
\begin{tabularx}{\columnwidth}{@{}l>{\raggedright\arraybackslash}Xcr@{}}
\toprule
\textbf{reference} & \textbf{example: ``pick up the black bowl \ldots''} & \textbf{train / held out} & \textbf{eval} \\
\midrule
left of & left of the cookie box & 3 / 2 & 816 \\
right of & right of the ramekin & 3 / 2 & 790 \\
in front of & in front of the ramekin & 3 / 2 & 794 \\
behind & behind the cookie box & 3 / 2 & 934 \\
nearest to & nearest to the cookie box & 4 / 1 & 867 \\
between & between the plate and the cookie box & 4 / 1 & 708 \\
next to & next to the ramekin & 4 / 1 & 705 \\
on & on the cookie box & 4 / 1 & 386 \\
\midrule
\textbf{total} & & \textbf{28 / 12} & \textbf{6,000} \\
\bottomrule
\end{tabularx}
\label{tab:franka_tasks}
\end{table}

The 40-cell split appears in main-paper Fig.~\ref{fig:benchmark_organization}. Fig.~\ref{fig:benchmark} expands the evaluation budget of both subsets into conditions and scene variants (Sec.~\ref{sec:protocol}).

\begin{figure}[!htbp]
\centering
\resizebox{\columnwidth}{!}{
\begin{tikzpicture}[x=1cm,y=1cm,font=\scriptsize]
\def\cw{0.74}\def\rh{0.36}\def\orgF{\fontsize{6}{7}\selectfont}
\newcommand{\budgetgrid}[3]{%
  \begin{scope}[shift={(0,#1)}]
  \node[anchor=west,inner sep=0pt,font=\scriptsize\bfseries] at (-1.05,.32) {#2};
  \foreach \r/\name/\nb/\ns in {#3}{
    \node[anchor=east,font=\orgF\bfseries,inner sep=2pt] at (-.04,{-\r*\rh-\rh/2}) {\name};
    \foreach \c/\col in {0/black!18,1/dimVSR!40,2/dimVSR!40,3/dimSSU!40,4/dimSSU!40,5/dimOCD!40,6/dimOCD!40,7/dimSCR!40,8/dimSCR!40}{
      \ifnum\c=0
        \def\val{\nb}\def\tst{--}%
        \ifx\val\tst
          \draw[black!25,line width=.3pt] ({.03},{-\r*\rh-.03}) rectangle ++(\cw-.06,-\rh+.06);
          \node[font=\orgF,text=black!45] at ({\cw/2},{-\r*\rh-\rh/2}) {--};
        \else
          \fill[\col] ({.02},{-\r*\rh-.02}) rectangle ++(\cw-.04,-\rh+.04);
          \node[font=\orgF] at ({\cw/2},{-\r*\rh-\rh/2}) {\nb};
        \fi
      \else
        \fill[\col] ({\c*\cw+.02},{-\r*\rh-.02}) rectangle ++(\cw-.04,-\rh+.04);
        \node[font=\orgF] at ({\c*\cw+\cw/2},{-\r*\rh-\rh/2}) {\ns};
      \fi
    }
  }
  \end{scope}}
\foreach \c/\lab in {0/baseline,1/background,2/clutter,3/synonym,4/flip,5/near gap,6/far gap,7/extra,8/anchor move}{
  \node[anchor=west,rotate=40,inner sep=1pt,font=\orgF] at ({\c*\cw+.22},.62) {\lab};
}
\foreach \a/\b/\name/\col in {1/2/VSR/dimVSR,3/4/SSU/dimSSU,5/6/OCD/dimOCD,7/8/SCR/dimSCR}{
  \fill[\col] ({\a*\cw+.03},.50) rectangle ({(\b+1)*\cw-.03},.56);
}
\budgetgrid{0}{Franka}{0/seen/--/125,1/L1/--/125,2/L2/--/125,3/L3/--/125,4/medium/--/125,5/hard/--/125}
\node[anchor=west,font=\orgF,inner sep=0pt] at (0,-2.38) {$6\times8\times125=6{,}000$ rollouts per checkpoint};
\budgetgrid{-3.15}{GR1}{0/seen/60/60,1/L1/120/120,2/L2/--/120,3/L3/--/120,4/medium/120/120,5/hard/120/120}
\node[anchor=west,font=\orgF,inner sep=0pt] at (0,-5.53) {$(60+3\times120)\times9+2\times120\times8=5{,}700$ rollouts per checkpoint};
\end{tikzpicture}}
\caption{\textbf{Evaluation budget.} Items per condition (rows) and scene variant (columns), each run once from a frozen start state. Franka has 125 items per sub-factor in every condition and no baseline item. GR1 has one baseline and eight primary variants per base scene (60 seen, 120 each for easy, medium, and hard). L2 and L3 are the medium and hard episodes with the companions removed. Medium/hard primary variants include one/two-to-four companions.}
\label{fig:benchmark}
\end{figure}

\subsection{Scene construction, training data, and protocol details}
\label{sec:supp_construction}

\paragraph{Training data.} The Franka export contains approximately 3.63\,M frames. Table~\ref{tab:training_data} lists retained demonstration counts for both embodiments by sub-factor. Clean demonstrations are generated with a MimicGen-style controller from source demonstrations and accepted only when the replay is exact and the scorer marks it strictly successful. Perturbed demonstrations come from a SkillGen-style planner that plans the transfers with cuRobo against the exact collision geometry and executes short scripted grasp and release segments.

\begin{table}[!htbp]
\centering
\scriptsize
\setlength{\tabcolsep}{3pt}
\renewcommand{\arraystretch}{1.08}
\caption{\textbf{Training-data distribution across both embodiments.} Counts are retained demonstrations, not evaluation rollouts. The last column gives Franka layouts with demonstrations / eligible layouts (280 total); gap, flip, and anchor move exclude the 40 \emph{on} layouts. Franka nominally supplies 20 baseline and ten perturbed demonstrations per layout and sub-factor; GR1 supplies 1,000 per task: 200 baseline and 100 per sub-factor. Lighting belongs to background; added candidates are bowls on Franka and cans on GR1.}
\label{tab:training_data}
\resizebox{\columnwidth}{!}{%
\begin{tabular}{@{}lrrrr@{}}
\toprule
\textbf{Demonstrations} & \shortstack{\textbf{Franka}\\\textbf{episodes}} & \shortstack{\textbf{GR1}\\\textbf{episodes}} & \textbf{Total} & \shortstack{\textbf{Franka}\\\textbf{layouts}} \\
\midrule
Baseline & 5,566 & 1,447 & 7,013 & 280 / 280 \\
VSR background & 2,788 & 1,297 & 4,085 & 280 / 280 \\
VSR clutter & 2,767 & 1,383 & 4,150 & 278 / 280 \\
SSU synonym & 2,783 & 1,318 & 4,101 & 280 / 280 \\
SSU flip & 2,375 & 1,027 & 3,402 & 239 / 240 \\
OCD near gap & 2,394 & 1,319 & 3,713 & 240 / 240 \\
OCD far gap & 2,364 & 1,458 & 3,822 & 238 / 240 \\
SCR extra candidate & 2,682 & 1,193 & 3,875 & 269 / 280 \\
SCR anchor move & 2,379 & 1,558 & 3,937 & 239 / 240 \\
\midrule
\textbf{Total} & \textbf{26,098} & \textbf{12,000} & \textbf{38,098} & 280 / 280 \\
\bottomrule
\end{tabular}}

\end{table}

\begin{table*}[!tp]
\centering
\caption{\textbf{Franka sub-factor definitions and configured settings.} S is the training inventory; U contains unseen textures, clutter assets, or relation paraphrases. Gap values are in cm and use the relation-specific edge-distance measure, not 3D centre distance. Near and far name separate bins within each level; each evaluation bin moves beyond its corresponding training bin. Lighting is bundled with background, so there are eight primary sub-factors. Values describe sampling settings; accepted scenes must pass the construction gates.}
\label{tab:supp_protocol_settings}
\footnotesize
\setlength{\tabcolsep}{4pt}
\renewcommand{\arraystretch}{1.12}
\begin{tabularx}{\textwidth}{@{}p{1.65cm}>{\raggedright\arraybackslash}X*{4}{>{\raggedright\arraybackslash}p{2.25cm}}@{}}
\toprule
\textbf{Change} & \textbf{What changes} & \textbf{Training} & \textbf{Easy} & \textbf{Medium} & \textbf{Hard} \\
\midrule
Background & Table texture, wall, floor, and lighting; object textures fixed & Pool S & New combination from S & Half of items use U & Pool U \\
Lighting & Multiplier of nominal light intensity, sampled on the dim or bright side & 0.8--1.25 & 0.7--0.8 or 1.25--1.4 & 0.35--0.55 or 1.5--1.7 & 0.27--0.35 or 1.7--1.95 \\
Clutter & Added non-target household objects & 1--2 from S & 3 from S & 4--5; half from U & 5--6 from U \\
Synonym & Reword instruction; relation and target unchanged & Pool S & S sentence absent from training & Pool U & Longest valid U form \\
Flip & Edit reference relation with anchor fixed; target changes & Reference edit; goal fixed & Same rule on new layouts & Reference edit plus goal edit, or U wording & Reference edit in U wording; goal edit optional \\
Near gap & Lower target--anchor gap bin & 0.5--4 & 5--6.5 & 8--12 & 12--16 \\
Far gap & Upper target--anchor gap bin & 4--8 & 8--10 & 12--16 & 16--20 \\
Extra bowls & Added identical candidate bowls & 0--1 & +1 & +2 & +2 \\
Anchor move & Move the reference anchor so the same instruction selects another bowl & One anchor; bowls and goal fixed & Target-changing move & Target-changing move; nearest-rule violation preferred & Move $\geq$14\,cm; target changes \\
\bottomrule
\end{tabularx}
\end{table*}

\paragraph{Scene gates.} Training layouts and evaluation scenes are gated for geometry (7\,mm object gaps before settling, 2\,cm to the fixtures), a 12\,cm robot corridor for added objects, visibility and reach, physics (drift $\leq$ 5\,mm, tilt $\leq$ 5$^\circ$ after settling), a unique referent with an initially false and feasible goal, a candidate-to-background contrast of at least 5 $\Delta L^{*}$ under the scene's lighting, and a near-copy distance to every other state: at least 1.5\,cm from a training layout to every evaluation state, and a 2\,cm threshold on the mean object displacement, with candidates and anchors permuted, between an evaluation item and every training layout, demonstration start state, and evaluation item of another base. Validated start jitter is bounded by $\pm1$\,cm, with labels and physics re-checked on every jitter state. Held-out cells have no demonstrations and appear only in evaluation scenes. Instruction-changing conditions can also alter the relation pair of a training cell.

\paragraph{Level structure.} On Franka, the seen condition takes its scenes from the training layouts of the 28 training cells. The other five conditions (L1--L3, medium, hard) use new base scenes over all 40 cells, with about 70\% of their items in training cells and 30\% in held-out cells, and anchor assignments balanced within each cell. At hard, 69\% of the items compose three changes, 30\% four, and 1\% five. A sub-factor that is not defined on an \emph{on} scene (the gap, flip, and anchor-move sub-factors) takes a second scene of another base, so no column falls short. The two single-change sets are re-gated after the companions are stripped. A level is frozen only when every column holds its 125 items.

\paragraph{Shortcut flags.} Two flags are recorded for every layout and scene: \emph{anchor-blind} (the relation word alone identifies the target) and \emph{nearest-rule} (the nearest candidate to the named anchor is the target). The training layouts cap each flag at one third of a cell. The evaluation sets hold the nearest-rule share of every level at 60 $\pm$ 10\% of items by construction, blind to any policy result, and record the anchor-blind flag for every item. These controls reduce overlap with training arrangements without establishing the absence of every possible shortcut. The Franka demonstrations end within 272 control steps, against a 220-step rollout horizon. The GR1 planner ends within 328 of the 720-step horizon.

\begin{figure*}[!tp]
\centering
\resizebox{\textwidth}{!}{\input{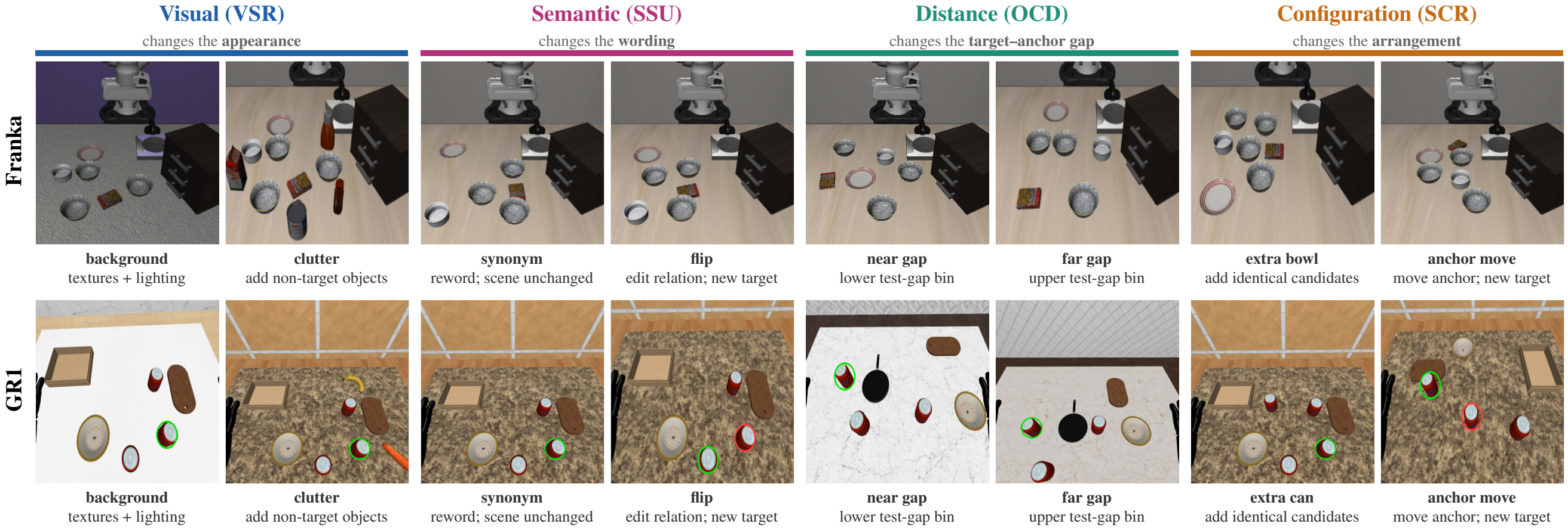}}
\caption{\textbf{Examples of the four dimensions on both embodiments.} Each dimension has two sub-factors, so each row shows eight scenes with a short explanation beneath each. Background includes lighting as one joint appearance change. Near and far denote the lower and upper test-gap bins, not movement toward or away from an anchor. Synonyms preserve the relation and target, while flips and anchor moves change the target. Rings on the GR1 scenes identify current (green) and previous (red) targets and are hidden from the policy.}
\label{fig:dimensions}
\end{figure*}

\subsection{Relation rules and success ranges}
\label{sec:supp_success_ranges}
Table~\ref{tab:supp_success_ranges} lists the rule behind every relation and the tolerance of every rollout check. The same rules are used twice. They resolve the referent when a scene is built, and they score the goal when a rollout ends. A scene is accepted only if exactly one candidate satisfies the reference relation and the goal is not yet satisfied. The two subsets share the relation rules and differ in the rollout checks, which follow their simulators. On \oursF{}, the region of a directional goal is fixed by where the goal anchor stands at the start.

\begin{table*}[!tp]
\centering
\footnotesize
\setlength{\tabcolsep}{4pt}
\renewcommand{\arraystretch}{1.12}
\caption{\textbf{Measured quantities and success ranges.} Top: the rule that decides whether a relation holds, used both to resolve the referent and to score the goal. Bottom: the rollout checks behind $S_i$, $C_i$, and $D_i$ (Sec.~\ref{sec:protocol}). Positions are bounding-box centres; the footprint gap is the horizontal distance between two bounding boxes. A dash means the check is not applied.}
\label{tab:supp_success_ranges}
\begin{tabularx}{\textwidth}{@{}p{3.0cm}>{\raggedright\arraybackslash}X>{\raggedright\arraybackslash}p{4.6cm}>{\raggedright\arraybackslash}p{4.6cm}@{}}
\toprule
\textbf{Relation or check} & \textbf{Measured quantity} & \textbf{Success range, \oursF{}} & \textbf{Success range, \oursG{}} \\
\midrule
left of, right of, in front of, behind & Offset of the object centre from the anchor centre & Inside the relation's quadrant, $>$0.5\,cm from its boundary & Same \\
next to & Footprint gap to the anchor & Below the scene radius (5\,cm in training scenes) & -- (not a GR1 reference) \\
nearest to & Footprint gap to the anchor, over all candidates & Smallest gap, $\geq$0.5\,cm ahead of the runner-up & Same \\
between & Position $t$ along the line joining the two anchor centres; perpendicular offset & $0.25<t<0.75$ and offset $<$6\,cm & Same \\
on & Support by the anchor & In contact, centre inside the anchor footprint, base within 2\,cm of its top & Centre inside the footprint (1\,cm inset), base above the counter, tilt $<30^\circ$ \\
\midrule
Selection ($S_i$) & First candidate lifted & Target rises $>$2\,cm while held for 5 consecutive steps & -- (first lift not recorded) \\
Placement ($C_i$) & Goal relation and rest of the target at the end & Relation holds and target moves $<$0.5\,cm over the last 20 steps (1\,s) & Relation holds, target within $15^\circ$ of upright, released, speed $<$0.05\,m/s \\
Disturbance ($D_i$) & Final displacement and tilt of every protected object & $\leq$3\,cm and $\leq30^\circ$ & $\leq$2\,cm \\
Horizon & Control steps at 20\,Hz & 220 (11\,s) & 720 (36\,s) \\
\bottomrule
\end{tabularx}
\end{table*}

\subsection{Data diversity}
\label{sec:supp_diversity_stats}
The two subsets are diverse in different ways (Table~\ref{tab:supp_diversity}). \oursF{} keeps one scene family and varies the arrangement and the language, with about 93 demonstrations per layout. \oursG{} varies the objects and the layouts, with twelve tasks, eight anchor types, and about four demonstrations per layout. Both give every sub-factor its own demonstrations at training strength. Evaluation then adds what training never shows: larger gaps, unseen backgrounds, clutter and wording, and held-out relation cells. The Franka evaluation set alone has 751 distinct instructions.

\begin{table}[!htbp]
\centering
\footnotesize
\setlength{\tabcolsep}{3pt}
\renewcommand{\arraystretch}{1.08}
\caption{\textbf{Diversity of \ours{}.} Training rows count the released demonstrations; ranges cover training and evaluation settings (Table~\ref{tab:evaluation_protocol}).}
\label{tab:supp_diversity}
\begin{tabularx}{\columnwidth}{@{}>{\raggedright\arraybackslash}Xrr@{}}
\toprule
& \textbf{\oursF{}} & \textbf{\oursG{}} \\
\midrule
Tasks (scene families) & 1 & 12 \\
Anchor object types & 3 & 8 \\
Relation cells (train / held out) & 28 / 12 & 20 / 10 per task \\
Training layouts & 280 & 3,093 \\
Training demonstrations & 26,098 & 12,000 \\
Training frames & 3.63\,M & 3.18\,M \\
Distinct training instructions & 2,676 & 719 \\
Sub-factors with demonstrations & 8 + baseline & 8 + baseline \\
Candidates per scene & 3--5 & 3--5 \\
Clutter objects per scene & 0--6 & 0--6 \\
Lighting multiplier & 0.27--1.95 & 0.27--1.95 \\
Background styles (train / held out) & pools A / B & 6 / 6 \\
Evaluation items & 6,000 & 5,700 \\
Evaluation base scenes & 126 & 420 \\
\bottomrule
\end{tabularx}
\end{table}

\subsection{\oursG{}: tasks, generation, observation, and scoring}
\label{sec:supp_gr1}

\paragraph{Tasks and anchors.} The twelve tasks are derived from the RoboCasa GR1 pick-and-place tasks and named by the source and target container of the original task. The target container is the main anchor that goals refer to, the source container a second anchor, and a bowl or cutting board the third (Table~\ref{tab:gr1_tasks}). Containers are scaled by 0.6 so that one model has the same size in every task. Every scene holds three identical cans.

\begin{table}[!htbp]
\centering
\footnotesize
\setlength{\tabcolsep}{4pt}
\caption{\textbf{The twelve \oursG{} tasks.} Each has the same 30 relation cells (20 training, 10 held out), 1,000 training demonstrations, and 475 evaluation episodes (260 in training cells, 215 in held-out cells).}
\begin{tabular}{@{}ll@{}}
\toprule
\textbf{task} & \textbf{anchors (main, second, third)} \\
\midrule
CuttingboardToPan & pan, cutting board, bowl \\
CuttingboardToPot & pot, cutting board, bowl \\
CuttingboardToCardboardBox & cardboard box, cutting board, bowl \\
PlacematToBowl & bowl, placemat, cutting board \\
PlacematToPlate & plate, placemat, bowl \\
PlateToBowl & bowl, plate, cutting board \\
PlateToPan & pan, plate, bowl \\
PlateToPlate & plate, second plate, bowl \\
PlateToCardboardBox & cardboard box, plate, bowl \\
TrayToPlate & plate, tray, bowl \\
TrayToPot & pot, tray, bowl \\
TrayToCardboardBox & cardboard box, tray, bowl \\
\bottomrule
\end{tabular}
\label{tab:gr1_tasks}
\end{table}

\paragraph{Cells and splits.} References are \emph{left of}, \emph{right of}, \emph{in front of}, \emph{behind}, \emph{nearest to}, and \emph{between}. Goals are the four directions and \emph{on top of}. Each task has 20 training cells and 10 held-out cells, and the evaluation set uses five of each per task. Training layouts use seeds below 1000 and background styles 0--5. The seen level reuses training layouts. Every other level uses new layouts (seeds from 1000 in training cells and from 2000 in held-out cells) with styles 6--11, which never appear in training. The evaluation set contains 5,700 episodes, 3,120 in training cells and 2,580 in held-out cells, on 420 base scenes: 60 at seen and 120 each at easy, medium, and hard. Per level it holds 540 seen, 1,080 L1, 960 L2, 960 L3, 1,080 medium, and 1,080 hard episodes (Fig.~\ref{fig:benchmark}). The scripted planner solved every episode before release, and a re-run of 264 sampled episodes solved 262.

\paragraph{Training demonstrations.} The training strength of each sub-factor is milder than the evaluation easy level. Demonstrations are spread round-robin over the 20 training cells. Cells where the planner succeeds less often, mostly in the cardboard-box tasks, contribute fewer, between 20 and 69 per cell. The twelve datasets are released in LeRobot v2.0 format, with episodes of 211--328 steps and 89--98 distinct instructions per task.

\paragraph{Observation and action.} The policy input at every step is the head camera (\texttt{egoview}, rendered at 640$\times$400, zero-padded to a square and resized to 256$\times$256), the joint positions of the right and left arm (7 each), the waist (3), and the right and left hand (6 each), and the instruction in the GR00T prompt format. The action is the same five parts as absolute joint targets at 20\,Hz, 29 values in total. The head camera is mounted as in the original RoboCasa GR1 tasks and follows the waist when the robot turns or bends.

\paragraph{Success rule.} An episode runs for at most 720 steps (36\,s) and is checked every 10 steps. It succeeds when the target can satisfies the goal relation, stands within 15$^\circ$ of upright, no other object moved more than 2\,cm, and the robot has released it and it is at rest (speed below 0.05\,m/s). The harness reports success per split, level, dimension, sub-factor, and task, resumes a stopped run, and accepts any policy that maps the observation dictionary to a 29-vector or an action chunk.

\paragraph{Levels.} The levels follow Sec.~\ref{sec:protocol}, with cans in place of bowls. Hard recipes of three, four, and five changes are equally frequent, and the exclusions are the same as on Franka.

\subsection{\oursG{}: policy training and evaluation}
\label{sec:supp_gr1_training}

The GR1 policies in Table~\ref{tab:main_results_gr1} are fine-tuned on all twelve \oursG{} datasets jointly, without the 4 demonstrations whose videos do not decode (11,996 demonstrations, 3.18\,M frames). Budgets are stated in samples and epochs over these frames.
\paragraph{GR00T N1.7.} The policy is initialized from the public GR00T-N1.7-3B checkpoint~\cite{grootn17} with its RoboCasa GR1 tabletop embodiment head, which natively outputs the 29-D joint action. The language model and the vision tower stay frozen. The projector, the diffusion action head, and the vision--language layer norm are trained. The input is the head-camera frame resized to 224$\times$224, the 29-D joint state, and the instruction. The output is an 8-step chunk (0.4\,s), with arm and hand actions relative to the current joint state and the waist absolute, executed in full before the next query. The policy is fine-tuned for 80k iterations at batch size 480 ($\approx$38\,M samples, $\approx$12 epochs) with AdamW, a cosine learning-rate schedule with a peak of $10^{-4}$, weight decay $10^{-5}$, gradient clipping at 1.0, bf16, and color-jitter augmentation, using data parallelism on three A100 80\,GB GPUs.

\paragraph{$\pi_{0.5}$.} $\pi_{0.5}$~\cite{pi05} is fully fine-tuned with openpi. Its vision--language model (SigLIP and Gemma 2B) is initialized from the RoboCasa365 $\pi_{0.5}$ pre-training checkpoint and its action expert, action projections, and time MLP from \texttt{pi05\_base}. The input is the head-camera frame resized with padding to 224$\times$224, the quantile-normalized joint state discretized into the prompt, and the instruction; the 29-D state and action are zero-padded to 32. The policy predicts a 16-step chunk (0.8\,s) with arm and waist actions as deltas to the state at query time and the hand commands absolute, and executes all 16 steps before the next query. It is fine-tuned for 30k iterations at batch size 256 ($\approx$7.7\,M samples, $\approx$2.4 epochs) with AdamW, a peak learning rate of $5\times10^{-5}$ after a 1k-step linear warmup, gradient clipping at 1.0, and an EMA decay of 0.999; the EMA weights are evaluated. Training uses four A100 80\,GB GPUs with fully sharded data parallelism.

\paragraph{LaWAM.} LaWAM is initialized from its public pre-training checkpoint (Qwen3-VL-2B with the latent world model and the flow-matching action head) and fine-tuned with LeRobot with only the token embeddings frozen. The input is the head-camera frame, the 29-D joint state, which conditions the action head, and the instruction. The policy predicts a 16-step chunk of absolute joint targets and executes it in full. The schedule spans 25k updates at batch size 256 with AdamW, a peak learning rate of $10^{-4}$ after a 1.5k-update warmup, and cosine decay, without image augmentation, on one to two A100 80\,GB GPUs with gradient accumulation. The final checkpoint at 25k updates (6.4\,M samples, $\approx$2.0 epochs) is evaluated.

\paragraph{GAM.} GAM is initialized from its official pre-trained checkpoint. The layers whose shape depends on the 7-D Franka action and proprioception are re-initialized for the 29-D GR1 interface, and the frozen depth teacher supplies pseudo-depth targets because the dataset has no ground-truth depth. The policy predicts an 8-step chunk of absolute joint targets from the head-camera frame, the joint state, and the instruction. The previous-action input is always masked, since the recorded previous chunk is a shortcut during training. The schedule spans 150k iterations at batch size 24 with AdamW, a peak learning rate of $5\times10^{-5}$ ($\times$10 for the action head) after a 500-step warmup, and cosine decay, on one to four A100 80\,GB GPUs. The final checkpoint at 150k iterations (3.6\,M samples, $\approx$1.1 epochs) is evaluated.

The training budgets are not epoch-matched ($\approx$12, 2.4, 2.0, and 1.1 epochs for GR00T N1.7, $\pi_{0.5}$, LaWAM, and GAM). MolmoAct2 and $\pi_{\mathrm{RL}}$ are fine-tuned on the same demonstrations through the same 29-D interface.

\paragraph{Evaluation.} Seen exists only in training cells, and every other level pools training and held-out cells. The 0-shot column uses the GR00T N1.7 base checkpoint on all 5,700 episodes, and the $\pi_{0.5}$ and LaWAM fine-tuning initializations on a stratified subset of 605 episodes. GAM has no 0-shot score because its released checkpoint has only 7-D Franka action layers. MolmoAct2 and $\pi_{\mathrm{RL}}$ have none either.

\section{Scene-graph representation and artifacts}
\label{sec:supp_representation}
Section~\ref{sec:representation} defines the graph. This section documents what is stored, how it is checked, and which files are released.

\subsection{Scene-graph fields and export checks}
\label{sec:supp_graph_fields}
\paragraph{Layout hierarchy.}
The three tiers are built from the simulator state and the scoring rules, with no manual labels (Fig.~\ref{fig:hierarchy}). $\mathcal{T}_1$ stores the frame, the object counts, the distance regime, the resolved referent, and the split of the instruction into selection and placement. $\mathcal{T}_2$ lists, for each anchor, the relations every candidate satisfies and marks the cross-anchor traps. $\mathcal{T}_3$ attaches the measured value to every edge and marks the goal. Contact relations carry no metric value.

\paragraph{Trajectory graphs.}
Demonstrations and rollouts extend the hierarchy through time in a Hydra-compatible graph~\cite{hydra}. The six layers hold the following. \emph{Site}: the scene, the instruction, and its decomposition. \emph{Areas}: the support surfaces. \emph{Zones}: the candidates around each anchor, the relations they satisfy, and the traps. \emph{Places}: the boundary polygon of each relation region, with the goal flagged. \emph{Objects}: geometry, pose, contacts, and the held, role, and target flags. \emph{End effectors}: pose, opening, held object, action, and phase at every control step, with one gripper node on Franka and one node per hand plus the waist on GR1. \emph{Located-in}, \emph{holding}, and \emph{next-pose} edges link objects to places, effectors to grasped objects, and consecutive steps. Point clouds are sampled from the simulator meshes.

\paragraph{Export checks.}
Every exported graph must pass four checks: one parent per node, a unique initial referent that matches the target, a final goal edge that agrees with the scorer, and holding edges that agree with the simulator state.

\begin{figure*}[!tp]
\centering
\resizebox{\textwidth}{!}{\input{figures/tikz_hierarchy}}
\caption{\textbf{The three-tier layout representation $\mathcal{H}$.} $\mathcal{T}_1$ fixes the frame and splits the instruction into selection and placement. $\mathcal{T}_2$ lists, per named anchor, the predicates each candidate satisfies (only bowl 1 is \emph{right of} the cookie box, every bowl is \emph{left of} the ramekin) and marks cross-anchor traps. $\mathcal{T}_3$ attaches the measured quantity to every edge. The same rules score the rollouts. Shown on a Franka layout. The GR1 layouts use the same tiers with cans and containers.}
\label{fig:hierarchy}
\end{figure*}

\subsection{Supervision-target serialization}
\label{sec:supp_hierarchy_serial}
\label{subsec:exp_hierarchy}

The hierarchy is also written as text for every demonstration, so that a policy can be trained to predict it. There are three targets (symbolic, metric, and both), for example
\begin{quote}\footnotesize\texttt{<scene\_graph> T1: select(right\_of, cookie\_box) -> place(left\_of, plate) |\\T2: cookie\_box[bowl\_1:right\_of/next\_to, bowl\_2:in\_front\_of, bowl\_3:behind] ;\\ramekin[bowl\_1:left\_of/nearest\_to, \ldots, bowl\_3:left\_of(TRAP)] ; plate[\ldots]\\-> target=bowl\_1 </scene\_graph>\\<metric> cookie\_box=[71.3,-1.8,-0.3]cm, bowl\_1=[74.2,11.9,1.3]cm, \ldots ;\\gap(bowl\_1, cookie\_box)=4.5cm, regime=train\_base\_0.5\_to\_5cm ; goal\_anchor(plate)=\ldots </metric>}\end{quote}
Section~\ref{sec:supp_supervision_design} uses these labels for training.

\subsection{Trajectory exports}
\label{sec:supp_trajectory}

Each trajectory scene graph is exported as one folder. Table~\ref{tab:supp_trajectory_files} lists the exported files. Edges are stored in the per-step frames of \texttt{hierarchy.json} and in the final Spark-DSG-style graph with the complete gripper history. The supervision strings of Sec.~\ref{sec:supp_hierarchy_serial} are stored as \texttt{supervision\_targets} in \texttt{summary.json}.

\begin{table}[!htbp]
\centering
\small
\setlength{\tabcolsep}{4pt}
\caption{\textbf{Files of one trajectory scene graph.}}
\begin{tabularx}{\columnwidth}{@{}lX@{}}
\toprule
\textbf{file} & \textbf{content} \\
\midrule
\texttt{hierarchy.json} & per-step frames: nodes, edges with values, dynamic points; surface points; provenance \\
\texttt{scene\_graph.json} & Spark-DSG graph of the final step with the gripper trajectory and holding history \\
\texttt{tiers.json} & $\mathcal{T}_1$/$\mathcal{T}_2$/$\mathcal{T}_3$ of the start state and the three supervision strings \\
\texttt{summary.json} & layer and edge counts, phases, events (grasp, lift, release, completion) \\
\texttt{verification.json} & integrity check (one parent per node, unique referent, goal consistency, holding flags) \\
\texttt{geometry.npz} & point clouds per step (object 700, fixture 3,200, arm 6,000, table 7,000 points) \\
\texttt{viewer.html} & interactive 3D viewer of the trajectory and its graph \\
\bottomrule
\end{tabularx}
\label{tab:supp_trajectory_files}
\end{table}

\section{Full results for the main findings}
\label{sec:supp_current_results}
\begin{table}[t]
\centering
\small
\setlength{\tabcolsep}{3pt}
\renewcommand{\arraystretch}{1.08}
\caption{\textbf{$\pi_{0.5}$ across spatial dimensions on Franka after training.} RSR (\%). L1--L3 increase single-change strength. Each sub-factor has 125 scene items; dimension rows pool 250 and overall pools 1,000, excluding baseline variants. Overall values match Table~\ref{tab:main_results}.}
\begin{tabular*}{\columnwidth}{@{\extracolsep{\fill}}l rrr@{}}
\toprule
\textbf{Dimension / sub-factor} & \textbf{L1 (easy)} & \textbf{L2} & \textbf{L3} \\
\midrule
\textbf{Visual} (\VSR{}) & \textbf{72.8} & \textbf{65.6} & \textbf{59.6} \\
\quad background & 76.0 & 66.4 & 60.0 \\
\quad clutter & 69.6 & 64.8 & 59.2 \\
\addlinespace[2pt]
\textbf{Semantic} (\SSU{}) & \textbf{68.4} & \textbf{54.0} & \textbf{49.6} \\
\quad synonym & 58.4 & 41.6 & 37.6 \\
\quad flip & 78.4 & 66.4 & 61.6 \\
\addlinespace[2pt]
\textbf{Distance} (\OCD{}) & \textbf{78.8} & \textbf{73.2} & \textbf{66.0} \\
\quad near gap & 81.6 & 76.8 & 72.0 \\
\quad far gap & 76.0 & 69.6 & 60.0 \\
\addlinespace[2pt]
\textbf{Configuration} (\SCR{}) & \textbf{80.4} & \textbf{77.6} & \textbf{72.4} \\
\quad extra candidate & 79.2 & 75.2 & 78.4 \\
\quad anchor move & 81.6 & 80.0 & 66.4 \\
\midrule
\textbf{Overall} & \textbf{75.1} & \textbf{67.6} & \textbf{61.9} \\
\bottomrule
\end{tabular*}
\label{tab:supp_pi05_dimensions}
\end{table}

\begin{table*}[t]
\centering
\scriptsize
\setlength{\tabcolsep}{3pt}
\renewcommand{\arraystretch}{1.1}
\caption{\textbf{Franka trained results by change dimension (\%).} RSR of the Table~\ref{tab:main_results} checkpoints on seen and easy (L1--L3), split by the changed dimension (250 items per dimension and level). Best per column in bold.}
\vspace{-5pt}
\resizebox{\textwidth}{!}{%
\begin{tabular}{@{}ll cccc cccc cccc cccc@{}}
\toprule
& & \multicolumn{4}{c}{\VSR{}} & \multicolumn{4}{c}{\SSU{}} & \multicolumn{4}{c}{\SCR{}} & \multicolumn{4}{c}{\OCD{}} \\
\cmidrule(lr){3-6} \cmidrule(lr){7-10} \cmidrule(lr){11-14} \cmidrule(lr){15-18}
\textbf{Fam.} & \textbf{Policy} & seen & L1 & L2 & L3 & seen & L1 & L2 & L3 & seen & L1 & L2 & L3 & seen & L1 & L2 & L3 \\
\midrule
\multirow{3}{*}{Gen.} & $\pi_{0.5}$~\cite{pi05} & 86.0 & 72.8 & 65.6 & 59.6 & 86.4 & 68.4 & 54.0 & 49.6 & 80.4 & 80.4 & 77.6 & 72.4 & 82.8 & 78.8 & 73.2 & 66.0 \\
 & GR00T N1.7~\cite{grootn17} & 87.2 & 67.6 & 58.8 & 44.8 & 88.0 & 54.8 & 50.8 & 42.4 & 85.2 & 74.0 & 65.2 & 61.2 & \textbf{90.8} & 74.4 & 66.0 & 59.6 \\
 & OpenVLA-OFT~\cite{openvlaoft} & 77.2 & 24.8 & 17.6 & 17.2 & 58.0 & 19.2 & 13.6 & 10.8 & 58.8 & 14.4 & 15.6 & 18.0 & 59.2 & 15.6 & 15.6 & 13.6 \\
\midrule
\multirow{2}{*}{Geo.} & GAM~\cite{gam} & 30.4 & 6.4 & 5.2 & 7.2 & 21.2 & 4.0 & 2.4 & 1.6 & 16.8 & 4.0 & 3.6 & 5.2 & 21.2 & 4.4 & 4.8 & 2.0 \\  
 & Spatial Forcing~\cite{spatialforcing} & 72.4 & 24.0 & 21.0 & 23.2 & 49.6 & 18.9 & 13.7 & 10.8 & 46.8 & 15.2 & 18.9 & 20.0 & 54.0 & 22.6 & 20.9 & 17.2 \\
\midrule
\multirow{2}{*}{WM} & LaWAM~\cite{lawam} & 89.6 & 74.0 & 64.8 & 44.8 & 89.2 & 66.8 & 56.0 & 50.0 & 81.6 & 78.4 & 75.2 & 75.6 & 88.8 & 76.4 & 68.8 & 62.0 \\
 & Fast-WAM~\cite{fastwam} & 61.6 & 15.2 & 11.6 & 12.4 & 42.4 & 14.0 & 7.6 & 7.6 & 46.8 & 9.6 & 8.4 & 12.8 & 49.6 & 13.6 & 12.4 & 12.8 \\  
\midrule
\multirow{2}{*}{Rea.} & MolmoAct2~\cite{molmoact2} & 83.2 & 72.0 & 63.6 & 53.2 & 81.2 & 64.8 & 52.8 & 48.8 & 76.8 & 73.2 & 71.2 & 70.0 & 76.8 & 63.2 & 66.0 & 55.6 \\
 & InstructVLA~\cite{instructvla} & 79.2 & 50.0 & 46.8 & 38.8 & 82.0 & 48.8 & 34.4 & 36.0 & 72.8 & 58.4 & 50.8 & 52.0 & 73.2 & 60.4 & 56.4 & 43.2 \\
\midrule
\multirow{2}{*}{RL} & $\pi_{\mathrm{RL}}$~\cite{pirl} & \textbf{92.8} & \textbf{79.6} & \textbf{74.4} & \textbf{63.2} & \textbf{94.4} & \textbf{73.6} & \textbf{59.6} & \textbf{54.4} & \textbf{89.2} & \textbf{83.6} & \textbf{83.2} & \textbf{78.4} & 90.0 & \textbf{79.2} & \textbf{78.4} & \textbf{66.8} \\
 & SimpleVLA-RL~\cite{simplevlarl} & 78.0 & 18.0 & 17.2 & 18.4 & 57.2 & 14.8 & 11.2 & 8.0 & 56.4 & 16.0 & 16.0 & 14.4 & 58.8 & 13.6 & 17.2 & 15.6 \\
\bottomrule
\end{tabular}}
\vspace{-5pt}
\label{tab:main_results_dim_supp}
\end{table*}

\begin{table*}[!t]
\centering
\small
\setlength{\tabcolsep}{2.5pt}
\renewcommand{\arraystretch}{1.1}
\caption{\textbf{Finding 2: selection versus target--anchor distance on Franka after training.} $M_{75}$ is the gap where fitted selection falls to 75\%; larger values indicate greater distance tolerance. CI: confidence interval. Slope: local change in selection probability at 75\%, in percentage points (pp) per cm. --: no crossing estimate reported. The seven policies of Findings 2--5 are reported; zero-shot crossings are not.}
\label{tab:f2_acuity}
\begin{tabular*}{\textwidth}{@{\extracolsep{\fill}}l r l r l@{}}
\toprule
& \multicolumn{2}{c}{\textbf{75\% gap (cm)}} & \multicolumn{2}{c}{\textbf{Slope (pp/cm)}} \\
\cmidrule(lr){2-3}\cmidrule(l){4-5}
\textbf{Policy} & $M_{75}$ & \textbf{95\% CI} & \textbf{Est.} & \textbf{95\% CI} \\
\midrule
$\pi_{0.5}$ & 13.3 & 11.9--15.1 & $-2.7$ & $[-3.6,\,-1.9]$ \\
GR00T N1.7 & 12.9 & 11.5--15.0 & $-2.5$ & $[-3.4,\,-1.7]$ \\
OpenVLA-OFT & -- & -- & $-0.9$ & $[-2.0,\,0.3]$ \\
Spatial Forcing & -- & -- & $-0.3$ & $[-1.4,\,0.8]$ \\
LaWAM & 11.5 & 9.9--13.4 & $-2.8$ & $[-3.7,\,-1.9]$ \\
InstructVLA & 7.2 & 4.4--9.2 & $-2.9$ & $[-3.8,\,-2.0]$ \\
$\pi_{\mathrm{RL}}$ & 13.3 & 11.8--15.6 & $-2.5$ & $[-3.4,\,-1.6]$ \\
\midrule
\multicolumn{5}{@{}l}{Negative slope with 95\% CI below zero: 5/7 policies.} \\
\bottomrule
\end{tabular*}

\end{table*}

\begin{table*}[t]
\centering
\footnotesize
\setlength{\tabcolsep}{3pt}
\caption{\textbf{Finding 3: when the target changes, does selection follow the anchor or the old target?} Anchor move: the anchor named in the instruction is relocated so that another bowl satisfies the relation; relation flip: the relation word is replaced so that another bowl is named, in the same scene. Shares are of the \emph{first lift} over all rollouts of the column (one rollout per item, single-change levels L1, L2e, L3e pooled, 375 items per column): the new (instructed) target, the old target (the bowl the unperturbed scene named), another bowl, or no lift; they sum to 100 up to rounding. Old target: share of all rollouts. Old/wrong = old target / (old target + other), the share of the wrong first lifts that went to the old target; with three bowls per scene a pick among the two wrong bowls at random gives 50\,\%, the reference. Brackets: 95\,\% interval of old/wrong over base scenes (2000 resamples; resamples without a wrong lift skipped); bold: the interval excludes 50\,\%. SR: success on the column.}
\resizebox{\textwidth}{!}{%
\begin{tabular}{@{}ll cccccc @{\hspace{10pt}} cccccc@{}}
\toprule
& & \multicolumn{6}{c}{\textbf{anchor move: first lift (\%)}} & \multicolumn{6}{c}{\textbf{relation flip: first lift (\%)}} \\
\cmidrule(lr){3-8}\cmidrule(lr){9-14}
\textbf{Family} & \textbf{Policy} & new target & old target & old/wrong & other & no lift & SR & new target & old target & old/wrong & other & no lift & SR \\
\midrule
\multicolumn{14}{@{}l}{\emph{Trained on \oursF{}}} \\
\multirow{3}{*}{Generalist} & $\pi_{0.5}$ & 86.9 & 3.2 & 48.0\,{\tiny[24, 73]} & 3.5 & 6.4 & 76.0 & 83.2 & 6.7 & 55.6\,{\tiny[37, 73]} & 5.3 & 4.8 & 68.8 \\
 & GR00T N1.7 & 82.7 & 6.1 & 59.0\,{\tiny[41, 76]} & 4.3 & 6.9 & 65.6 & 82.7 & 5.6 & 46.7\,{\tiny[29, 66]} & 6.4 & 5.3 & 61.3 \\
 & OpenVLA-OFT & 37.6 & 38.7 & \textbf{78.4}\,{\tiny[68, 88]} & 10.7 & 13.1 & 9.1 & 59.2 & 21.9 & \textbf{70.1}\,{\tiny[58, 80]} & 9.3 & 9.6 & 12.0 \\
\multirow{2}{*}{Geometry} & GAM & 32.0 & 25.6 & \textbf{63.6}\,{\tiny[50, 76]} & 14.7 & 27.7 & 1.1 & 18.4 & 33.9 & \textbf{67.2}\,{\tiny[57, 77]} & 16.5 & 31.2 & 0.3 \\
 & Spatial Forcing & 25.1 & 44.7 & \textbf{79.5}\,{\tiny[70, 88]} & 11.5 & 18.7 & 10.4 & 54.7 & 17.4 & 63.1\,{\tiny[50, 76]} & 10.2 & 17.7 & 18.0 \\
\multirow{2}{*}{World model} & LaWAM & 82.1 & 5.3 & 62.5\,{\tiny[42, 81]} & 3.2 & 9.3 & 75.2 & 84.8 & 5.3 & 71.4\,{\tiny[47, 91]} & 2.1 & 7.7 & 73.1 \\
 & Fast-WAM & 23.5 & 30.4 & \textbf{72.6}\,{\tiny[60, 84]} & 11.5 & 34.7 & 7.7 & 35.2 & 21.9 & \textbf{70.7}\,{\tiny[57, 82]} & 9.1 & 33.9 & 10.7 \\
\multirow{2}{*}{Reasoning} & MolmoAct2 & 86.7 & 2.7 & 58.8\,{\tiny[27, 82]} & 1.9 & 8.8 & 67.2 & 89.1 & 4.3 & 66.7\,{\tiny[40, 93]} & 2.1 & 4.5 & 69.6 \\
 & InstructVLA & 73.3 & 5.9 & 38.6\,{\tiny[22, 60]} & 9.3 & 11.5 & 55.7 & 82.4 & 6.4 & 55.8\,{\tiny[37, 73]} & 5.1 & 6.1 & 57.9 \\
\multirow{2}{*}{RL} & $\pi_{\mathrm{RL}}$ & 85.6 & 6.1 & 63.9\,{\tiny[42, 83]} & 3.5 & 4.8 & 79.7 & 89.1 & 6.4 & \textbf{77.4}\,{\tiny[57, 95]} & 1.9 & 2.7 & 78.7 \\
 & SimpleVLA-RL & 18.1 & 13.3 & \textbf{71.4}\,{\tiny[53, 86]} & 5.3 & 63.2 & 0.3 & 8.3 & 11.5 & 63.2\,{\tiny[46, 79]} & 6.7 & 73.6 & 0.3 \\
\midrule
\multicolumn{14}{@{}l}{\emph{Zero-shot (LIBERO checkpoints)}} \\
\multirow{3}{*}{Generalist} & $\pi_{0.5}$ & 37.6 & 28.5 & 48.0\,{\tiny[35, 61]} & 30.9 & 2.9 & 4.3 & 32.5 & 29.6 & 46.1\,{\tiny[36, 56]} & 34.7 & 3.2 & 3.5 \\
 & GR00T N1.7 & 20.5 & 16.3 & 55.0\,{\tiny[39, 70]} & 13.3 & 49.9 & 1.3 & 16.0 & 20.8 & 60.9\,{\tiny[47, 75]} & 13.3 & 49.9 & 0.3 \\
 & OpenVLA-OFT & 26.1 & 25.6 & 62.3\,{\tiny[47, 77]} & 15.5 & 32.8 & 4.8 & 16.8 & 19.5 & 57.0\,{\tiny[44, 70]} & 14.7 & 49.1 & 0.5 \\
\multirow{2}{*}{Geometry} & GAM & 2.9 & 1.3 & 35.7\,{\tiny[0, 75]} & 2.4 & 93.3 & 0.0 & 3.5 & 3.5 & 43.3\,{\tiny[17, 71]} & 4.5 & 88.5 & 0.0 \\
 & Spatial Forcing & 24.3 & 24.5 & \textbf{65.7}\,{\tiny[51, 80]} & 12.8 & 38.4 & 3.5 & 15.7 & 20.3 & 54.3\,{\tiny[42, 67]} & 17.1 & 46.9 & 0.8 \\
\multirow{2}{*}{World model} & LaWAM & 30.1 & 38.4 & \textbf{69.6}\,{\tiny[57, 80]} & 16.8 & 14.7 & 3.7 & 18.7 & 40.8 & \textbf{65.7}\,{\tiny[56, 75]} & 21.3 & 19.2 & 1.9 \\
 & Fast-WAM & 27.7 & 26.4 & 52.7\,{\tiny[39, 66]} & 23.7 & 22.1 & 0.8 & 23.2 & 30.4 & 55.9\,{\tiny[46, 66]} & 24.0 & 22.4 & 0.5 \\
\multirow{2}{*}{Reasoning} & MolmoAct2 & 41.6 & 29.1 & 58.6\,{\tiny[46, 72]} & 20.5 & 8.8 & 3.2 & 22.9 & 42.1 & \textbf{63.5}\,{\tiny[54, 73]} & 24.3 & 10.7 & 0.5 \\
 & InstructVLA & 13.3 & 8.3 & 51.7\,{\tiny[32, 71]} & 7.7 & 70.7 & 1.1 & 11.2 & 9.9 & 53.6\,{\tiny[36, 72]} & 8.5 & 70.4 & 0.0 \\
\multirow{2}{*}{RL} & $\pi_{\mathrm{RL}}$ & 29.1 & 35.7 & 57.0\,{\tiny[46, 69]} & 26.9 & 8.3 & 3.7 & 23.7 & 38.1 & 55.0\,{\tiny[47, 63]} & 31.2 & 6.9 & 2.7 \\
 & SimpleVLA-RL & 18.1 & 13.3 & \textbf{71.4}\,{\tiny[53, 86]} & 5.3 & 63.2 & 0.3 & 8.3 & 11.5 & 63.2\,{\tiny[46, 79]} & 6.7 & 73.6 & 0.3 \\
\midrule
\multicolumn{2}{@{}l}{Scripted oracle (reference)} & 100 & 0 & -- & 0 & 0 & -- & 100 & 0 & -- & 0 & 0 & -- \\
\multicolumn{2}{@{}l}{Policies with old/wrong above 50\,\%, interval excluding 50\,\%: trained} & \multicolumn{6}{c}{2 / 7 run} & \multicolumn{6}{c}{2 / 7 run} \\
\multicolumn{2}{@{}l}{Policies with old/wrong above 50\,\%, interval excluding 50\,\%: zero-shot} & \multicolumn{6}{c}{3 / 11 run} & \multicolumn{6}{c}{2 / 11 run} \\
\bottomrule
\end{tabular}}
\label{tab:supp_f3_target_updates}
\end{table*}

\begin{table*}[!t]
\centering
\small
\setlength{\tabcolsep}{4pt}
\renewcommand{\arraystretch}{1.08}
\caption{\textbf{Composition relative to an additive baseline.} Predicted: success after subtracting the individual-change losses; observed: measured success with those changes combined (both \%). $\Delta=\mathrm{observed}-\mathrm{predicted}$, in percentage points, shown with 95\% interval half-widths. Negative values mean more loss than predicted; positive values mean less. Bold differences have intervals excluding zero: two negative on medium, one negative and two positive on hard.}
\label{tab:f4_composition}
\begin{tabular*}{\textwidth}{@{\extracolsep{\fill}}l rrr rrr@{}}
\toprule
& \multicolumn{3}{c}{\textbf{Medium: 2 changes}} & \multicolumn{3}{c}{\textbf{Hard: 3--5 changes}} \\
\cmidrule(lr){2-4}\cmidrule(lr){5-7}
\textbf{Policy} & \textbf{Predicted} & \textbf{Observed} & \textbf{Difference $\Delta$} & \textbf{Predicted} & \textbf{Observed} & \textbf{Difference $\Delta$} \\
\midrule
$\pi_{0.5}$ & 60.7 & 57.2 & $-3.5\pm4.4$ & 31.8 & 20.9 & $\mathbf{-10.9\pm9.9}$ \\
GR00T N1.7 & 55.0 & 49.8 & $\mathbf{-5.2\pm4.5}$ & 8.5 & 18.6 & $\mathbf{+10.0\pm8.8}$ \\
OpenVLA-OFT & 12.6 & 10.7 & $-1.9\pm4.0$ & 8.4 & 7.4 & $-1.0\pm7.3$ \\
Spatial Forcing & 19.7 & 16.9 & $-2.8\pm4.0$ & 13.6 & 9.6 & $-4.0\pm7.7$ \\
LaWAM & 55.9 & 52.3 & $\mathbf{-3.7\pm3.6}$ & 0.0 & 13.5 & $\mathbf{+13.5\pm4.7}$ \\
InstructVLA & 41.6 & 37.0 & $-4.6\pm4.7$ & 9.8 & 11.1 & $+1.3\pm9.5$ \\
$\pi_{\mathrm{RL}}$ & 63.5 & 62.6 & $-0.9\pm3.7$ & 23.0 & 24.9 & $+1.9\pm8.8$ \\
\bottomrule
\end{tabular*}

\end{table*}

\begin{table*}[!t]
\centering
\footnotesize
\setlength{\tabcolsep}{3.2pt}
\caption{\textbf{Nearest-object selection is a shared weakness (\%).}
(a) Fine-tuned Franka policies, all test levels pooled: correct first lifts over all rollouts, and satisfied placement goals conditional on correct selection. Range: best minus worst relation; $W$: agreement in relation rankings. Shading marks each policy's lowest selection rate.
(b) Wrong first lifts only; parentheses give chance shares for uniformly random wrong picks in the same scenes. Mutually exclusive categories, in priority order: mirror (opposite direction to the named anchor), anchor trap (requested relation with another anchor or pair), proximity (bowl nearest the named anchor), old target (before a flip or anchor move), other. Highlighted anchor-trap shares exceed their chance baselines for all three proximity relations.}
\label{tab:supp_f5_relations}
\begin{tabular*}{\textwidth}{@{\extracolsep{\fill}}l cccccccc c ccccc c@{}}
\toprule
& \multicolumn{9}{c}{\textbf{selection $\bar S$ by the pick relation}} & \multicolumn{6}{c}{\textbf{placement $\bar C\,|\,S$ by the goal relation}} \\
\cmidrule(lr){2-10}\cmidrule(lr){11-16}
\textbf{(a) Policy} & left & right & front & behind & nearest & next to & between & on & range & left & right & front & behind & on & range \\
\midrule
$\pi_{0.5}$ & 85.2 & 80.3 & 88.5 & 74.0 & \cellcolor{takeawayblue!12}\textbf{49.0} & 63.4 & 73.5 & 92.2 & 43.2 & 69.7 & 77.3 & 81.9 & 73.0 & 76.8 & 12.2 \\
GR00T N1.7 & 77.9 & 75.3 & 72.3 & 72.7 & \cellcolor{takeawayblue!12}\textbf{49.7} & 64.7 & 66.8 & 81.4 & 31.6 & 72.9 & 74.6 & 63.4 & 79.4 & 68.2 & 16.1 \\
OpenVLA-OFT & 62.1 & 58.7 & 58.3 & 59.6 & \cellcolor{takeawayblue!12}\textbf{36.3} & 44.5 & 41.9 & 40.7 & 25.7 & 21.3 & 29.8 & 26.3 & 30.5 & 9.5 & 21.0 \\
Spatial Forcing & 57.5 & 47.7 & 49.0 & 53.4 & \cellcolor{takeawayblue!12}\textbf{32.5} & 42.9 & 40.6 & 35.7 & 25.0 & 36.9 & 46.0 & 40.2 & 50.2 & 13.2 & 37.0 \\
LaWAM & 80.1 & 73.8 & 75.6 & 63.8 & \cellcolor{takeawayblue!12}\textbf{49.3} & 60.5 & 71.5 & 84.8 & 35.5 & 76.0 & 78.4 & 79.1 & 76.5 & 75.1 & 4.0 \\
InstructVLA & 74.9 & 59.5 & 58.0 & 66.1 & \cellcolor{takeawayblue!12}\textbf{37.6} & 48.9 & 62.8 & 64.9 & 37.2 & 64.4 & 66.5 & 66.3 & 75.4 & 58.2 & 17.2 \\
$\pi_{\mathrm{RL}}$ & 85.9 & 82.9 & 90.0 & 74.3 & \cellcolor{takeawayblue!12}\textbf{51.5} & 61.7 & 78.9 & 90.4 & 38.8 & 79.2 & 81.2 & 85.9 & 76.0 & 80.0 & 9.9 \\
\midrule
Mean over policies & 74.8 & 68.3 & 70.3 & 66.3 & 43.7 & 55.2 & 62.3 & 70.0 & 31.1 & 60.1 & 64.8 & 63.3 & 65.9 & 54.4 & 11.4 \\
Items per policy & 688 & 661 & 672 & 824 & 710 & 569 & 554 & 322 & -- & 772 & 710 & 652 & 666 & 935 & -- \\
Kendall's $W$ & \multicolumn{9}{l}{$W=0.66$, $p<0.001$} & \multicolumn{6}{l}{$W=0.45$, $p=0.006$} \\
\bottomrule
\end{tabular*}
\par\smallskip
\par\medskip
\begin{tabular*}{\textwidth}{@{\extracolsep{\fill}}l*{9}{c}@{}}
\toprule
\textbf{(b) $\pi_{0.5}$ errors} & left & right & front & behind & nearest & next to & between & on & all \\
\midrule
Mirror & 0.0 (17.6) & 0.0 (5.7) & 4.0 (20.0) & 22.6 (16.7) & -- & -- & -- & -- & 3.6 (5.1) \\
Anchor trap & 41.7 (21.9) & 25.0 (15.6) & 28.0 (34.0) & 17.4 (23.7) & \cellcolor{takeawayblue!12}\textbf{68.9} (51.3) & \cellcolor{takeawayblue!12}\textbf{63.2} (52.9) & \cellcolor{takeawayblue!12}\textbf{60.2} (32.9) & 25.0 (18.8) & 51.6 (38.9) \\
Proximity & 18.3 (27.2) & 12.5 (17.2) & 16.0 (15.0) & 22.6 (18.7) & 0.0 (4.5) & 8.0 (4.4) & 0.0 (0.0) & 0.0 (0.0) & 7.7 (9.0) \\
Old target & 0.0 (0.8) & 18.8 (10.1) & 0.0 (0.0) & 10.4 (6.9) & 7.6 (7.3) & 4.0 (5.4) & 9.3 (10.0) & 0.0 (0.0) & 7.4 (6.6) \\
Other & 40.0 & 43.8 & 52.0 & 27.0 & 23.5 & 24.8 & 30.6 & 75.0 & 29.7 \\
\midrule
Wrong picks ($n$) & 60 & 48 & 25 & 115 & 251 & 125 & 108 & 12 & 744 \\
\bottomrule
\end{tabular*}

\label{tab:supp_f5_errors}
\end{table*}

This section gives the full tables behind Sec.~\ref{sec:experiments}. Each part names the claim of the main paper and what the extra detail adds to it. All rows use the checkpoints of Table~\ref{tab:main_results}.

\paragraph{Policy coverage.}
\label{sec:supp_policy_coverage}
All eleven Franka policies have zero-shot and trained scores. Findings 2--5 analyze seven of them, at least one per family: $\pi_{0.5}$, GR00T N1.7, OpenVLA-OFT, Spatial Forcing, LaWAM, InstructVLA, and $\pi_{\mathrm{RL}}$. The target-update table covers all eleven.

\subsection{The four dimensions: Finding 1}
\label{sec:supp_pi05_dimensions}
Finding 1 reports that \SSU{} gives the lowest easy score for every policy. Table~\ref{tab:main_results_dim_supp} shows that this comes from the changed wording, not from harder scenes. On seen, where the instruction keeps its training wording, the six strongest policies score 81--94\% on \SSU{}, their highest or near-highest dimension. Once the wording changes, \SSU{} is the weakest dimension at L2 for all eleven policies and at L3 for ten of them. Table~\ref{tab:supp_pi05_dimensions} locates the cause for $\pi_{0.5}$. Synonyms keep the target and only reword the relation, yet they are its weakest sub-factor at every strength (58.4\% at L1, 37.6\% at L3). Relation flips change the target and still score 20 to 25 points higher. The policy thus relies on the trained phrasing more than on the relation it expresses, in line with reports that LIBERO-trained policies memorize their training setup rather than follow the instruction~\cite{liberopro,liberoplus}.

\subsection{Distance tolerance: Finding 2}
\label{sec:supp_f2_distance}
Table~\ref{tab:f2_acuity} adds the intervals behind Fig.~\ref{fig:f2_distance}, and they make the three groups of Finding 2 firm. The $M_{75}$ intervals of $\pi_{0.5}$, GR00T N1.7, LaWAM, and $\pi_{\mathrm{RL}}$ overlap (9.9--15.6\,cm), so these policies share one distance limit. InstructVLA's interval (4.4--9.2\,cm) lies below all of them, so its decline starts earlier. The slope intervals of all five overlap, so they lose selection at the same rate. Only OpenVLA-OFT and Spatial Forcing have slope intervals that include zero. $M_{75}$ uses scenes without a nearer distractor and is not the smallest gap a policy can tell apart.

\subsection{Target updates: Finding 3}
\label{sec:supp_f3_target_updates}
Table~\ref{tab:supp_f3_target_updates} adds all first-lift outcomes to Finding 3 and shows when the old-target bias matters. Six trained policies lift the new target in 73--89\% of rollouts under both changes and the old target in at most 7\%, so for them the bias is rare in absolute terms. For weaker policies the old target is a main outcome. Under anchor moves, Spatial Forcing and Fast-WAM lift the old target more often than the new one (44.7 against 25.1\% and 30.4 against 23.5\%), and OpenVLA-OFT lifts both about equally often. These policies have learned where the bowl was, not where it stands relative to the anchor. A changed relation word is followed more readily: all three lift the new target more often after a flip (35--59\%) than after an anchor move (24--38\%). Zero-shot, no policy lifts the new target in more than 42\% of rollouts and every SR is below 5\%, so the binding to the anchor is learned from the demonstrations.

\subsection{Composition: Finding 4}
\label{sec:supp_f4_composition}
Finding 4 concludes that composition is not uniformly worse than additive. In Table~\ref{tab:f4_composition}, the two hard $\Delta$ above zero, for LaWAM and GR00T N1.7, occur where the additive prediction has reached the floor (0.0\% and 8.5\%). They reflect the limit of a subtractive baseline, not robustness to composition. At medium, where predictions stay between 12.6\% and 63.5\%, every $\Delta$ is negative ($-0.9$ to $-5.2$ points), so two changes never cost less than the sum of their losses. Hard also uses stronger settings than medium, so its $\Delta$ mixes composition with strength.

\subsection{Relations: Finding 5}
\label{sec:supp_f5_relations}
Table~\ref{tab:supp_f5_relations} adds placement and the full error breakdown to Fig.~\ref{fig:f5_relations}. First, policies agree more on which relations are hard to select (Kendall's $W=0.66$, $p<0.001$) than on which goals are hard to place ($W=0.45$, $p=0.006$). Selection difficulty is thus largely a property of the relation, while placement difficulty depends more on the policy. Second, over all relations, about half of $\pi_{0.5}$'s 744 wrong picks are anchor traps (51.6\%, against 38.9\% for random wrong picks). Mirror picks are rare except for \emph{behind}. The policy seldom confuses the direction of a relation but often applies it to the wrong anchor, which is the relation--anchor binding problem named in the main paper.

\subsection{Cross-embodiment comparison: Finding 6}
\label{sec:supp_f6_transfer}
On GR1 every policy needs a 29-D action interface. GR00T N1.7 uses its native GR1 head, $\pi_{0.5}$ pads state and action to 32 dimensions, and LaWAM and GAM output 29 dimensions directly. MolmoAct2 and $\pi_{\mathrm{RL}}$ are fine-tuned on the same demonstrations (Sec.~\ref{sec:supp_gr1_training}). Viewpoint, tasks, simulator, and control also differ between the subsets, so Finding~6 compares patterns within each embodiment and does not isolate the effect of the embodiment itself. Section~\ref{sec:supp_joint_training} adds that, within one policy, spatial skill learned on the arm does not carry over to the humanoid. Findings 2--5 are reported on Franka only.

\section{Training with \ours{}}
\label{sec:supp_study_designs}
The main paper trains every policy on images, instructions and actions alone. \ours{} also provides scene graphs and two embodiments. This section first adds scene-graph information to four policies (Sec.~\ref{sec:supp_supervision_design}) and then trains one policy on both subsets (Sec.~\ref{sec:supp_joint_training}). Section~\ref{sec:supp_training_summary} sums up what they show, and Sec.~\ref{subsec:exp_diversity} documents the layout-diversity training sets.

\subsection{Adding scene-graph information to VLAs}
\label{sec:supp_supervision_design}
\label{sec:supp_geo_gt}
\begin{table*}[t]
\centering
\small
\setlength{\tabcolsep}{4pt}
\renewcommand{\arraystretch}{1.1}
\caption{\textbf{Adding scene-graph (SG) information to VLAs (Franka, RSR \%).} \emph{SG heads}: six auxiliary heads predict the hierarchy labels during training. \emph{SG goal}$^\dagger$: the target-bowl position, goal-anchor position and goal relation are appended to the robot state, also at test time (privileged). \emph{SG geometry}: simulator depth and camera geometry supervise GAM's depth decoder, and simulator point maps replace the alignment target of Spatial Forcing. Except for SG goal, the test-time input is unchanged. $\Delta$: paired difference on the same items, computed before rounding, with its 95\% bootstrap interval, bold if the interval excludes zero. 1,000 rollouts per column.}
\begin{tabular*}{\textwidth}{@{\extracolsep{\fill}}l cccccc@{}}
\toprule
& & \multicolumn{3}{c}{easy} & & \\
\cmidrule(lr){3-5}
\textbf{Policy} & seen & L1 & L2 & L3 & med. & hard \\
\midrule
$\pi_{0.5}$ (Table~\ref{tab:main_results}) & 83.9 & 75.1 & 67.6 & 61.9 & 56.7 & 21.2 \\
\quad + SG heads & 87.0 & 76.9 & 67.4 & 60.1 & 53.0 & 20.2 \\
\quad\quad $\Delta$ & $\mathbf{+3.3}$ & $+2.5$ & $+0.6$ & $-1.2$ & $\mathbf{-3.7}$ & $-1.0$ \\
\quad\quad 95\% interval & {\footnotesize$[+0.8,+5.8]$} & {\footnotesize$[-0.4,+5.4]$} & {\footnotesize$[-2.3,+3.5]$} & {\footnotesize$[-4.1,+1.6]$} & {\footnotesize$[-6.7,-0.7]$} & {\footnotesize$[-3.6,+1.6]$} \\
\quad + SG goal$^\dagger$ & 83.8 & 76.9 & 78.0 & 76.2 & 73.5 & 69.5 \\
\quad\quad $\Delta$ & $+0.1$ & $+2.5$ & $\mathbf{+11.2}$ & $\mathbf{+14.9}$ & $\mathbf{+16.8}$ & $\mathbf{+48.3}$ \\
\quad\quad 95\% interval & {\footnotesize$[-2.9,+3.0]$} & {\footnotesize$[-0.9,+6.0]$} & {\footnotesize$[+7.9,+14.7]$} & {\footnotesize$[+11.4,+18.4]$} & {\footnotesize$[+13.1,+20.3]$} & {\footnotesize$[+45.0,+51.9]$} \\
\midrule
OpenVLA-OFT (Table~\ref{tab:main_results}) & 63.3 & 18.5 & 15.6 & 14.9 & 11.8 & 7.0 \\
\quad + SG heads & 64.4 & 17.9 & 18.1 & 16.6 & 13.8 & 7.9 \\
\quad\quad $\Delta$ & $+1.1$ & $-0.6$ & $\mathbf{+2.5}$ & $+1.7$ & $+2.0$ & $+0.9$ \\
\quad\quad 95\% interval & {\footnotesize$[-2.0,+4.0]$} & {\footnotesize$[-2.9,+1.7]$} & {\footnotesize$[+0.2,+4.8]$} & {\footnotesize$[-0.6,+3.9]$} & {\footnotesize$[-0.1,+4.0]$} & {\footnotesize$[-0.9,+2.6]$} \\
\quad + SG goal$^\dagger$ & 71.9 & 65.1 & 60.9 & 63.2 & 56.7 & 50.9 \\
\quad\quad $\Delta$ & $\mathbf{+8.6}$ & $\mathbf{+46.6}$ & $\mathbf{+45.3}$ & $\mathbf{+48.3}$ & $\mathbf{+44.9}$ & $\mathbf{+43.9}$ \\
\quad\quad 95\% interval & {\footnotesize$[+4.7,+12.4]$} & {\footnotesize$[+43.1,+50.3]$} & {\footnotesize$[+41.7,+48.7]$} & {\footnotesize$[+44.6,+51.9]$} & {\footnotesize$[+41.4,+48.4]$} & {\footnotesize$[+40.4,+47.3]$} \\
\midrule
GAM (Table~\ref{tab:main_results}) & 22.4 & 4.7 & 4.1 & 4.0 & 4.0 & 2.7 \\
\quad + SG geometry & 51.4 & 19.8 & 17.6 & 16.3 & 11.8 & 8.3 \\
\quad\quad $\Delta$ & $\mathbf{+29.0}$ & $\mathbf{+15.1}$ & $\mathbf{+13.6}$ & $\mathbf{+12.3}$ & $\mathbf{+7.7}$ & $\mathbf{+5.6}$ \\
\quad\quad 95\% interval & {\footnotesize$[+25.7,+32.4]$} & {\footnotesize$[+12.7,+17.7]$} & {\footnotesize$[+11.4,+16.0]$} & {\footnotesize$[+10.0,+14.7]$} & {\footnotesize$[+5.7,+9.8]$} & {\footnotesize$[+3.9,+7.3]$} \\
\midrule
Spatial Forcing (Table~\ref{tab:main_results}) & 55.7 & 20.2 & 18.6 & 17.8 & 17.0 & 10.0 \\
\quad + SG geometry & 64.2 & 19.8 & 16.5 & 15.8 & 14.5 & 9.2 \\
\quad\quad $\Delta$ & $+8.5$ & $-0.3$ & $-2.0$ & $-2.0$ & $-2.5$ & $-0.8$ \\
\bottomrule
\end{tabular*}
\label{tab:supp_sg_supervision}
\label{tab:supp_geo_gt}
\vspace{-4pt}
\end{table*}

Table~\ref{tab:supp_sg_supervision} gives the scene graph to a policy in three ways.

\noindent\textbf{SG heads.} Six heads predict the hierarchy labels of Sec.~\ref{sec:supp_hierarchy_serial} from the policy's features while the policy trains on the actions. The effect depends on the policy. $\pi_{0.5}$, which already fits the demonstrations, gains 3.3 points on seen but nothing reliable on changed scenes, and medium drops by 3.7 points. OpenVLA-OFT shows the opposite pattern. Seen does not change reliably, four of the five test conditions rise by 0.9 to 2.5 points, and the L2 gain excludes zero. The heads help where each policy is weakest, but the gains are small.

\noindent\textbf{SG geometry.} The geometry policies take their 3D signal from pretrained models (Sec.~\ref{subsec:discussion}). Here simulator geometry replaces that signal during training. GAM rises in all six conditions and every interval excludes zero. Seen goes from 22.4\% to 51.4\% and L1 from 4.7\% to 19.8\%, and the gain shrinks from 29.0 points on seen to 5.6 on hard. For Spatial Forcing, seen rises by 8.5 points while the five test conditions are 0.3 to 2.5 points lower, so the gain stays on the training layouts.

\noindent\textbf{SG goal.} This variant gives the policy the answer to relational selection and the placement goal at test time. It is privileged and serves as an upper bound, not as a method. On seen it changes little for $\pi_{0.5}$ ($+0.1$), because the instruction already identifies the trained layout. On changed scenes it removes most of the loss. $\pi_{0.5}$ gains 11.2 to 48.3 points from L2 to hard and reaches 69.5\% on hard, against 21.2\% without the goal. Only its small L1 loss stays. OpenVLA-OFT gains 44 to 48 points in every test condition. Both policies can therefore largely move the right bowl to the right place in changed scenes once they know which bowl and which place. Most of the loss in Table~\ref{tab:main_results} comes from resolving the relation, not from motor control. What remains with the goal given, a drop of 14.3 points from seen to hard for $\pi_{0.5}$ and 21.0 for OpenVLA-OFT, is the part that comes from acting in a changed scene.

\subsection{Joint training on both subsets}
\label{sec:supp_joint_training}
\providecommand{\running}{\hl{running}}
\begin{table}[t]
\centering
\footnotesize
\setlength{\tabcolsep}{3pt}
\renewcommand{\arraystretch}{1.1}
\caption{\textbf{Joint training on both subsets (GR00T N1.7, RSR \%).} One policy trained on the Franka and GR1 demonstrations together, evaluated on each subset separately; single-subset rows are from Tables~\ref{tab:main_results} and~\ref{tab:main_results_gr1}.}
\resizebox{\columnwidth}{!}{%
\begin{tabular}{@{}ll cccccc@{}}
\toprule
& & & \multicolumn{3}{c}{easy} & & \\
\cmidrule(lr){4-6}
\textbf{Eval} & \textbf{Training data} & seen & L1 & L2 & L3 & med. & hard \\
\midrule
\multirow{3}{*}{Franka} & Franka only & 87.8 & 67.7 & 60.2 & 52.0 & 50.0 & 18.7 \\
 & Joint (Franka + GR1) & 87.6 & 65.6 & 55.9 & 50.8 & 45.8 & 16.9 \\
\midrule
\multirow{3}{*}{GR1} & GR1 only & 25.0 & 16.7 & 15.9 & 13.3 & 13.8 & 5.2 \\
 & Joint (Franka + GR1) & 17.6 & 12.0 & 11.4 & 11.6 & 9.3 & 3.2 \\
\bottomrule
\end{tabular}}
\label{tab:supp_joint_training}
\vspace{-4pt}
\end{table}

Does one policy trained on both subsets share its spatial skill between them? We train GR00T N1.7 on an equal mixture of both, 38,098 demonstrations in total, and evaluate it on each subset separately (Table~\ref{tab:supp_joint_training}).

First, the humanoid data neither hurts nor helps the arm. After 15k steps the joint policy matches the Franka-only policy on seen (87.6\% against 87.8\%) and stays within 1.2 to 4.3 points on the test conditions, with the same steep drop to hard (16.9\% against 18.7\%). A second robot's data, with the same relations and instructions, does not reduce the loss under change.

Second, spatial skill learned on the arm does not carry over to the humanoid. The two subsets share relations, instruction templates, and levels, yet the joint policy scores at most 2.2\% on GR1, against 25.0\% on seen for the GR1-only policy. The joint run has seen about 1.5 epochs of GR1 frames, against about 12 for the GR1-only policy (Sec.~\ref{sec:supp_gr1_training}), so a longer schedule may close part of the gap. Still, knowing the relations on the arm gives no visible head start on the humanoid, whose viewpoint and 29-D control differ. This supports the conclusion of Finding 6 that spatial robustness has to be measured on each embodiment, which \ours{} allows under one protocol.

\subsection{What the experiments show}
\label{sec:supp_training_summary}
The experiments support the Discussion of the main paper in three ways. First, the scene graphs are usable for training now. Simulator geometry more than doubles GAM's seen score, and scene-graph heads give small gains to both policies tested. Second, these training signals mainly improve the fit to the training layouts. Only GAM, which started far below the others, carries a large gain to changed scenes, and neither signal removes the loss under composed changes that Findings 1 and 4 report. Third, the privileged goal shows where the loss sits. Knowing the target and the goal recovers most of it, so the bottleneck is relational grounding rather than control. Joint training adds that spatial skill does not move between embodiments inside one policy, at least at this budget. The open question is therefore how to make a policy infer from the image and instruction what the SG goal hands it, which the benchmark's levels and per-step graphs are built to measure.

\subsection{Layout-diversity training sets}
\label{subsec:exp_diversity}
\label{sec:supp_diversity}
These sets test whether spreading a fixed budget of 560 Franka demonstrations over more layouts improves selection in unseen arrangements. The budget is split as 1 layout $\times$ 20 demonstrations per training cell, 5 $\times$ 4, or 20 $\times$ 1. The sets are nested: layout 0 of every cell is the original layout with its demonstrations, the 5 $\times$ 4 set uses demonstrations 0--3 of layouts 0--4, and the 20 $\times$ 1 set demonstration 0 of layouts 0--19. All three use the same 28 instructions, so they differ only in how the budget is spread.

The \DivNew{} added layouts (19 per cell) come from the released generator. Each keeps the released anchor roles and target, re-samples the bowls and anchors with a target--anchor gap of 0.5--5\,cm, and passes the scene gates of Sec.~\ref{sec:supp_construction}. Two rules are stricter than in the release. Every added layout needs the anchor noun, so \DivBlind{} of \DivNew{} are anchor-blind, against 7 of the 28 original layouts. Every added layout also lies more than \DivNearDup\,cm from every evaluation scene and every other training layout, with realized minima of \DivEvalMin\,cm and \DivLayMin\,cm. Every added layout contains a cross-anchor trap. Demonstrations are generated with the released controller and acceptance rules, four per layout.

\section*{LLM Usage Statement}
OpenAI ChatGPT was used to assist with language editing. The authors are responsible for verifying all mathematical derivations, experimental results, references, and scientific claims in the final manuscript.

\end{document}